\documentclass[11pt]{article}

\usepackage[T1]{fontenc}
\usepackage[utf8]{inputenc}
\usepackage{lmodern}
\usepackage{amsmath,amssymb,amsthm,mathtools,bm}
\usepackage{aliascnt}
\usepackage{booktabs}
\usepackage{graphicx,array,flafter,placeins,caption}
\usepackage{enumitem}
\usepackage[margin=1in]{geometry}
\usepackage{microtype}
\usepackage{needspace}
\usepackage{xcolor}
\usepackage[round,authoryear]{natbib}
\usepackage[colorlinks=true,linkcolor=blue!55!black,citecolor=blue!55!black,urlcolor=blue!55!black]{hyperref}
\usepackage[capitalise,nameinlink,noabbrev]{cleveref}

\allowdisplaybreaks
\setlist[itemize]{leftmargin=2.1em}
\setlist[enumerate]{leftmargin=2.3em}
\newtheorem{theorem}{Theorem}[section]

\newaliascnt{proposition}{theorem}
\newtheorem{proposition}[proposition]{Proposition}
\aliascntresetthe{proposition}

\newaliascnt{lemma}{theorem}
\newtheorem{lemma}[lemma]{Lemma}
\aliascntresetthe{lemma}

\newaliascnt{corollary}{theorem}
\newtheorem{corollary}[corollary]{Corollary}
\aliascntresetthe{corollary}

\theoremstyle{definition}

\newaliascnt{definition}{theorem}
\newtheorem{definition}[definition]{Definition}
\aliascntresetthe{definition}

\newaliascnt{assumption}{theorem}
\newtheorem{assumption}[assumption]{Assumption}
\aliascntresetthe{assumption}

\newaliascnt{example}{theorem}

\aliascntresetthe{example}

\theoremstyle{remark}

\newaliascnt{remark}{theorem}
\newtheorem{remark}[remark]{Remark}
\aliascntresetthe{remark}
\newtheorem*{unnumberedremark}{Remark}

\crefname{theorem}{Theorem}{Theorems}
\Crefname{theorem}{Theorem}{Theorems}
\crefname{proposition}{Proposition}{Propositions}
\Crefname{proposition}{Proposition}{Propositions}
\crefname{lemma}{Lemma}{Lemmas}
\Crefname{lemma}{Lemma}{Lemmas}
\crefname{corollary}{Corollary}{Corollaries}
\Crefname{corollary}{Corollary}{Corollaries}
\crefname{definition}{Definition}{Definitions}
\Crefname{definition}{Definition}{Definitions}
\crefname{assumption}{Assumption}{Assumptions}
\Crefname{assumption}{Assumption}{Assumptions}
\crefname{example}{Example}{Examples}
\Crefname{example}{Example}{Examples}
\crefname{remark}{Remark}{Remarks}
\Crefname{remark}{Remark}{Remarks}

\DeclareMathOperator{\sigmoid}{sig}

\newcommand{\R}{\mathbb R}
\newcommand{\E}{\mathbb E}
\newcommand{\PP}{\mathbb P}
\newcommand{\cF}{\mathcal F}
\newcommand{\norm}[1]{\left\lVert #1\right\rVert}
\newcommand{\abs}[1]{\left\lvert #1\right\rvert}
\newcommand{\ip}[2]{\left\langle #1,#2\right\rangle}
\newcommand{\TV}{d_{\mathrm{TV}}}

\newcommand{\op}[1]{\left\lVert #1\right\rVert_{\mathrm{op}}}
\newcommand{\DeltaT}{\Delta_T}
\newcommand{\ind}[1]{\mathbf 1\{#1\}}
\newcommand{\GEQfigdir}{paper/figures/experiments}
\newcommand{\proofappendix}[1]{\hyperref[#1]{Appendix~\ref*{#1}}}
\newcommand{\seeproof}[1]{%
 \ifvmode\noindent\else\unskip\ \fi
 \textnormal{\emph{See the \proofappendix{#1} for the proof.}}\par}

\title{Population Gradient Equilibrium under Distribution Drift}
\author{Jiawei Ge\textsuperscript{1}\qquad Ryan J. Tibshirani\textsuperscript{1}\\[0.2em]
  \normalsize\textsuperscript{1}University of California, Berkeley}
\date{}

\begin{document}
\maketitle
\vspace{-2.0em}

\begin{abstract}
Gradient equilibrium means that the average loss gradient along an online
sequence converges to zero, yielding interpretable guarantees on bias and
calibration in regression, classification, quantile estimation, and related
prediction problems. For time series data, however, balance over past
observations need not translate into accurate predictions at the next time
step. Distribution drift can leave a predictor systematically biased or
miscalibrated when it is deployed. We study two routes to deployment-time
population gradient equilibrium. One route draws an iterate from a trajectory
of constant-step online gradient descent (GD), a procedure we call GD
checkpoint sampling. The other, rolling batch optimization, fits a model on a
recent window of observations. We evaluate both methods on the next
observation, which may depend on the training history. For checkpoint sampling, an
exact finite-time identity separates the expected deployment gradient into
an endpoint term, measuring net movement of the online iterates, and a
mismatch term, comparing the fields driving the updates with the
deployment-time field. We propose weak and strong population restorative
conditions that control the endpoint contribution, giving full-trajectory
endpoint rates of $O(T^{-1/2})$ and $O(T^{-1})$, respectively, under appropriate
moment and curvature assumptions. We give sufficient conditions for strong
restorativity under logistic, quantile, and squared losses. The rolling batch
identity separates the empirical residual, an estimation term, and field
mismatch. We bound the estimation term under temporal dependence and derive
exact mismatch formulas for both deployment rules under all three losses.
For canonical generalized linear
models, averaging checkpoint means preserves the residual moments
without checkpoint randomization and does not increase loss when the loss is
convex in the predicted mean. Experiments on conformal
prediction and group debiasing characterize the memory--adaptation tradeoff,
show that gradient balance and prediction risk can favor different choices,
and illustrate loss reduction through mean averaging. Sustained-drift
studies examine persistent mismatch and failure modes.
\end{abstract}

\section{Introduction}
\label{sec:introduction}

Online learning updates a sequence of models as observations arrive.
For time series prediction, the practical question is how a model built
from the available history performs at the next time step. The
predictive distribution may have changed during training: a demand
forecast with balanced errors over the past can still be systematically
biased under current demand. Similar concerns arise when calibrating a
probabilistic classifier or choosing a quantile for a changing
distribution. A vanishing average of past residuals therefore does not
by itself ensure a small population residual at deployment.

Gradient equilibrium (GEQ), introduced by \citet{angelopoulos2025gradient}, provides a particularly transparent version of this tension.  A sequence of iterates is in gradient equilibrium when the gradients of the encountered losses balance on average.

For constant-step online gradient descent~(GD), the updates give
\begin{equation}
 \theta_{t+1}=\theta_t-\eta g(\theta_t,Z_t),
 \qquad
 \frac1T\sum_{t=1}^T g(\theta_t,Z_t)
 =\frac{\theta_1-\theta_{T+1}}{\eta T}.
 \label{eq:intro-telescoping}
\end{equation}
Thus stability of the endpoints immediately yields time-averaged GEQ.  The identity is pathwise and survives adversarial data, but it concerns the realized gradients at the times when they were observed.  It does not by itself control the population gradient of an earlier checkpoint under the deployment population.

This paper studies when gradient balance on past observations transfers to
population gradient equilibrium at deployment. At time $T$, a parameter
$\widehat\theta$ is constructed from the available history, possibly
using additional randomization, before observing $Z_T$.
We measure population GEQ error by the norm of the expected deployment
gradient,
\begin{equation}
 \norm{\E[g(\widehat\theta,Z_T)]}.
 \label{eq:intro-target}
\end{equation}
Here $Z_T$ is the actual next observation and may depend on the training
history. The expectation also averages over histories and any deployment
randomization.
For a conformal prediction set $C_q(x)=\{y:S(x,y)\le q\}$ based on a
nonconformity score $S$, the level-$\tau$ quantile loss for $S(X_T,Y_T)$ has subgradient
$\ind{Y_T\in C_{\widehat q}(X_T)}-\tau$ at the deployed threshold
$\widehat q$. Thus \eqref{eq:intro-target} is exactly the absolute
marginal coverage error $\abs{\PP\{Y_T\in C_{\widehat q}(X_T)\}-\tau}$.
For a canonical generalized linear model with predicted mean
$\mu_{\widehat\theta}(X_T)$, zero GEQ error gives
$\E[X_T\{\mu_{\widehat\theta}(X_T)-Y_T\}]=0$. For centered covariates,
this means that the prediction residual is uncorrelated with each covariate.

A classical population estimating equation seeks a fixed parameter $\theta$
satisfying $\E_{Z\sim P}[g(\theta,Z)]=0$ for a given law $P$.
In \eqref{eq:intro-target}, a deployment rule uses the history to choose
a distribution over parameters, and we ask whether the gradient balances
in expectation under the joint law of the deployed parameter and the next
observation.
We consider two routes to this objective, \emph{GD checkpoint sampling}
and \emph{rolling batch optimization}. Rolling batch optimization fits one
model on a recent window of observations. For checkpoint sampling, GD
continues to update as the population changes. We call its iterates
\emph{checkpoints} and deploy one by drawing its index with fixed
probabilities, independently of the data process.
Averaging over the draw and the training history permits cancellation
even when individual gradients remain large.

The organizing result for sampling is an exact finite-time decomposition into an
endpoint term and a predictive mismatch term. For uniform sampling from the
latest $W$ iterates, the first term is
$\E[\theta_{T-W+1}-\theta_{T+1}]/(\eta W)$ by telescoping. The second
compares the predictive laws of the current and deployment observations
given the history at each checkpoint. It incorporates distribution drift and temporal
dependence in one comparison. We control endpoint stability and
statistical mismatch separately. Rolling batch optimization starts
from empirical gradient balance at a single fitted parameter. For an
exactly balanced fit, its decomposition replaces the online endpoint
contribution by an estimation term, while retaining a
historical-to-deployment field mismatch.
The two routes thus require different controls to reach the same
population objective.

\paragraph{Contributions.}
\begin{itemize}
\item \emph{Exact identities.} For GD checkpoint sampling with deterministic
weights, we decompose the expected deployment gradient into an endpoint term
and a predictive mismatch term. For rolling batch optimization, the
decomposition gives an empirical residual, an estimation term, and field
mismatch at the rolling fit.
\item \emph{Endpoint control through population restorativity.} We introduce
weak and strong population restorative conditions that control the sampling
endpoint term. We give sufficient conditions for strong restorativity under
logistic, quantile, and squared losses, allowing unbounded features and
conditional population minimizers that move within a fixed ball.
\item \emph{Control of the empirical residual and estimation term.}
We give explicit bounds on the norm of their sum for quantile, logistic,
and squared losses.
Our general bound uses directional score complexity to measure deviations
between empirical and population gradients over a fixed parameter set.
\item \emph{Mismatch bounds.} For both methods, we bound field mismatch
using total variation between historical and deployment predictive laws.
For logistic, quantile, and squared losses, we compute the exact mismatch
for each deployment rule.
\item \emph{Derandomization for canonical GLMs.} Averaging the checkpoint
mean predictions preserves the residual moments of checkpoint sampling
exactly. When the loss is convex in the predicted mean, this deterministic
rule also has no greater expected loss than sampling with the same weights.
\item \emph{Experimental studies.} In conformal prediction and group
debiasing, longer windows can delay adjustment after a change and help once
the population stabilizes. The experiments also show how gradient balance
and prediction risk can favor different deployment rules and quantify the
risk reduction from mean averaging. \Cref{app:exp-break} examines persistent
mismatch under sustained drift.
\end{itemize}

\paragraph{Related work.}
\citet{angelopoulos2025gradient} established time-averaged GEQ for
constant-step GD under restorative conditions and showed how it yields
guarantees for bias and calibration. For fixed-step stochastic gradient descent,
\citet{bach2013non} observed that, under suitable integrability, the expected
population gradient vanishes in stationarity, motivating the sampling perspective in
\Cref{subsec:ergodic-motivation}. In online conformal prediction,
\citet{gibbs2021} study state-specific coverage error in a stationary
hidden-Markov setting, and \citet{areces2025} give history-conditional
coverage guarantees under assumptions on the quantile model. Our
population objective averages the score at a fixed deployment time over
histories and applies to vector scores as well as scalar coverage errors.

Two lines of work address the use of past observations under drift.
Weighted online-to-batch methods bound prediction risk under changing
distributions \citep{mohri2012drifting}, including risk on the next
observation in a dependent time series \citep{kuznetsov2016timeseries}.
For independent observations, \citet{mazzetto2023adaptive} select recent
data for fitting a predictor under unknown drift. Here the common target
for checkpoint sampling and rolling batch optimization is the expected
gradient on the next observation. Appendix~\ref{app:related-work} gives
a fuller comparison.

\paragraph{Organization.}
\Cref{sec:motivation} motivates GD checkpoint sampling and defines
the population objective. \Cref{sec:framework} gives the exact
decomposition for sampling.
\Cref{sec:restoration} controls the endpoint, and \cref{sec:equilibria}
bounds predictive mismatch and combines the two terms.
\Cref{sec:examples} derives endpoint bounds and exact mismatch formulas
for the three prediction models.
\Cref{sec:derandomization} studies derandomization by mean averaging.
\Cref{sec:batch} studies rolling batch optimization,
and \cref{sec:experiments} reports the conformal prediction and debiasing
experiments.
\Cref{sec:discussion} discusses interpretation and further directions.
Appendices~\ref{app:conversion}--\ref{app:batch} collect the proofs.
Appendix~\ref{app:experiments} gives the experimental protocols and additional results.

\Needspace{8\baselineskip}
\section{Motivation and problem setup}
\label{sec:motivation}

We first motivate GD checkpoint sampling and set up its analysis. The same
data process and population objective also underlie rolling batch
optimization in \cref{sec:batch}.

\subsection{Ergodic motivation: why sample from the trajectory?}
\label{subsec:ergodic-motivation}

Suppose first that the augmented process $\Phi_t=(\theta_t,Z_t)$ is a positive Harris recurrent, time-homogeneous Markov chain with invariant law $\pi$. For a $\pi$-integrable update field $g$, the ergodic theorem \citep{meyn_tweedie_2009} gives
\begin{equation}
 \frac1T\sum_{t=1}^T g(\theta_t,Z_t)
 \longrightarrow \int g(\theta,z)\,\pi(d\theta,dz)
 \qquad\text{almost surely}.
 \label{eq:ergodic-gradient-limit}
\end{equation}
For constant-step descent, the average on the left equals
$(\theta_1-\theta_{T+1})/(\eta T)$. Whenever the endpoints grow
sublinearly almost surely, the stationary expected gradient is therefore
zero. The pathwise restorative conditions of
\citet{angelopoulos2025gradient} provide concrete sufficient conditions
for this endpoint behavior. The stationary joint distribution can thus be
a natural equilibrium target: it captures the long-run relationship
between the online parameter and the observation on which it is evaluated.

To see how sampling from the trajectory can recover this balance, first
consider independent observations with a common law $P$. In a stationary
run, a checkpoint drawn uniformly from any fixed window has the stationary
parameter law. Pairing it with the next observation, an independent draw
from $P$, therefore recovers the joint law in \eqref{eq:ergodic-gradient-limit}
and gives zero expected gradient. When the observations remain independent but
their laws drift, older checkpoints may reflect earlier populations. If GD
has had time to adjust and the law changes little over a recent window, the
iterates in that window may fluctuate much as they would if the current law
persisted. Under uniform sampling, the expected deployment gradient averages
the checkpoints' gradients under the current law, so their contributions
may still nearly cancel.

\subsection{Online dynamics and the predictable update field}
\label{sec:setup}

Let $Z_1,Z_2,\ldots$ take values in a standard Borel space $\mathsf Z$,
and let $g:\R^d\times\mathsf Z\to\R^d$ be jointly measurable.
For a differentiable loss, $g(\theta,z)=\nabla_\theta\ell(\theta;z)$;
measurable selected subgradients are also allowed. Fix $\eta>0$ and a
deterministic $\theta_1\in\R^d$, and consider
\begin{equation}
 \theta_{t+1}=\theta_t-\eta g(\theta_t,Z_t),\qquad t\ge1.
 \label{eq:ogd}
\end{equation}
Set $\cF_0=\sigma(\theta_1)$ and
$\cF_t=\sigma(\theta_1,Z_1,\ldots,Z_t)$, so that $\theta_t$ is
$\cF_{t-1}$-measurable. Write
\[
 g_t(\theta):=g(\theta,Z_t),\qquad
 \E_{t-1}[\,\cdot\,]:=\E[\,\cdot\mid\cF_{t-1}],\qquad t\ge1.
\]
Thus $\E_{t-1}$ denotes expectation conditional on the observed past.
For loss-based updates, write $\ell_t(\theta):=\ell(\theta;Z_t)$.
Fix regular
conditional laws
\begin{equation}
 Q_t=\mathcal L(Z_t\mid\cF_{t-1}),\qquad
 Q_{t,T}=\mathcal L(Z_T\mid\cF_{t-1}),\quad t\le T,
 \label{eq:predictive-laws}
\end{equation}
and define the predictable population update field
\begin{equation}
 \bar g_t(\theta):=\E_{t-1}[g_t(\theta)]
       =\int g(\theta,z)Q_t(dz).
 \label{eq:predictable-field}
\end{equation}
The bar denotes a conditional mean; $\bar g_t$ may still be random
through its dependence on the past. In particular, $Q_{T,T}=Q_T$.
The laws $Q_t$ and $Q_{t,T}$ predict the
current and deployment observations using the same information. All vectors
in the expectations below are assumed integrable. Conditional field
inequalities are understood for versions holding simultaneously in
$\theta$, so they can be evaluated at predictable checkpoints.

\subsection{GD checkpoint sampling and the population objective}

At deployment time $T$, the available observations are
$Z_1,\ldots,Z_{T-1}$ and the available checkpoints are
$\theta_1,\ldots,\theta_T$. For deterministic weights
\[
 w\in\DeltaT:=\{u\in\R^T:u_t\ge0,\ \textstyle\sum_{t=1}^T u_t=1\},
\]
draw $K_T^w$ independently of $\cF_T$, with
$\PP(K_T^w=t)=w_t$, and deploy $\widehat\theta_T^w=\theta_{K_T^w}$.
Conditional on the observed history $\cF_{T-1}$, the deployed parameter
therefore has distribution $\sum_{t=1}^T w_t\delta_{\theta_t}$, where
$\delta_{\theta_t}$ is the point mass at $\theta_t$. The expected deployment
gradient is
\begin{equation}
 J_T(w):=\E[g(\widehat\theta_T^w,Z_T)]
       =\sum_{t=1}^T w_t\E[\bar g_T(\theta_t)].
 \label{eq:joint-target}
\end{equation}
The population GEQ error is $\norm{J_T(w)}$. Taking the expectation before
the norm permits cancellation across checkpoints and histories.
The deployment observation is not used to select or update the deployed
checkpoint. The auxiliary iterate $\theta_{T+1}$, obtained after observing
$Z_T$, will appear only in the analysis through telescoping.

For $1\le s\le T$, write $W=T-s+1$ and let $w^{(W)}$ be uniform on
$\{s,\ldots,T\}$. We also write $K_{s,T}$ for this draw and
$\widehat\theta_{s,T}=\theta_{K_{s,T}}$ for the deployed checkpoint.

Rolling batch optimization uses a fit $\widehat b_T$ based on the
observations available before $T$, with target
$\norm{\E[g(\widehat b_T,Z_T)]}$. Section~\ref{sec:batch} defines the fit
and gives its decomposition and guarantees. \Crefrange{sec:framework}{sec:derandomization}
develop the sampling route.

\section{Exact identities for GD checkpoint sampling}
\label{sec:framework}

The update recursion gives the pathwise balance law
\begin{equation}
 \sum_{t=s}^T g(\theta_t,Z_t)
 =\frac{\theta_s-\theta_{T+1}}{\eta},\qquad 1\le s\le T.
 \label{eq:endpoint-window}
\end{equation}
To transfer this identity to evaluation at time $T$, we compare the field
driving each update with the deployment-time field at the same checkpoint.
Throughout this section, $w\in\DeltaT$ is deterministic,
$w_0=0$, and $\Delta w_t=w_t-w_{t-1}$.

\begin{theorem}[Exact decomposition for weighted checkpoint sampling]
\label{thm:joint-decomposition}
\begin{equation}
 J_T(w)
 =\frac1\eta\sum_{t=1}^T\Delta w_t\,
      \E[\theta_t-\theta_{T+1}]
  +\sum_{t=1}^Tw_t\E[(\bar g_T-\bar g_t)(\theta_t)].
 \label{eq:joint-decomposition}
\end{equation}
The first term records the weighted endpoint displacement. The second
compares the deployment-time
predictable field with the field driving each update.
\seeproof{app:proof-joint-decomposition}
\end{theorem}

\begin{remark}[The predictive laws behind the mismatch]
\label{rem:joint-predictive-laws}
After taking expectation, the field difference compares $Q_{t,T}$ and
$Q_t$, which predict the deployment and current observations from the same
information $\cF_{t-1}$:
\begin{equation}
 \E[(\bar g_T-\bar g_t)(\theta_t)]
 =\E\int g(\theta_t,z)\{Q_{t,T}-Q_t\}(dz).
 \label{eq:joint-same-information}
\end{equation}
For independent observations, these kernels are the unconditional laws
of $Z_T$ and $Z_t$. Thus the second term in
\eqref{eq:joint-decomposition} measures only the change in the observation
law; for i.i.d.\ observations, it is zero.
\seeproof{app:proof-joint-predictive-laws}
\end{remark}

\begin{corollary}[Exact decomposition for a uniform checkpoint window]
\label{cor:joint-window-decomposition}
\begin{equation}
 J_T(w^{(W)})
 =\frac{\E[\theta_s-\theta_{T+1}]}{\eta W}
  +\frac1W\sum_{t=s}^T\E[(\bar g_T-\bar g_t)(\theta_t)].
 \label{eq:joint-window-decomposition}
\end{equation}
\seeproof{app:proof-joint-window-decomposition}
\end{corollary}

The endpoint term measures average net movement of the iterates over the
window, while the mismatch term accumulates the expected differences
between past and deployment-time gradient fields at the same checkpoints.
Population GEQ follows when both contributions vanish, although the two vectors
may also cancel. A nearly stationary trajectory can have a small endpoint
term while remaining poorly adapted to a changing field. Favoring recent
checkpoints can reduce mismatch when their fields better match deployment,
but leaves fewer updates over which to average the endpoint displacement;
rapid adaptation may also increase that displacement. The decomposition
thus exposes a possible tension between update balance and responsiveness
to changes in the predictive field.

This decomposition organizes the rest of the analysis.
\Cref{sec:restoration} controls the \emph{endpoint term} through population
restorativity and moment bounds. \Cref{sec:equilibria} controls the
\emph{mismatch term} by comparing current and deployment-time predictive laws,
and then combines the two controls. For logistic, quantile, and squared
loss, \Cref{sec:examples} computes the mismatch directly from each score
and combines it with the corresponding endpoint bound.

\section{Population restorativity and endpoint control}
\label{sec:restoration}

In \cref{cor:joint-window-decomposition}, the endpoint contribution
can be controlled through
\[
 \norm{\E(\theta_s-\theta_{T+1})}
 \le\E\norm{\theta_s}+\E\norm{\theta_{T+1}}.
\]
We therefore seek first-moment bounds on the iterates.
The pathwise restorative and gradient-size conditions of
\citet{angelopoulos2025gradient} yield deterministic iterate bounds,
which also control this term. Here we instead impose curvature and
moment conditions on stochastic gradients conditionally on the past.
These conditions retain the inward-force principle while allowing
individual realized updates to point outward.

\subsection{Weak restorativity}
\label{subsec:weak-population-restorativity}

\begin{assumption}[Weak population-restorative gradient field]
\label{ass:weak-l2-restoration}
There are deterministic sequences $(h_t)_{t\ge1}$ and $(q_t)_{t\ge1}$
with $h_t,q_t\ge0$ such that, almost surely, simultaneously for every
$\theta\in\R^d$,
\begin{align}
 \E_{t-1}[\ip{g_t(\theta)}{\theta}]&\ge0
 \quad\text{whenever }\norm{\theta}>h_t,
 \label{eq:weak-population-radial}\\
 \E_{t-1}[\norm{g_t(\theta)}^2]&\le q_t.
 \label{eq:weak-population-second-moment}
\end{align}
\end{assumption}

Outside the horizon $h_t$, the update has a nonpositive conditional mean
component in the outward radial direction. The bound $q_t$ controls the
conditional second moment of the gradient. Both inequalities hold on the
same probability-one event for all $\theta$, so they apply at the
predictable iterate $\theta_t$.

\begin{unnumberedremark}
If $Z_t$ is independent of $\cF_{t-1}$, the conditional expectations in
\cref{ass:weak-l2-restoration} equal their marginal counterparts at each fixed $\theta$.
Under dependence, the marginal inequalities alone can allow linear iterate growth.
The pathwise weak restorativity and gradient bound of
\citet{angelopoulos2025gradient} imply the conditional
inequalities (Appendix~\ref{app:weak}).
\end{unnumberedremark}

\begin{theorem}[Weak population-restorative growth]
\label{thm:weak-l2-stability}
Under \cref{ass:weak-l2-restoration}, define
\begin{align}
 \mu_t&:=2\eta h_t\sqrt{q_t}+\eta^2q_t,
 \label{eq:weak-population-budget}\\
 (r_t^{\mathrm w})^2
 &:=\norm{\theta_1}^2+\sum_{j=1}^{t-1}\mu_j,
 \qquad t\ge1.
 \label{eq:def-weak-radius}
\end{align}
Then, for every $t\ge1$,
\begin{equation}
 \E\norm{\theta_t}^2\le(r_t^{\mathrm w})^2,
 \qquad
 \E\norm{\theta_t}\le r_t^{\mathrm w}.
 \label{eq:weak-l2-stability}
\end{equation}
Consequently,
\begin{equation}
 \E\left\|\frac1T\sum_{t=1}^Tg_t(\theta_t)\right\|
 \le\frac{\norm{\theta_1}+r_{T+1}^{\mathrm w}}{\eta T}.
 \label{eq:weak-expectation-guarantee}
\end{equation}
In particular, if $h_t\le\bar h$ and $q_t\le\bar q$ for every $t$, then
\begin{equation}
 \E\norm{\theta_{T+1}}
 \le
 \sqrt{\norm{\theta_1}^2+
 T(2\eta\bar h\sqrt{\bar q}+\eta^2\bar q)}
 =O(\sqrt T),
 \label{eq:weak-sqrt-T}
\end{equation}
and the right-hand side of
\eqref{eq:weak-expectation-guarantee} is $O(T^{-1/2})$.
\seeproof{app:proof-weak-l2-stability}
\end{theorem}

\subsubsection{One-dimensional weak curvature}
\label{subsec:univariate-weak-population}

In one dimension, a pathwise sign condition yields a uniform iterate bound
by induction \citep{angelopoulos2025gradient}. Suppose that, almost surely,
simultaneously for every $t$ and $\theta$, $\abs{g_t(\theta)}\le B$ and
$g_t(\theta)\theta\ge0$ whenever $\abs{\theta}>h$, for constants $B,h\ge0$.
Then
\begin{equation}
 \sup_{t\ge1}\abs{\theta_t}
 \le\max\{\abs{\theta_1},h\}+\eta B
 \quad\text{almost surely}.
 \label{eq:univariate-pathwise-envelope}
\end{equation}

When the sign condition holds only in conditional expectation, even
bounded scalar gradients can produce iterates that grow in first moment.

\begin{proposition}[Sharp full-trajectory endpoint rate under weak restorativity]
\label{prop:univariate-weak-counterexample}
There exist i.i.d.\ scalar convex losses whose selected subgradients satisfy
\cref{ass:weak-l2-restoration} with $h_t=0$ and $q_t=1$, and for which
GD started at $\theta_1=0$ satisfies, for every $\eta>0$ and $T\ge1$,
\[
 \frac1{\sqrt{3T}}
 \le \abs{J_T(w^{(T)})}
 =\frac{\abs{\E[\theta_1-\theta_{T+1}]}}{\eta T}
 =\frac{\E\abs{\theta_{T+1}}}{\eta T}
 \le\frac1{\sqrt T}.
\]
\seeproof{app:proof-univariate-weak-counterexample}
\end{proposition}

Thus the $O(\sqrt T)$ iterate first-moment bound and the $O(T^{-1/2})$
full-trajectory endpoint bound are both sharp. In this example, i.i.d.\
observations make the predictive mismatch zero. We next give two
conditions that yield a time-uniform first-moment bound.

\subsection{Strong restorativity}
\label{subsec:strong-population-restorativity}

\begin{assumption}[Strong population restorativity]
\label{ass:strong-l2-restoration}
At least one of the following two conditions holds uniformly over time.
All conditional statements hold almost surely, simultaneously for every
deterministic $\theta\in\R^d$.
\begin{enumerate}[leftmargin=3.2em]
\item[\textup{(Q)}] \emph{Quadratic population curvature.}
There are constants $a,\gamma>0$ and nonnegative deterministic sequences
$(h_t)$ and $(L_t)$ with
$\bar h:=\sup_t h_t<\infty$ and $L_{\rm in}:=\sup_t L_t<\infty$, such that
\begin{align}
 \E_{t-1}[\ip{g_t(\theta)}{\theta}]
 &\ge\max\left\{a\norm{\theta}^2,
       \gamma\E_{t-1}[\norm{g_t(\theta)}^2]\right\}
 \quad\text{whenever }\norm{\theta}>h_t,
 \label{eq:strong-quadratic-curvature}\\
 \E_{t-1}[\norm{g_t(\theta)}^2]
 &\le L_t^2
 \quad\text{whenever }\norm{\theta}\le h_t.
 \label{eq:strong-local-gradient-moment}
\end{align}
Moreover,
\begin{equation}
 0<\eta<2\gamma.
 \label{eq:strong-quadratic-step-size}
\end{equation}

\item[\textup{(R)}] \emph{Polynomial-moment radial population curvature.}
There are constants $b>0$, $p>2$, and $L_p<\infty$, and nonnegative
deterministic horizons $h_t$ with $\bar h:=\sup_t h_t<\infty$, such that
\begin{align}
 \E_{t-1}[\norm{g_t(\theta)}^p]&\le L_p^p,
 \label{eq:strong-radial-polynomial-moment}\\
 \E_{t-1}[\ip{g_t(\theta)}{\theta}]&\ge b\norm{\theta}
 \quad\text{whenever }\norm{\theta}>h_t.
 \label{eq:strong-radial-curvature}
\end{align}
\end{enumerate}
\end{assumption}

\begin{remark}[Relation to weak restorativity]
\label{rem:strong-versus-weak}
Alternative \textup{(R)} implies \cref{ass:weak-l2-restoration}, with the
same horizons $h_t$ and $q_t=L_p^2$.  Alternative \textup{(Q)} does
not imply \cref{ass:weak-l2-restoration} in general: it gives the weak
radial sign condition, but permits the stochastic-gradient second moment
to grow with $\norm{\theta}$. The proof in \proofappendix{app:strong-versus-weak}
gives a scalar counterexample.
\end{remark}

\begin{remark}[Strict step size and relation to GEQ]
\label{rem:original-geq-strong}
\begin{enumerate}[label=\textup{(\roman*)}]
\item The strict inequality in \eqref{eq:strong-quadratic-step-size}
cannot generally be relaxed: even for i.i.d.\ differentiable convex
scalar losses, the two curvature inequalities and the local moment
bound can hold at $\eta=2\gamma$ while
$\sup_t\E\abs{\theta_t}=\infty$.
\item \citet{angelopoulos2025gradient} study two pathwise conditions for
bounded iterates. The first pairs a global bound $\norm{g_t(\theta)}\le L$
with the exterior inequality $\ip{g_t(\theta)}{\theta}\ge\eta L^2/2$.
The second pairs a local gradient
bound with the exterior inequality
$\ip{g_t(\theta)}{\theta}\ge\gamma\norm{g_t(\theta)}^2$.
In the second case $\eta\le2\gamma$ suffices, including equality, because
every exterior update is nonexpansive about the origin. With uniformly bounded
horizons and the corresponding gradient bounds, each set of hypotheses
gives uniform pathwise bounds and can hold even when both \textup{(Q)}
and \textup{(R)} fail.
\end{enumerate}
\seeproof{app:original-geq-strong-details}
\end{remark}

\begin{theorem}[Strong population-restorative stability]
\label{thm:strong-l2-stability}
Under either alternative in
\cref{ass:strong-l2-restoration}, there is a finite constant
$R_\star$ such that
\begin{equation}
 \sup_{t\ge1}\E\norm{\theta_t}\le R_\star.
 \label{eq:strong-uniform-l1}
\end{equation}
The following choices are valid.
\begin{enumerate}[leftmargin=3.2em]
\item[\textup{(Q)}]
Set
\begin{equation}
 \rho_Q:=\eta a(2-\eta/\gamma)\in(0,1].
 \label{eq:strong-quadratic-rho}
\end{equation}
Then the stronger $L^2$ bound holds:
\begin{equation}
 \sup_{t\ge1}\E\norm{\theta_t}^2\le R_\star^2,
 \qquad
 R_\star^2=
 \max\left\{\norm{\theta_1}^2,
       \bar h^2+\frac{2\eta\bar hL_{\rm in}+\eta^2L_{\rm in}^2}{\rho_Q}\right\}.
 \label{eq:strong-quadratic-radius}
\end{equation}

\item[\textup{(R)}] Define
\begin{align}
 m_2&:=L_p^2,
 &R_0&:=\max\left\{\bar h,\frac{\eta m_2}{b}\right\},
 \notag\\
 a_0&:=\frac{\eta b}{2},
 &V_p&:=(\eta L_p)^p,
 \label{eq:strong-radial-constants}
\end{align}
and $d_0:=(\norm{\theta_1}-R_0)_+$.  Then
\begin{equation}
 R_\star
 :=\mathfrak C_{p,1}(a_0,R_0,V_p)+d_0.
 \label{eq:strong-radial-radius}
\end{equation}
Appendix~\ref{app:polynomial-negative-drift} expresses
$\mathfrak C_{p,1}(a_0,R_0,V_p)$ in terms of the explicit bound in the
remark following Corollary~2 of \citet{pemantle1999moment}, with $r=1$.
\end{enumerate}
\seeproof{app:proof-strong-l2-stability}
\end{theorem}

\begin{remark}[The second-moment boundary in \textup{(R)}]
\label{rem:radial-second-moment}
Condition \textup{(R)} with $p>2$ gives the time-uniform first-moment
bound \eqref{eq:strong-uniform-l1}.  If its $p$th-moment assumption is
replaced by $\E_{t-1}[\norm{g_t(\theta)}^2]\le B^2$ uniformly in
$t,\theta$, while retaining the radial inequality and bounded horizons,
then $\E\norm{\theta_T}=O(1+\log T)$.  This logarithmic order is tight,
even for scalar convex losses: an example attains
$\E\abs{\theta_T}\asymp\log T$ along an unbounded sequence of times.
Appendix~\ref{app:radial-second-moment-log-growth} proves the upper bound, and
Appendix~\ref{app:radial-second-moment-counterexample} gives the matching construction.
Thus second moments yield an
$O((1+\log T)/T)$ full-trajectory endpoint bound, rather than the
$O(T^{-1})$ bound under \textup{(R)}.
\end{remark}

\subsection{Connections with convexity and smoothness}
\label{subsec:convexity-dissipativity}

To relate the radial conditions to population risk, suppose throughout
this subsection that the conditional risk
$\bar\ell_t(\theta):=\E_{t-1}[\ell_t(\theta)]$ is finite and
convex, $\bar g_t(\theta)\in\partial\bar\ell_t(\theta)$, and zero
minimizes $\bar\ell_t$ for every $t$, almost surely.  The subgradient
inclusion follows by conditional averaging of integrable loss
subgradients.  When the risk is differentiable, it gives
$\bar g_t=\nabla\bar\ell_t$ and $\bar g_t(0)=0$.

\paragraph{Convexity, weak restorativity, and linear growth.}
The subgradient inequality gives
\[
 \E_{t-1}[\ip{g_t(\theta)}{\theta}]
 \ge\bar\ell_t(\theta)-\bar\ell_t(0)\ge0.
\]
Thus a common conditional minimizer at zero gives the weak radial sign condition
with $h_t=0$.  If, for a deterministic $b>0$ and uniformly bounded
deterministic horizons $h_t$,
\[
 \bar\ell_t(\theta)-\bar\ell_t(0)\ge b\norm{\theta}
 \quad\text{whenever }\norm{\theta}>h_t,
\]
then the same subgradient inequality gives the radial force in \textup{(R)}.
The weak and \textup{(R)} conditions also require their respective
stochastic-gradient moment bounds.

\paragraph{Strong convexity, smoothness, and \textup{(Q)}.}
If $\bar\ell_t$ is $\alpha$-strongly convex and has a
$\beta$-Lipschitz gradient, with deterministic $\alpha,\beta>0$ uniform
in $t$, strong monotonicity and co-coercivity give
\[
 \E_{t-1}[\ip{g_t(\theta)}{\theta}]
 \ge\max\left\{\alpha\norm{\theta}^2,
                    \frac1\beta\norm{\bar g_t(\theta)}^2\right\}.
\]
The second term involves the conditional mean gradient. Condition
\textup{(Q)} controls the conditional second moment of the stochastic
gradient,
\[
 \E_{t-1}[\norm{g_t(\theta)}^2]
 =\norm{\bar g_t(\theta)}^2
  +\E_{t-1}[\norm{g_t(\theta)-\bar g_t(\theta)}^2].
\]
If the variance term is bounded by a deterministic $\sigma^2<\infty$
uniformly in $t,\theta$, then \textup{(Q)} holds with $a=\alpha$ and a
sufficiently large constant horizon for every $0<\eta<2/\beta$.
Appendix~\ref{app:convexity-dissipativity} gives the constants and proof
and compares restorativity with curvature between distant points and with
dissipativity.

\section{Predictive mismatch and population gradient equilibrium}
\label{sec:equilibria}

\Cref{subsec:mismatch-bounds} studies the mismatch term in
\cref{cor:joint-window-decomposition}.
\Cref{subsec:combining-controls} combines these bounds with the endpoint
results of \cref{sec:restoration} to obtain guarantees for population GEQ.

\subsection{Comparing laws at the same checkpoint}
\label{subsec:mismatch-bounds}

Write the mismatch at checkpoint $t$ as
\begin{equation}
 r_{t,T}:=\norm{\E[(\bar g_T-\bar g_t)(\theta_t)]},\qquad t\le T.
 \label{eq:joint-mismatch-norm}
\end{equation}
By \cref{rem:joint-predictive-laws}, this quantity compares the current
and deployment-time predictive laws through their effect on the update.
A natural first approach bounds conditional moments of the stochastic
gradient uniformly over the parameter. Total variation then measures the
change in law, while the available moment determines how strongly that
change can affect the expected update.

\begin{proposition}[Moment-based total variation control]
\label{prop:joint-mismatch-envelopes}
Suppose that, for some $p>1$ and deterministic $0\le L_{\mathrm{mom}}<\infty$, almost surely,
simultaneously for every $\theta\in\R^d$,
\begin{equation}
 \E_{u-1}[\norm{g(\theta,Z_u)}^p]\le L_{\mathrm{mom}}^p,
 \qquad 1\le u\le T.
 \label{eq:mismatch-envelope-moment}
\end{equation}
Writing $\TV(P,Q)=\sup_A|P(A)-Q(A)|$, we have
\begin{equation}
 r_{t,T}\le 2L_{\mathrm{mom}}\E[\TV(Q_{t,T},Q_t)^{1-1/p}].
 \label{eq:joint-kernel-envelopes}
\end{equation}
If instead $\norm{g(\theta,Z_u)}\le L_{\mathrm{mom}}$ almost surely, simultaneously
for every $\theta$ and $u\le T$, the stronger bound
$r_{t,T}\le2L_{\mathrm{mom}}\E\TV(Q_{t,T},Q_t)$ holds.
\seeproof{app:proof-joint-mismatch-envelopes}
\end{proposition}

Logistic and quantile gradients satisfy
$\norm{g(\theta,(x,y))}\le\norm x$ and
$\norm{g(\theta,(x,y))}\le B_\tau\norm x$, respectively. Conditional
feature moments therefore verify \eqref{eq:mismatch-envelope-moment}
for these losses. Squared-loss gradients can grow with $\norm\theta$,
so their conditional moments need a different bound.

When the predictable field is affine in the parameter, we can instead
track changes in its matrix and offset. A matrix change can have a larger
effect when the checkpoint has a larger norm, so a
second-moment bound on that norm replaces the uniform gradient-moment bound.
The next result separates this checkpoint size from the change in the
field coefficients. Here $\op{\cdot}$ denotes the operator norm.

\begin{proposition}[Affine fields and checkpoint moments]
\label{prop:affine-mismatch}
Suppose
\[
 \bar g_u(\theta)=A_u\theta+c_u,
\]
where $A_u$ and $c_u$ are square-integrable, $\cF_{u-1}$-measurable
matrix and vector coefficients. Suppose
$\E\norm{\theta_t}^2\le a_t^2$ for deterministic $a_t<\infty$.
Set $A_{t,T}=\E_{t-1}[A_T]$. Then
\begin{equation}
 r_{t,T}\le
 a_t\{\E\op{A_{t,T}-A_t}^2\}^{1/2}
 +\norm{\E(c_T-c_t)}.
 \label{eq:affine-mismatch}
\end{equation}
\seeproof{app:proof-affine-mismatch}
\end{proposition}

This comparison allows gradients to grow linearly with the parameter;
it requires control of the field coefficients and the checkpoint moment.
For squared loss, $A_u$ is the conditional feature second-moment
matrix and $c_u=-A_u\theta_u^*$, where $\theta_u^*$ is the conditional best
linear predictor. The offset vanishes when $\theta_u^*\equiv0$.

More generally, a direct comparison between times $t$ and $T$ may be
unavailable even when successive fields change little. We can then
telescope the field changes, keeping the evaluation checkpoint fixed
throughout. The following bound accumulates these increments; in a
suffix average, an increment contributes once for each earlier checkpoint
in the window.

\begin{proposition}[Incremental mismatch at the checkpoints]
\label{prop:joint-increments}
Fix $1\le s\le T$. If deterministic $\kappa_u\ge0$ satisfy
\begin{equation}
 \norm{\E[(\bar g_{u+1}-\bar g_u)(\theta_t)]}\le\kappa_u,
 \qquad s\le t\le u<T,
 \label{eq:checkpoint-increments}
\end{equation}
then
\begin{equation}
 r_{t,T}\le\sum_{u=t}^{T-1}\kappa_u,\qquad
 \frac1W\sum_{t=s}^T r_{t,T}
 \le\frac1W\sum_{u=s}^{T-1}(u-s+1)\kappa_u.
 \label{eq:joint-incremental-envelope}
\end{equation}
\seeproof{app:proof-joint-increments}
\end{proposition}

The expectation in \eqref{eq:checkpoint-increments} is evaluated at the
actual random checkpoint. A bound that holds only after expectation at
every fixed deterministic parameter does not suffice. The proof gives
a scalar convex-loss counterexample.

\subsection{Combining endpoint and mismatch control}
\label{subsec:combining-controls}

\begin{corollary}[Population GEQ from endpoint and mismatch control]
\label{cor:restoration-population-geq}
For uniform sampling from $\{s,\ldots,T\}$, with $W=T-s+1$,
\begin{equation}
 \norm{J_T(w^{(W)})}
 \le\frac{\norm{\E(\theta_s-\theta_{T+1})}}{\eta W}
       +\frac1W\sum_{t=s}^T r_{t,T}.
 \label{eq:joint-envelope-bound}
\end{equation}
Consequently,
\begin{equation}
 \norm{J_T(w^{(W)})}
 \le\frac1W\sum_{t=s}^T r_{t,T}
 +\begin{cases}
 (r_s^{\mathrm w}+r_{T+1}^{\mathrm w})/(\eta W),
       &\text{under \cref{thm:weak-l2-stability}},\\[1mm]
 2R_\star/(\eta W),
       &\text{under \cref{thm:strong-l2-stability}}.
 \end{cases}
 \label{eq:joint-restoration-geq}
\end{equation}
Here $r_t^{\mathrm w}$ is defined in \eqref{eq:def-weak-radius}, and
$R_\star$ is any valid radius in \cref{thm:strong-l2-stability}.
\seeproof{app:proof-restoration-population-geq}
\end{corollary}

For $W=T$, uniformly bounded weak horizons and gradient second moments
give an $O(T^{-1/2})$ endpoint contribution; either strong alternative
gives $O(T^{-1})$. These are rates for the endpoint contribution. Population
GEQ follows if the average mismatch bound also vanishes.
For a recent window, the weak numerator can still be of order $\sqrt T$,
whereas strong restoration bounds it independently of the start time.
Under the second-moment variant of \textup{(R)} in
\cref{rem:radial-second-moment}, the endpoint contribution is instead
$O((1+\log T)/W)$ for any suffix ending at $T$.

\begin{corollary}[Bounded incremental mismatch]
\label{cor:bounded-incremental-drift}
Under strong restoration with radius $R_\star$, if
\eqref{eq:checkpoint-increments} holds with $\kappa_u\le\bar\kappa$,
then
\begin{equation}
 \norm{J_T(w^{(W)})}
 \le\frac{2R_\star}{\eta W}+\frac{\bar\kappa(W-1)}2.
 \label{eq:strong-joint-drift-window}
\end{equation}
\seeproof{app:proof-bounded-incremental-drift}
\end{corollary}

A longer window reduces the endpoint cost but includes older predictive
fields. For $\bar\kappa>0$, balancing the two terms suggests
$W$ of order $\sqrt{R_\star/(\eta\bar\kappa)}$ when this lies between
$1$ and $T$. If the increments vanish throughout the prefix, $W=T$
gives an $O(T^{-1})$ bound.

\section{Examples}
\label{sec:examples}

This section studies three standard linear-prediction models. In each
case $Z_t=(X_t,Y_t)$ with $X_t\in\R^d$. For endpoint control, we verify the strong
population-restorative conditions of \cref{thm:strong-l2-stability} for
each loss. We compute predictive mismatch directly from each score, which
can give sharper bounds than the general estimates in \cref{sec:equilibria}.
For uniform sampling from $\{s,\ldots,T\}$, with $W=T-s+1$, the mismatch
vector in \eqref{eq:joint-window-decomposition} is
\[
 \frac1W\sum_{t=s}^T d_{t,T},\qquad
 d_{t,T}:=\E[(\bar g_T-\bar g_t)(\theta_t)].
\]
To compute each contribution, we compare the two observations given the
history available at the checkpoint. Write
$\nu_t=\mathcal L(X_t\mid\cF_{t-1})$ and
$\nu_{t,T}=\mathcal L(X_T\mid\cF_{t-1})$ for their feature laws.
A fixed conditional feature law means that $\nu_u=\nu_X$ almost surely for
$s\le u\le T$ and a common deterministic law $\nu_X$.

Each mismatch identity requires only the integrability stated in its
proposition. For endpoint control, we write $\theta_t^*$ for a conditional
population minimizer. We assume a uniform bound on $\norm{\theta_t^*}$ for
logistic and quantile loss and derive one from moment conditions for squared loss.

\subsection{Small-ball and moment conditions}
\label{subsec:feature-conditions}

For logistic and quantile loss, the small-ball condition supplies the
directional mass needed for radial curvature, and the moment bound
controls the tails of the stochastic gradient.

\begin{definition}[Small-ball condition]
\label{def:small-ball}
For constants $\kappa_0>0$ and $\pi_0\in(0,1]$, the feature sequence satisfies
$\operatorname{SB}(\kappa_0,\pi_0)$ if, almost surely, for every $t$,
\begin{equation}
 \inf_{\norm u=1}
 \PP\bigl(\abs{u^\top X_t}\ge\kappa_0\mid\cF_{t-1}\bigr)
 \ge\pi_0.
 \label{eq:small-ball}
\end{equation}
\end{definition}

\begin{definition}[Conditional moment bound]
\label{def:feature-moment}
For $p>2$ and a constant $0\le L_X<\infty$, the feature sequence satisfies
$\operatorname{PM}_p(L_X)$ if, almost surely, for every $t$,
\begin{equation}
 \E_{t-1}[\norm{X_t}^p]\le L_X^p.
 \label{eq:feature-polynomial-moment}
\end{equation}
\end{definition}

\begin{lemma}[Small-ball condition and second moments]
\label{lem:small-ball}
Suppose $\operatorname{PM}_p(L_X)$ holds for some $p>2$. Then
$\operatorname{SB}(\kappa_0,\pi_0)$ holds for some constants
$\kappa_0,\pi_0>0$ if and only if there is a constant $\alpha>0$ such that,
almost surely, for every $t$,
\[
 \Sigma_t:=\E_{t-1}[X_tX_t^\top]\succeq\alpha I.
\]
\seeproof{app:proof-small-ball}
\end{lemma}

\begin{remark}[Gaussian and Student-$t$ features]
\label{rem:feature-designs}
Suppose that, given $\cF_{t-1}$, $X_t$ has a centered Gaussian or
standardized multivariate Student-$t_\nu$ law with covariance $\Sigma_t$,
where $\Sigma_t\succeq\alpha I$ and $\operatorname{tr}(\Sigma_t)\le S$
almost surely for every $t$, for constants $\alpha>0$ and $S<\infty$.
Both designs satisfy the small-ball condition. The moment bound holds
for every $p>2$ for Gaussian features and every $2<p<\nu$ for
Student-$t$ features with fixed $\nu>2$.
\seeproof{app:design-certificates}
\end{remark}

\subsection{Logistic loss}
\label{subsec:logistic-example}

Consider hard-label logistic loss
\begin{equation}
 \ell(\theta;(x,y))=\log(1+e^{x^\top\theta})-yx^\top\theta,
 \qquad y\in\{0,1\},
 \label{eq:logistic-loss}
\end{equation}
with $\sigmoid(a)=(1+e^{-a})^{-1}$ and stochastic gradient
\begin{equation}
 g_t(\theta)=\{\sigmoid(X_t^\top\theta)-Y_t\}X_t.
 \label{eq:logistic-gradient}
\end{equation}
Write
\[
 p_t(x):=\PP(Y_t=1\mid\cF_{t-1},X_t=x).
\]

\begin{proposition}[Endpoint control for logistic loss]
\label{prop:logistic-unbounded}
Assume $\operatorname{SB}(\kappa_0,\pi_0)$ and
$\operatorname{PM}_p(L_X)$ for some $p>2$.  Suppose there is a
$\cF_{t-1}$-measurable vector $\theta_t^*$ such that, almost surely and
uniformly in $t$,
\begin{align}
 \norm{\theta_t^*}&\le B,
 \label{eq:logistic-minimizer-bound}\\
 \E_{t-1}[g_t(\theta_t^*)]&=0,
 \label{eq:logistic-score-condition}
\end{align}
where $B<\infty$ is a nonnegative constant.
For any fixed $r_0>0$, set
\begin{equation}
 \begin{gathered}
 K:=L_X\sqrt{\frac{2}{\pi_0}},
 \qquad
 b_0:=\frac{\pi_0\kappa_0^2r_0}{2}
       \sigmoid'\!\bigl(K(B+r_0)\bigr),\\
 b_{\rm log}:=\frac{b_0}{2},
 \qquad
 h_{\rm log}:=\max\left\{B+r_0,\,
                 2B\left(1+\frac{L_X}{b_0}\right)\right\}.
 \end{gathered}
 \label{eq:logistic-radial-constants}
\end{equation}
Then strong condition \textup{(R)} holds with
\begin{equation}
 (b,\bar h,p,L_p)=(b_{\rm log},h_{\rm log},p,L_X).
 \label{eq:logistic-strong-parameters}
\end{equation}
For every fixed $\eta>0$, define
\begin{equation}
 \begin{aligned}
 R_{0,\mathrm{log}}&:=\max\left\{h_{\rm log},
                            \frac{\eta L_X^2}{b_{\rm log}}\right\},\\
 R_{\rm log}&:=
 \mathfrak C_{p,1}\!\left(\frac{\eta b_{\rm log}}{2},
                         R_{0,\mathrm{log}},(\eta L_X)^p\right)
 +(\norm{\theta_1}-R_{0,\mathrm{log}})_+.
 \end{aligned}
 \label{eq:logistic-expectation-radius}
\end{equation}
Here $\mathfrak C_{p,1}$ is the constant in \Cref{thm:strong-l2-stability}.
Then
\begin{equation}
 \sup_{t\ge1}\E\norm{\theta_t}\le R_{\rm log}.
 \label{eq:logistic-strong-guarantee}
\end{equation}
No restriction on the successive changes of $\theta_t^*$ is required.
\seeproof{app:proof-logistic-unbounded}
\end{proposition}

\begin{remark}[Population score equation and misspecification]
\label{rem:logistic-score-misspecification}
The \emph{conditional population score equation}
\eqref{eq:logistic-score-condition} is equivalent to
\[
 \theta_t^*\in\arg\min_{w\in\R^d}
       \E_{t-1}[\ell(w;(X_t,Y_t))].
\]
Thus the conditional minimizer may vary with time and the observed
past.  The score equation is strictly weaker than conditional
well-specification,
$p_t(X_t)=\sigmoid(X_t^\top \theta_t^*)$ almost surely.
Indeed, i.i.d. data with an intercept, bounded features, and
$\E[XX^\top]\succ0$ can satisfy the score equation at $\theta_t^*=0$
while no $\theta$ satisfies
$\PP(Y=1\mid X)=\sigmoid(X^\top\theta)$ almost surely.
\seeproof{app:proof-logistic-score-misspecification}
\end{remark}

\begin{proposition}[Exact mismatch for logistic loss]
\label{prop:log-j}
If $\E\norm{X_u}<\infty$ for $s\le u\le T$, the contribution from
checkpoint $t$ is
\begin{equation}
 d_{t,T}
 =\E[X_tY_t]-\E[X_TY_T]
  +\E\!\int x\,\sigmoid(x^\top\theta_t)\,(\nu_{t,T}-\nu_t)(dx).
 \label{eq:log-exact-mismatch}
\end{equation}
\seeproof{app:proof-log-j}
\end{proposition}

\begin{remark}[A fixed conditional feature law]
\label{rem:log-special}
If the conditional feature law is fixed at $\nu_X$, the tower property gives
$\nu_{t,T}=\nu_t=\nu_X$. Hence
\[
 d_{t,T}=\E[X_tY_t]-\E[X_TY_T].
\]
The window mismatch is the average historical label--feature moment
minus its deployment value.
\end{remark}

\begin{corollary}[Population GEQ for logistic checkpoints]
\label{cor:logistic-population-geq}
Under the assumptions of \Cref{prop:logistic-unbounded}, for every fixed
$\eta>0$,
\begin{equation}
 \norm{J_T(w^{(W)})}
 \le \frac{2R_{\rm log}}{\eta W}
    +\left\|\frac1W\sum_{t=s}^T d_{t,T}\right\|,
 \label{eq:log-final-j}
\end{equation}
with $d_{t,T}$ given by \eqref{eq:log-exact-mismatch}.
\seeproof{app:proof-log-final}
\end{corollary}

\subsection{Quantile loss}
\label{subsec:quantile-example}

Fix $\tau\in(0,1)$ and let
\begin{equation}
 \ell(\theta;(x,y))=\rho_\tau(y-x^\top\theta),
 \qquad
 \rho_\tau(u):=u\{\tau-\ind{u<0}\}.
 \label{eq:quantile-loss}
\end{equation}
At a point of nondifferentiability, select the valid subgradient
\begin{equation}
 g_t(\theta)
 =X_t\{\ind{Y_t\le X_t^\top\theta}-\tau\}.
 \label{eq:quantile-gradient}
\end{equation}
Set
\[
 B_\tau:=\max\{\tau,1-\tau\},
 \qquad
 F_t(s\mid x):=\PP(Y_t\le s\mid\cF_{t-1},X_t=x).
\]
For endpoint control, assume the centered conditional risk admits a minimizer
and choose a
$\cF_{t-1}$-measurable vector
\begin{equation}
 \theta_t^*\in\arg\min_{w\in\R^d}
 \E_{t-1}[\ell(w;(X_t,Y_t))-\ell(0;(X_t,Y_t))].
 \label{eq:quantile-population-minimizer}
\end{equation}
Centering makes this risk finite whenever
$\E_{t-1}[\norm{X_t}]<\infty$, and does not change the minimizers
when the ordinary conditional risk is finite.
The predictor $X_t^\top \theta_t^*$ need not be a conditional
$\tau$-quantile given $(\cF_{t-1},X_t)$.

\begin{proposition}[Endpoint control for quantile loss]
\label{prop:quantile-unbounded}
Assume $\operatorname{SB}(\kappa_0,\pi_0)$ and
$\operatorname{PM}_p(L_X)$ for some $p>2$.  Suppose, almost surely and
uniformly in $t$,
\begin{equation}
 \norm{\theta_t^*}\le B,
 \label{eq:quantile-minimizer-bound}
\end{equation}
where $B<\infty$ is a nonnegative constant.
Suppose also that predictable $c_t,\delta_t$ satisfy, almost surely
and uniformly in $t$,
\begin{equation}
 0<c_t\le\bar c<\infty,\qquad
 0<\underline\delta\le\delta_t\le\min\{\tau,1-\tau\},
 \label{eq:quantile-margin-parameters}
\end{equation}
for deterministic $\bar c,\underline\delta>0$, such that
\begin{equation}
 \begin{aligned}
 F_t(X_t^\top \theta_t^*-c_t\mid X_t)&\le\tau-\delta_t,\\
 F_t(X_t^\top \theta_t^*+c_t\mid X_t)&\ge\tau+\delta_t.
 \end{aligned}
 \label{eq:quantile-cdf-margin}
\end{equation}
Set
\begin{equation}
 \begin{gathered}
 b_0:=\pi_0\underline\delta\kappa_0,\qquad
 b_{\rm q}:=\frac{b_0}{2},\\
 h_{\rm q}:=
 \frac{2\{(b_0+B_\tau L_X)B+
                 (\underline\delta+B_\tau)\bar c\}}{b_0}.
 \end{gathered}
 \label{eq:quantile-radial-constants}
\end{equation}
Then strong condition \textup{(R)} holds with
\begin{equation}
 (b,\bar h,p,L_p)=(b_{\rm q},h_{\rm q},p,B_\tau L_X).
 \label{eq:quantile-strong-parameters}
\end{equation}
For every fixed $\eta>0$, define
\begin{equation}
 \begin{aligned}
 R_{0,\mathrm{q}}&:=\max\left\{h_{\rm q},
                         \frac{\eta B_\tau^2L_X^2}{b_{\rm q}}\right\},\\
 R_{\rm q}&:=
 \mathfrak C_{p,1}\!\left(\frac{\eta b_{\rm q}}{2},
                         R_{0,\mathrm{q}},(\eta B_\tau L_X)^p\right)
 +(\norm{\theta_1}-R_{0,\mathrm{q}})_+.
 \end{aligned}
 \label{eq:quantile-expectation-radius}
\end{equation}
Then
\begin{equation}
 \sup_{t\ge1}\E\norm{\theta_t}\le R_{\rm q}.
 \label{eq:quantile-strong-guarantee}
\end{equation}
No restriction on the successive changes of $\theta_t^*$ is required.
\seeproof{app:proof-quantile-unbounded}
\end{proposition}

\begin{remark}[The CDF margin]
\label{rem:quantile-cdf-margin}
Compared with the logistic bound in \Cref{prop:logistic-unbounded}, the
quantile bound in \Cref{prop:quantile-unbounded} additionally requires the
CDF margin \eqref{eq:quantile-cdf-margin}. A similar separation appears in
classification, where Massart's noise condition keeps the conditional class
probability uniformly away from $1/2$ \citep[Section~3.2]{rigollet2015lecture4}.
Here the conditional CDF must rise from at most $\tau-\delta_t$ to at
least $\tau+\delta_t$ across a band centered at $X_t^\top\theta_t^*$,
an increase of at least $2\underline\delta$ over a width of at most
$2\bar c$. With only the other assumptions, even independent observations
with $X_t=1$ and unique median zero at every time can yield
$\sup_t\E\abs{\theta_t}=\infty$.
\seeproof{app:proof-quantile-bounded-minimizers}
\end{remark}

\begin{proposition}[Exact mismatch for quantile loss]
\label{prop:q-j}
Write $F_{t,T}(a\mid x)=\PP(Y_T\le a\mid\cF_{t-1},X_T=x)$.
If $\E\norm{X_u}<\infty$ for $s\le u\le T$, the contribution from
checkpoint $t$ is
\begin{equation}
 \begin{aligned}
 d_{t,T}
  =\E\bigg[&\int x\{F_{t,T}(x^\top\theta_t\mid x)-\tau\}\,\nu_{t,T}(dx)\\
            &-\int x\{F_t(x^\top\theta_t\mid x)-\tau\}\,\nu_t(dx)\bigg].
 \end{aligned}
 \label{eq:q-exact-mismatch}
\end{equation}
\seeproof{app:proof-q-j}
\end{proposition}

\begin{remark}[A fixed conditional feature law]
\label{rem:q-special}
If the conditional feature law is fixed at $\nu_X$, then
\[
 d_{t,T}=\E\!\int x\{F_{t,T}(x^\top\theta_t\mid x)
                    -F_t(x^\top\theta_t\mid x)\}\,\nu_X(dx).
\]
The CDF difference is the change in conditional coverage at the
checkpoint's predicted threshold $x^\top\theta_t$.
\end{remark}

\begin{corollary}[Population GEQ for quantile checkpoints]
\label{cor:quantile-population-geq}
Under the assumptions of \Cref{prop:quantile-unbounded}, for every fixed
$\eta>0$,
\begin{equation}
 \norm{J_T(w^{(W)})}
 \le \frac{2R_{\rm q}}{\eta W}
    +\left\|\frac1W\sum_{t=s}^T d_{t,T}\right\|,
 \label{eq:q-final-j}
\end{equation}
with $d_{t,T}$ given by \eqref{eq:q-exact-mismatch}.
\seeproof{app:proof-q-final}
\end{corollary}

\subsection{Squared loss}
\label{subsec:squared-example}

Consider squared loss and its stochastic gradient,
\begin{equation}
 \ell(\theta;(x,y))=\frac12(x^\top\theta-y)^2,
 \qquad
 g_t(\theta)=X_t(X_t^\top\theta-Y_t).
 \label{eq:squared-model}
\end{equation}
Write $m_t(x)$ and $\sigma_t(x)^2$ for the conditional mean and variance
of $Y_t$ given $(\cF_{t-1},X_t=x)$, and let
$\Sigma_t=\E_{t-1}[X_tX_t^\top]$. When the conditional second moments
of $X_t$ and $Y_t$ are finite and $\Sigma_t\succ0$, the conditional
best linear predictor is
\begin{equation}
 \theta_t^*:=\arg\min_{w\in\R^d}\E_{t-1}[(Y_t-X_t^\top w)^2]
 =\Sigma_t^{-1}\E_{t-1}[X_tY_t].
 \label{eq:squared-projection}
\end{equation}
It may vary with time and the observed past.

\begin{proposition}[Endpoint control for squared loss]
\label{prop:squared-unbounded}
Suppose $\Sigma_t\succeq\alpha I$ for some $\alpha>0$ and
\begin{equation}
 \E_{t-1}[\norm{X_t}^4]\le K_X^4,\qquad
 \E_{t-1}[|m_t(X_t)|^4]\le K_m^4,\qquad
 \E_{t-1}[\sigma_t(X_t)^4]\le K_\sigma^4,
 \label{eq:squared-scalar-fourth-moments}
\end{equation}
almost surely for every $t$, with finite deterministic constants
$K_X,K_m,K_\sigma\ge0$. Then $\norm{\theta_t^*}\le K_m/\sqrt\alpha$.
Set $\beta=K_X^4/\alpha$ and $C=K_X\sqrt{K_m^2+K_\sigma^2}$.
For every $0<\eta<2/\beta$, strong condition \textup{(Q)} holds with
$a=\alpha/2$ and any $\eta/2<\gamma<1/\beta$. With
$\rho_{\rm sq}:=\eta(2-\eta\beta)\alpha\in(0,1]$, the iterates satisfy
\begin{equation}
 \sup_{t\ge1}\E\norm{\theta_t}\le R_{\rm sq}
 :=\max\left\{\norm{\theta_1},
           \frac{\eta C}{1-\sqrt{1-\rho_{\rm sq}}}\right\}.
 \label{eq:squared-strong-bound}
\end{equation}
The gradient second moment grows at least quadratically along each ray,
so the uniform moment bound in \eqref{eq:weak-population-second-moment}
fails.
\seeproof{app:proof-squared-unbounded}
\end{proposition}

\begin{remark}[More general moment conditions]
\label{rem:squared-general-conditions}
More generally, let $M_t:=\E_{t-1}[\norm{X_t}^2X_tX_t^\top]$ and
$\mathfrak r_t(x):=m_t(x)-x^\top\theta_t^*$. Suppose that, almost surely
for every $t$, $\E_{t-1}[Y_t^2]<\infty$ and
\begin{align}
 \Sigma_t&\succeq\alpha I,\qquad M_t\preceq\beta\Sigma_t,\qquad
          \norm{\theta_t^*}\le B,\label{eq:squared-fourth-domination}\\
 \E_{t-1}[\mathfrak r_t(X_t)^2\norm{X_t}^2]&\le A^2,\qquad
 \E_{t-1}[\sigma_t(X_t)^2\norm{X_t}^2]\le N^2,
 \label{eq:squared-weighted-noise}
\end{align}
for constants $\alpha,\beta>0$ and $A,N,B\ge0$ finite.
The same strong restorative condition and iterate bound
\eqref{eq:squared-strong-bound} hold for every $0<\eta<2/\beta$, using
these $\alpha,\beta$ and $C=\beta B+\sqrt{A^2+N^2}$.
\seeproof{app:proof-squared-general-conditions}
\end{remark}

\begin{proposition}[Exact mismatch for squared loss]
\label{prop:sq-j}
Write $\Sigma_{t,T}=\E_{t-1}[X_TX_T^\top]$. If $X_uY_u$ and
$\norm{X_u}^2(1+\norm{\theta_t})$ are integrable for $u=t,T$,
the contribution from checkpoint $t$ is
\begin{equation}
 d_{t,T}
 =\E[X_tY_t]-\E[X_TY_T]+\E[(\Sigma_{t,T}-\Sigma_t)\theta_t].
 \label{eq:sq-exact-mismatch}
\end{equation}
\seeproof{app:proof-sq-j}
\end{proposition}

\begin{remark}[A fixed conditional feature law]
\label{rem:sq-special}
If the conditional feature law is fixed at $\nu_X$, then
\[
 d_{t,T}=\E[X_tY_t]-\E[X_TY_T].
\]
For squared loss, a common conditional second-moment matrix
$\Sigma_u=\Sigma$ already suffices, since $\Sigma_{t,T}=\E_{t-1}[\Sigma_T]$.
\end{remark}

\begin{corollary}[Population GEQ for squared-loss checkpoints]
\label{cor:squared-population-geq}
Under the conditions of \Cref{prop:squared-unbounded} or
\Cref{rem:squared-general-conditions}, use the corresponding $\beta,C$.
For $0<\eta<2/\beta$,
\begin{equation}
 \norm{J_T(w^{(W)})}
 \le \frac{2R_{\rm sq}}{\eta W}
    +\left\|\frac1W\sum_{t=s}^T d_{t,T}\right\|,
 \label{eq:sq-final-j}
\end{equation}
with $d_{t,T}$ given by \eqref{eq:sq-exact-mismatch}.
\seeproof{app:proof-sq-final}
\end{corollary}

\section{Derandomization}
\label{sec:derandomization}

Checkpoint sampling exploits cancellation among gradients. Averaging the
parameters need not preserve this cancellation, even when convexity of
the loss guarantees no greater loss than sampling. For canonical
generalized linear models (GLMs), we can instead average the predicted means: this preserves
the sampled residual moments exactly and, under an additional convexity
condition, does not increase loss.

\subsection{Mean averaging preserves gradient equilibrium}

Consider a canonical GLM loss with log-partition function $b$. Write
$s_\theta(x)=x^\top\theta$ and $\mu_\theta(x)=b'(s_\theta(x))$.
Omitting a common positive scale factor and parameter-independent terms,
\begin{equation}
 \ell(\theta;x,y)=b(x^\top\theta)-yx^\top\theta,
 \qquad g(\theta;x,y)=x\{\mu_\theta(x)-y\}.
 \label{eq:derand-glm}
\end{equation}
Assume $b\in C^2(I)$ and $b''>0$ on an open interval $I$, and that all
checkpoint linear predictors lie in $I$ on the covariate domain of interest.
For the deterministic weights $w\in\DeltaT$, define
\begin{equation}
 \bar\mu_T^w(x):=\sum_{t=1}^T w_t\mu_{\theta_t}(x),
 \qquad
 \bar s_T^w(x):=(b')^{-1}(\bar\mu_T^w(x)).
 \label{eq:derand-mean}
\end{equation}
The mean domain $\mathcal M=b'(I)$ is an interval, so the inverse is
well-defined. The prediction rule is determined by $\cF_{T-1}$ and
evaluated at $X_T$ without observing $Y_T$; only the mean is needed for
prediction. Extend the notation $g$ to a mean predictor $m$ by writing
$g(m;x,y):=x\{m(x)-y\}$, the same residual score as in
\eqref{eq:derand-glm}.

\begin{proposition}[Exact preservation of residual moments]
\label{prop:derand-preservation}
For every realized history and admissible $(x,y)$,
\begin{equation}
 g(\bar\mu_T^w;x,y)=\sum_{t=1}^T w_tg(\theta_t;x,y).
 \label{eq:derand-score}
\end{equation}
Consequently, $\E[g(\bar\mu_T^w;X_T,Y_T)]=J_T(w)$. The same
pointwise identity also preserves the conditional residual vector
$\sum_t w_t\bar g_T(\theta_t)$ given $\cF_{T-1}$.
\seeproof{app:proof-derand-preservation}
\end{proposition}

Thus the bounds on $J_T(w)$ transfer directly, with their original
assumptions. No correctly specified GLM data law is needed for the identity.
In general, $\bar s_T^w(x)$ is not linear in $x$, so the aggregate
is a prediction function rather than a single GLM coefficient vector.

\subsection{Loss improvement}

Write the loss in mean coordinates as
$L(\mu;y):=b((b')^{-1}(\mu))-y(b')^{-1}(\mu)$, for $\mu\in\mathcal M$.
Convexity of $b$ alone makes the loss convex in the linear predictor,
but need not make $L$ convex in the mean.

\begin{proposition}[Loss improvement and a sufficient condition]
\label{prop:derand-loss}
If $L(\cdot;y)$ is convex on $\mathcal M$ for each allowed response
$y\in\mathcal Y$, then, for every history and admissible $(x,y)$,
\begin{equation}
 L(\bar\mu_T^w(x);y)
 \le\sum_{t=1}^T w_t\ell(\theta_t;x,y).
 \label{eq:derand-loss}
\end{equation}
In particular, mean averaging has no greater expected loss than
checkpoint sampling with the same weights, also conditional on
$\cF_{T-1}$, whenever the losses are integrable.
A sufficient condition for this convexity is that $b\in C^4(I)$,
$b''$ is log-concave on $I$, and
$\mathcal Y\subseteq\overline{\mathcal M}$.
\seeproof{app:proof-derand-loss}
\end{proposition}

\begin{proposition}[Gaussian, Bernoulli, Poisson, and Gamma losses]
\label{prop:derand-families}
Gaussian loss with fixed variance, Bernoulli loss, and Poisson loss
satisfy the sufficient condition in \cref{prop:derand-loss} on their
full natural and mean domains. Their mean averages therefore preserve
the residual moments and satisfy \eqref{eq:derand-loss}. Gaussian mean
averaging coincides with parameter averaging. Gamma loss with fixed
shape has $b''$ that is not log-concave, and its mean-space loss,
proportional to $\log\mu+y/\mu$, is not globally convex. Its mean average still
satisfies \eqref{eq:derand-score}, but \eqref{eq:derand-loss} need not hold.
\seeproof{app:proof-derand-families}
\end{proposition}

\section{Rolling batch optimization}
\label{sec:batch}

GD checkpoint sampling and rolling batch optimization provide two complementary
routes to instantaneous population gradient equilibrium. The first starts
from gradient balance along an online trajectory and the second from
gradient balance on a fitted sample.

At a fixed deployment time, the batch analysis must account for the use
of the same observations to fit the parameter and evaluate the historical
gradients. We isolate this estimation term, give conditions under which it
is small, and separate it from the mismatch between historical and
deployment populations. \Cref{subsec:batch-comparison} closes the section
with a comparison of the two deployment rules.

\subsection{From empirical balance to the deployment gradient}
\label{subsec:batch-decomposition}

Retain the filtration $\cF_t$, update field $g_t(\theta)=g(\theta,Z_t)$,
and conditional laws $Q_t=\mathcal L(Z_t\mid\cF_{t-1})$ from
\cref{sec:setup}, so that
$\bar g_t(\theta)=\int g(\theta,z)Q_t(dz)$.
For deterministic $1\le s<T$, let $I=\{s,\ldots,T-1\}$ be the training
window, $n=T-s$ its length, and $\bar g_I=n^{-1}\sum_{t\in I}\bar g_t$
its average population field. The rolling fit is
\begin{equation}
 \widehat b_T\in\arg\min_{\theta\in\R^d}
       \frac1n\sum_{t\in I}\ell(\theta;Z_t).
 \label{eq:batch-fit}
\end{equation}
Whenever we use \eqref{eq:batch-fit}, a finite, measurable minimizer is
assumed to exist. The decomposition below also applies to any other
$\cF_{T-1}$-measurable fit, including approximate, constrained, and
regularized fits. As for checkpoint sampling, the target is
\begin{equation}
 J_T^{\mathrm{bat}}:=\E[g(\widehat b_T,Z_T)]
                    =\E[\bar g_T(\widehat b_T)],
 \label{eq:batch-target}
\end{equation}
with expectation taken before the norm. The observation $Z_T$ is used
only for evaluation. All displayed random gradients are assumed
integrable, and conditional fields are fixed jointly measurable versions
whose stated parameter-uniform properties hold on a common
probability-one event.

\begin{theorem}[Exact batch decomposition]
\label{thm:batch-decomposition}
For every such fit,
\begin{equation}
 \begin{split}
 J_T^{\mathrm{bat}}
 ={}&\underbrace{\frac1n\sum_{t=s}^{T-1}\E[g_t(\widehat b_T)]}
                  _{\text{empirical residual}}
  +\underbrace{\frac1n\sum_{t=s}^{T-1}
       \E[\bar g_t(\widehat b_T)-g_t(\widehat b_T)]}_{\text{estimation term}}\\
 &+\underbrace{\frac1n\sum_{t=s}^{T-1}
       \E[\bar g_T(\widehat b_T)-\bar g_t(\widehat b_T)]}_{\text{field mismatch}}.
 \end{split}
 \label{eq:batch-decomposition}
\end{equation}
For an exact unconstrained minimizer of a differentiable empirical
loss, $n^{-1}\sum_{t=s}^{T-1}g_t(\widehat b_T)=0$, so the first term vanishes.
\seeproof{app:batch-decomposition}
\end{theorem}

For each fixed $\theta$, $\E[\bar g_t(\theta)-g_t(\theta)]=0$.
This need not remain true at $\widehat b_T$, which uses $Z_t$ in its fit.
Here $\bar g_t(\widehat b_T)$ means evaluation of the conditional field at the
fitted parameter; it is generally not
$\E[g(\widehat b_T,Z_t)\mid\cF_{t-1}]$.
In contrast, an online checkpoint $\theta_t$ is determined before
observing $Z_t$, and therefore
$\E[\bar g_t(\theta_t)-g_t(\theta_t)]=0$.
For uniform checkpoint sampling over $\{T-W+1,\ldots,T\}$,
\eqref{eq:joint-window-decomposition} can also be written as
\[
 J_T(w^{(W)})
 =\frac{\E[\theta_{T-W+1}-\theta_{T+1}]}{\eta W}
   +\frac1W\sum_{t=T-W+1}^T\E[(\bar g_T-\bar g_t)(\theta_t)].
\]
Thus an exactly balanced smooth batch fit replaces the endpoint term
by an estimation term. Both conversions retain field mismatch, evaluated
at a single fitted parameter for batch and at the respective online
iterates for sampling. The auxiliary $\theta_{T+1}$ is used only in the
analysis. The window lengths may be chosen separately, with $W$ counting
checkpoints and $n$ counting observations.

\begin{remark}[What empirical optimality does and does not remove]
\label{rem:batch-residual}
Approximation, constraints, or regularization can leave a nonzero
empirical residual. For example, an unconstrained smooth fit with
penalty $\lambda\norm\theta^2/2$ satisfies
$n^{-1}\sum_{t=s}^{T-1}g_t(\widehat b_T)=-\lambda \widehat b_T$.
For a finite convex nonsmooth loss, some subgradients balance at an
optimum, but the prescribed selection $g$ need not. For quantile regression,
\eqref{eq:batch-convex-bound} controls this residual together with the
estimation term for the inclusive score.
Existence of a finite fit also needs attention: logistic regression may
have no finite empirical minimizer even when its population loss has a
finite minimizer.
\end{remark}

\begin{remark}[Total variation control for rolling fits]
\label{rem:batch-mismatch-tv}
Since every historical field is evaluated at the same $\widehat b_T$,
we can average the historical predictive laws before comparing them with
the deployment law. Under the uniform conditional $p$th-moment bound
\eqref{eq:mismatch-envelope-moment}, the argument of
\Cref{prop:joint-mismatch-envelopes} gives
\begin{equation}
 \norm{\E[(\bar g_T-\bar g_I)(\widehat b_T)]}
 \le 2L_{\rm mom}\,\E\!\left[
   \TV\!\left(Q_T,\frac1n\sum_{t\in I}Q_t\right)^{1-1/p}\right].
 \label{eq:batch-mismatch-tv}
\end{equation}
The historical mixture inherits the uniform moment bound, so the total
variation inequality applies at $\widehat b_T$ on each history.
With a bounded score $\norm{g(\theta,z)}\le L_{\rm mom}$, the exponent is one. For sampling, $\theta_t$ is known at time $t-1$, so
the deployment law in the comparison is $Q_{t,T}=\mathcal L(Z_T\mid\cF_{t-1})$.
The rolling fit uses observations through $T-1$, which gives
$Q_T=\mathcal L(Z_T\mid\cF_{T-1})$ in \eqref{eq:batch-mismatch-tv}.
\end{remark}

\subsection{Controlling the estimation term}
\label{subsec:batch-estimation}

To control the effect of fitting on the same observations, define
\begin{equation}
 H_n(\theta)=\frac1n\sum_{t\in I}\{\bar g_t(\theta)-g_t(\theta)\},
 \qquad
 \mathcal C_n(\Theta)=\sup_{\norm u=1}\E\sup_{\theta\in\Theta}
                              u^\top H_n(\theta).
 \label{eq:batch-directional-complexity}
\end{equation}
The direction $u$ is fixed before taking expectation, as in the dual
representation of the norm of the expected deployment gradient. We assume the
displayed suprema are measurable under the completed law.

\begin{proposition}[Directional control for rolling fits]
\label{prop:batch-uniform}
Let $\Theta\subseteq\R^d$ be deterministic and contain $\widehat b_T$
almost surely. Then
\begin{equation}
 \norm{\E H_n(\widehat b_T)}\le\mathcal C_n(\Theta).
 \label{eq:batch-directional-bound}
\end{equation}
Suppose further that $\widehat b_T$ is an unconstrained minimizer of the
empirical loss in \eqref{eq:batch-fit}, each loss is finite and convex
with selected subgradient $g_t$, and almost surely $\widehat b_T$ belongs
to the interior of $\Theta$ and $\bar g_I$ is continuous at
$\widehat b_T$. For the sum of the empirical residual and estimation
term, we then have
\begin{equation}
 \norm{\E\bar g_I(\widehat b_T)}\le\mathcal C_n(\Theta).
 \label{eq:batch-convex-bound}
\end{equation}
\seeproof{app:batch-uniform}
\end{proposition}

\begin{remark}[Rademacher complexity and covering numbers]
\label{rem:batch-rademacher}
For fixed $u$, let $\mathcal G_u=\{z\mapsto u^\top g(\theta,z):
\theta\in\Theta\}$. Its empirical Rademacher complexity is
$\widehat{\mathfrak R}_I(\mathcal G_u)=
 \E_\varepsilon\sup_{f\in\mathcal G_u}n^{-1}\sum_{t\in I}
 \varepsilon_t f(Z_t)$, where the signs are independent and uniform on
$\{-1,1\}$ and the observations are held fixed.
If $Z_1,\ldots,Z_{T-1}$ are independent, possibly with different laws,
symmetrization yields
\begin{equation}
 \mathcal C_n(\Theta)
 \le 2\sup_{\norm u=1}\E\widehat{\mathfrak R}_I(\mathcal G_u).
 \label{eq:batch-rademacher}
\end{equation}
For each direction, the empirical complexity can be bounded through
covering numbers of $\mathcal G_u$ in the empirical $L_2$ distance
$d_I(f,h)^2=n^{-1}\sum_{t\in I}\{f(Z_t)-h(Z_t)\}^2$.
Appendix~\ref{app:batch-uniform} gives the symmetrization argument and
the covering-number bound \citep{vdvwellner1996}.
\end{remark}

\begin{corollary}[Bounded Lipschitz scores]
\label{cor:batch-lipschitz}
Let $\Theta$ be a nonempty compact subset of the radius-$R$ Euclidean
ball, $R>0$. Suppose that almost surely, for all $t\in I$ and
$\theta,\theta'\in\Theta$,
\begin{equation}
 \norm{g_t(\theta)}\le G,\qquad
 \norm{g_t(\theta)-g_t(\theta')}\le L_{\rm Lip}\norm{\theta-\theta'}
 \label{eq:batch-uniform-assumptions}
\end{equation}
for constants $G,L_{\rm Lip}\ge0$. Then for a universal constant $C$,
\begin{equation}
 \mathcal C_n(\Theta)\le
 \min\!\left\{CL_{\rm Lip}R\sqrt{\frac dn},\;
       \frac{2L_{\rm Lip}R}{n}+G\sqrt{\frac{2d\log(1+2n)}n}\right\}.
 \label{eq:batch-uniform-bound}
\end{equation}
Both bounds allow arbitrary dependence.
\seeproof{app:proof-batch-lipschitz}
\end{corollary}

\subsection{Quantile, logistic, and squared loss}
\label{subsec:batch-structure}

For each loss, \eqref{eq:batch-decomposition} gives
\begin{equation}
 \norm{J_T^{\mathrm{bat}}}
 \le \norm{\E\bar g_I(\widehat b_T)}
      +\norm{\E[(\bar g_T-\bar g_I)(\widehat b_T)]}.
 \label{eq:batch-case-bound}
\end{equation}
For pinball loss, we bound $\norm{\E\bar g_I(\widehat b_T)}$ directly,
since the selected empirical subgradients need not sum to zero. For logistic
and squared loss, we bound the estimation term $\norm{\E H_n(\widehat b_T)}$.
For a finite unconstrained minimizer of either unpenalized smooth loss, the
empirical gradients sum to zero. A constrained or penalized fit can have a
nonzero empirical residual, which also contributes to
$\E\bar g_I(\widehat b_T)$. Each mismatch formula below uses the conditional
feature laws $\nu_t=\mathcal L(X_t\mid\cF_{t-1})$ from \Cref{sec:examples}.

\paragraph{Quantile regression.}
For $\tau\in(0,1)$, let $\widehat b_T$ be a measurable unconstrained
minimizer of the empirical pinball loss \eqref{eq:quantile-loss} on $I$.
Its deployment gradient is the feature-weighted coverage error
\[
 J_T^{\mathrm{bat}}
 =\E\!\left[X_T\{\ind{Y_T\le X_T^\top\widehat b_T}-\tau\}\right].
\]
An intercept coordinate gives the signed marginal coverage error. A group
indicator gives the signed group coverage error multiplied by the group's
deployment probability, provided this probability is positive.

\begin{proposition}[Historical field at a rolling quantile fit]
\label{prop:batch-quantile-regression}
Suppose $\E\norm{X_t}^2<\infty$ for $t\in I$ and put
$\sigma_X^2=\op{n^{-1}\sum_{t\in I}\E[X_tX_t^\top]}$.
For a universal constant $C$, the following bounds hold.
\begin{enumerate}[label=\textup{(\roman*)}]
\item \emph{Independent observations.}
If $Z_1,\ldots,Z_{T-1}$ are independent and $Y_t\mid X_t$ is atomless
for $t\in I$, then
\begin{equation}
 \norm{\E\bar g_I(\widehat b_T)}\le C\sigma_X\sqrt{d/n}.
 \label{eq:batch-quantile-regression}
\end{equation}
\item \emph{Dependent observations.}
Allow arbitrary dependence. For each $t\in I$, suppose
$Y_t$ given $(X_t,\cF_{t-1})$ has a density $f_t$ and
\[
 \frac1n\sum_{t\in I}\E\int_{\R} f_t(y)^2\,dy
 =\frac1n\sum_{t\in I}\E[f_t(Y_t)]\le L_{\rm dens}<\infty.
\]
Put $M_2^2=n^{-1}\sum_{t\in I}\E\norm{X_t}^2$. For every deterministic
$R\ge0$, let $p_R=\PP(\norm{\widehat b_T}>R)$. Then
\begin{equation}
 \norm{\E\bar g_I(\widehat b_T)}
 \le C\sigma_X\left\{\sqrt{\frac{d\log(1+2n)}{n}}
          +\frac{(L_{\rm dens}RM_2)^{1/3}}{n}+\sqrt{p_R}\right\}.
 \label{eq:batch-quantile-dependent}
\end{equation}
If $\norm{\widehat b_T}\le R$ almost surely, the tail term vanishes.
If $\E\norm{\widehat b_T}^2\le K^2$ for $K>0$, taking $R=K\sqrt n$
gives $\sqrt{p_R}\le n^{-1/2}$ and a radius term
$(L_{\rm dens}KM_2)^{1/3}n^{-5/6}$.
\end{enumerate}
\seeproof{app:batch-quantile-regression}
\end{proposition}

\begin{remark}[Mismatch for quantile loss]
\label{rem:batch-quantile-mismatch}
Write $F_u(a\mid x)=\PP(Y_u\le a\mid\cF_{u-1},X_u=x)$.
If $\E\norm{X_u}<\infty$ for $s\le u\le T$, then
\begin{equation}
 \begin{aligned}
 \E[(\bar g_T-\bar g_I)(\widehat b_T)]
 =\E\bigg[&\int x\{F_T(x^\top\widehat b_T\mid x)-\tau\}\,\nu_T(dx)\\
           &-\frac1n\sum_{t\in I}\int
               x\{F_t(x^\top\widehat b_T\mid x)-\tau\}\,\nu_t(dx)\bigg].
 \end{aligned}
 \label{eq:batch-q-exact}
\end{equation}
For a common deterministic conditional feature law $\nu_u=\nu_X$, this becomes
\begin{equation}
 \E\!\int x\left\{F_T(x^\top\widehat b_T\mid x)
          -\frac1n\sum_{t\in I}F_t(x^\top\widehat b_T\mid x)\right\}\,\nu_X(dx).
 \label{eq:batch-q-fixed}
\end{equation}
Uniform sampling evaluates the deployment CDF $F_{t,T}$ given the
checkpoint history at $x^\top\theta_t$ in \eqref{eq:q-exact-mismatch}.
The rolling fit uses $F_T$ given the deployment history and compares it with
every historical CDF at the same threshold $x^\top\widehat b_T$.

If $Z_1,\ldots,Z_T$ are independent, the fields are deterministic and
the mismatch norm is at most $\sup_\theta\norm{\bar g_T(\theta)-\bar g_I(\theta)}$.
With a common feature law $\nu_X$, this in turn is at most
\begin{equation}
 \int\norm{x}\sup_{a\in\R}\left|F_T(a\mid x)
            -\frac1n\sum_{t\in I}F_t(a\mid x)\right|\,\nu_X(dx).
 \label{eq:batch-quantile-mixture-cdf}
\end{equation}
\seeproof{app:proof-batch-quantile-mismatch}
\end{remark}

\paragraph{Logistic loss.}
For a bounded fit, the bounded derivative of the sigmoid gives an
estimation bound under temporal dependence using only conditional second
moments of the features.

\begin{proposition}[Estimation for logistic loss]
\label{prop:batch-logistic-estimation}
For the logistic score \eqref{eq:logistic-gradient}, let $\widehat b_T$
be any $\cF_{T-1}$-measurable fit with $\norm{\widehat b_T}\le R$ almost surely.
Suppose $\E_{t-1}\norm{X_t}^2\le M^2$ almost surely for $t\in I$,
where $R,M\ge0$ are deterministic. Then, for a universal constant $C$,
\begin{equation}
 \norm{\E H_n(\widehat b_T)}
 \le CM\sqrt{\frac{d\log(1+2n)}{n}}+\frac{RM^2}{2n}.
 \label{eq:batch-logistic-moment}
\end{equation}
\seeproof{app:batch-glm-estimation}
\end{proposition}

For example, adding $\lambda\norm\theta^2/2$ to the empirical logistic
loss, with $\lambda>0$ penalizing every coefficient, gives a unique finite
fit. Comparing its objective with $\log 2$ at zero and using nonnegativity of
the logistic loss gives $\norm{\widehat b_T}\le R_\lambda:=\sqrt{2\log(2)/\lambda}$.
Its unpenalized empirical gradient is $-\lambda\widehat b_T$. Adding this
residual to the estimation term and using \eqref{eq:batch-logistic-moment}
gives
\[
 \norm{\E\bar g_I(\widehat b_T)}
 \le \lambda R_\lambda
      +CM\sqrt{\frac{d\log(1+2n)}{n}}+\frac{R_\lambda M^2}{2n}.
\]
For $\lambda=1/n$ and fixed $M$, the first and last terms are both
$O(n^{-1/2})$.

\begin{remark}[Mismatch for logistic loss]
\label{rem:batch-logistic-mismatch}
Write $\nu_I=n^{-1}\sum_{t\in I}\nu_t$.
If $\E\norm{X_u}<\infty$ for $s\le u\le T$, then
\begin{equation}
 \E[(\bar g_T-\bar g_I)(\widehat b_T)]
 =\frac1n\sum_{t\in I}\E[X_tY_t]-\E[X_TY_T]
  +\E\!\int x\,\sigmoid(x^\top\widehat b_T)\,(\nu_T-\nu_I)(dx).
 \label{eq:batch-logistic-exact}
\end{equation}
With a fixed conditional feature law, only the historical average of
$\E[X_tY_t]$ minus its deployment value remains, as for uniform sampling.
In \eqref{eq:log-exact-mismatch} the prediction $\sigmoid(x^\top\theta_t)$
can vary by checkpoint. The common prediction at the rolling fit makes
$\nu_T=\nu_I$ almost surely sufficient for the same simplification.
\seeproof{app:proof-batch-logistic-mismatch}
\end{remark}

\paragraph{Squared loss.}
The estimation term depends on how the rolling fit varies with the
deviations of the observed feature second moments from their conditional means.

\begin{proposition}[Estimation for squared loss]
\label{prop:batch-squared-estimation}
For the squared-loss score \eqref{eq:squared-model}, let $\widehat b_T$
be any $\cF_{T-1}$-measurable fit.
Suppose $\E\norm{X_t}^4<\infty$ and $\E\norm{X_tY_t}<\infty$ for $t\in I$,
and $\E\norm{\widehat b_T}^2<\infty$. Put
$D_t=X_tX_t^\top-\E_{t-1}[X_tX_t^\top]$ and
$r_b^2=\E\norm{\widehat b_T-\E\widehat b_T}^2$. Then
\begin{equation}
 \norm{\E H_n(\widehat b_T)}
 \le \frac{r_b}{n}\left\|\sum_{t\in I}\E[D_t^2]\right\|_{\rm op}^{1/2}.
 \label{eq:batch-squared-moment}
\end{equation}
When $\widehat b_T$ is an unconstrained least-squares minimizer on $I$,
the normal equations give a zero empirical residual, so
$\norm{\E\bar g_I(\widehat b_T)}=\norm{\E H_n(\widehat b_T)}$.
With uniformly bounded fourth feature moments, the bound is
$O(r_b/\sqrt n)$. This gives $O(n^{-1/2})$ for bounded $r_b$ and
$O(n^{-1})$ if the rolling fit satisfies $r_b=O(n^{-1/2})$.
\seeproof{app:proof-batch-squared-estimation}
\end{proposition}

\begin{remark}[Mismatch for squared loss]
\label{rem:batch-squared-mismatch}
Write $\Sigma_u=\E_{u-1}[X_uX_u^\top]$ and
$\Sigma_I=n^{-1}\sum_{t\in I}\Sigma_t$. Whenever the displayed terms
are integrable,
\begin{equation}
 \E[(\bar g_T-\bar g_I)(\widehat b_T)]
 =\frac1n\sum_{t\in I}\E[X_tY_t]-\E[X_TY_T]
  +\E[(\Sigma_T-\Sigma_I)\widehat b_T].
 \label{eq:batch-squared-exact}
\end{equation}
As for uniform sampling in \Cref{rem:sq-special}, a fixed conditional
feature law leaves only the difference in response--feature moments.
In \eqref{eq:sq-exact-mismatch} each matrix difference multiplies its
own checkpoint $\theta_t$. The common rolling fit lets us average the
matrices first, so $\Sigma_T=\Sigma_I$ almost surely suffices.
\seeproof{app:proof-batch-squared-mismatch}
\end{remark}

\subsection{Comparing checkpoint sampling and rolling batch optimization}
\label{subsec:batch-comparison}

\paragraph{Time-averaged GEQ.}
On the increasing response sequence in Appendix~\ref{app:batch-time-average},
every rolling-window median falls below the next response, giving an
absolute-loss subgradient of $-1$ at every deployment. For constant-step GD
with $\eta=1$ and $\theta_1=0$, the subgradients at the current iterates
($W=1$) average to zero in the limit.

\paragraph{Forgetting after a change.}
For intercept-only squared loss ($X_t=1$), suppose $\E Y_t=m$ from time
$t_0$ onward. Once $T-n\ge t_0$, the rolling sample mean is unbiased for
$m$ and its expected deployment gradient is zero. For GD with $0<\eta<1$,
the mean error after $j$ post-change updates is
\[
 \E\theta_{t_0+j}-m=(1-\eta)^j(\E\theta_{t_0}-m),\qquad j\ge0.
\]
If $\E\theta_{t_0}\ne m$, the post-change checkpoint biases all have the
same sign. Uniform sampling therefore retains bias even when every checkpoint
in its window has seen a post-change response. Appendix~\ref{app:batch-time-average}
shows that the expected field mismatch on such a window is zero, so this
bias equals the endpoint term in \eqref{eq:joint-window-decomposition}.
\Cref{sec:exp-debiasing} illustrates this difference in how the two methods
forget past observations.

\paragraph{Computational cost.}
Checkpoint sampling uses one GD step of size $\eta$ per observation.
Storing the latest $W$ iterates allows a single draw and one model
evaluation at deployment. For rolling batch optimization, a full refit on
the latest $n$ observations typically costs more than a single GD step.

\begingroup
\captionsetup{font=small,labelfont=bf}
\setlength{\emergencystretch}{1.5em}
\renewcommand{\topfraction}{0.85}
\renewcommand{\textfraction}{0.10}
\renewcommand{\floatpagefraction}{0.75}

\section{Experiments}
\label{sec:experiments}

We study calibration and bias at deployment for GD checkpoint sampling and
rolling batch optimization. Our experiments examine how quickly the two methods
respond to a changing population, how their response depends on the amount
of history retained, and how gradient balance relates to prediction quality.

At time $T$, every method uses labels only through $T-1$ and is evaluated
on the actual next observation $Z_T$. The primary objective is
$\norm{\E[g(\widehat\theta_T,Z_T)]}$, with expectation over histories,
deployment observations, and any checkpoint draw taken before the norm.
History-specific errors and current-population losses provide complementary
diagnostics. Sampling is evaluated by integrating checkpoint selection;
Monte Carlo intervals quantify uncertainty across independent histories.
The sampling window $W$ counts iterates and the batch window $n$ counts
observations; they are chosen separately. Appendix~\ref{app:experiments}
gives the protocols and additional results.

\subsection{Conformal prediction}
\label{sec:exp-conformal}

Generate independent $X_t\sim N(0,I_6)$ and
\begin{equation}
 Y_t=X_t^\top\beta_t+\epsilon_t,\qquad
 \beta_t=(1-\omega_t)(1,1,0,0,0,0)^\top+\omega_t(0,0,1,1,0,0)^\top.
 \label{eq:exp-conformal-model}
\end{equation}
The main trajectory comparison uses $\omega_t=\ind{t\ge1000}$ and
i.i.d.\ $N(0,1)$ errors $\epsilon_t$ independent of the covariates.
We use ``feature change'' to refer to this switch in the regression
coefficient vector $\beta_t$, with the covariate law held fixed. Each of 256
histories supplies 512 training and 256 calibration observations, followed
by 4000 deployment times. We freeze the historical OLS center
$\widehat f_0$ and update the radius of
$[\widehat f_0(x)-q_t,\widehat f_0(x)+q_t]$ by quantile tracking (QT):
\begin{equation}
 q_{t+1}=q_t+\eta\{0.9-\ind{|Y_t-\widehat f_0(X_t)|\le q_t}\},
 \qquad\eta=0.1.
 \label{eq:exp-qt}
\end{equation}
The historical calibration scores determine the initial radius. Last iterate
deploys $q_T$, and sampling draws uniformly from the latest $W=128$ radii.
Rolling calibration starts with the 256 historical calibration scores and
takes the conformal-corrected quantile of the latest $n=256$ scores at each $T$.

Let $c_T(H)$ be the probability that the deployed interval covers $Y_T$
given the history $H=H_{T-1}$. For checkpoint sampling, this averages
the coverage of each retained radius with its selection probability $w_k$, giving
$c_T(H)=\sum_k w_k\Pr\{|Y_T-\widehat f_0(X_T)|\le q_k\mid H\}$.
At each fixed $T$, we report
\begin{equation}
 M_T=\E_H[c_T(H)],\qquad A_T=\E_H|c_T(H)-0.9|.
 \label{eq:exp-coverage-metrics}
\end{equation}
For the scalar-radius quantile score, the population GEQ error is
$|M_T-0.9|$. The additional metric $A_T$
measures history-specific miscalibration after integrating the checkpoint
draw. Neither metric averages over deployment times.

\begin{figure}[tbp]
 \centering
 \includegraphics[width=\linewidth]{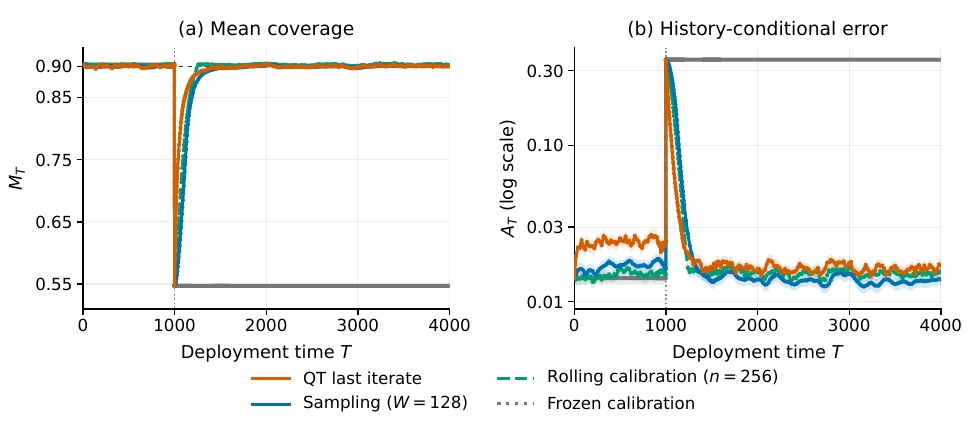}
 \caption{Adaptation after the independent feature change at $T=1000$.
 Here ``independent'' refers to the errors $\epsilon_t$, which are
 i.i.d.\ $N(0,1)$ and independent of the covariates.
 Left: mean coverage $M_T$. Right: history-conditional absolute error $A_T$
 on a logarithmic scale. All methods keep the historical center fixed;
 sampling retains $W=128$ radii and rolling calibration uses $n=256$ scores.
 Markers identify the stored reporting times, connected by lines.
 Bands are pointwise $95\%$ Monte Carlo intervals over 256 histories,
 not ranges containing most histories.}
 \label{fig:exp-conformal}
\end{figure}

\paragraph{Memory can help after recovery but delay adjustment.}
At the feature change, residuals around the frozen center become larger,
leaving the existing radii typically too small.
Figure~\ref{fig:exp-conformal} shows that QT, sampling, and rolling
calibration recover mean coverage, with different transient errors.
The window sensitivities reveal a common tradeoff within both routes.
For sampling, increasing $W$ from 32 to 512 raises $A_{1100}$ from
$0.073$ to $0.314$, but lowers $A_{4000}$ from $0.0165$ to $0.0089$.
For rolling calibration, increasing $n$ from 128 to 512 likewise raises
the early error, from $0.029$ to $0.251$, and lowers the late error,
from $0.0220$ to $0.0103$.
Figures~\ref{fig:exp-conf-memory} and~\ref{fig:exp-conf-rolling-memory}
show the trajectories. These within-route comparisons do not equate the
information retained by equal-length score and iterate windows.
For QT, step size and deployment memory act at different stages:
a small step slows learning, whereas a long sampling window can retain
undersized radii after the learner has responded
(Figure~\ref{fig:exp-conf-steps}).

\paragraph{Near-nominal mean coverage can hide history-specific error.}
The stationary control sets $\omega_t=0$. We also consider stationary
Gaussian AR errors,
$\epsilon_t=\rho\epsilon_{t-1}+\sqrt{1-\rho^2}\,\xi_t$, with
$\rho=0.8$ and independent standard-normal innovations.
Table~\ref{tab:exp-conformal-main} reports actual-next coverage for both
controls. Under independence, sampling and rolling calibration have
smaller $A_{4000}$ than last iterate at these settings. Under dependence,
all three have near-nominal mean coverage but substantially larger
history-specific errors; sampling's estimated $A_{4000}$ exceeds last iterate's.
The next conditional law changes with the recent error state, even
though its marginal law is stationary. Thus retaining more predictions
need not improve next-response calibration within histories.
The appendix separates this effect from temporal smoothness and
across-history dispersion using dense history trajectories
(Figures~\ref{fig:exp-conf-cloud-iid}--\ref{fig:exp-conf-cloud-ar}).

\begin{table}[tbp]
\centering\small
\setlength{\tabcolsep}{5pt}
\begin{tabular}{@{}llrr@{}}
\toprule
$\rho$ & Deployment rule & Mean coverage $M_T$ & Absolute error $A_T$\\
\midrule
$0$ & Last iterate & $0.9039\pm0.0036$ & $0.0243\pm0.0021$\\
$0$ & Sampling, $W=128$ & $0.9010\pm0.0027$ & $0.0177\pm0.0017$\\
$0$ & Rolling calibration, $n=256$ & $0.9036\pm0.0023$ & $0.0156\pm0.0014$\\
\addlinespace[2pt]
$0.8$ & Last iterate & $0.9058\pm0.0145$ & $0.0817\pm0.0105$\\
$0.8$ & Sampling, $W=128$ & $0.9003\pm0.0170$ & $0.0918\pm0.0128$\\
$0.8$ & Rolling calibration, $n=256$ & $0.9107\pm0.0161$ & $0.0903\pm0.0117$\\
\bottomrule
\end{tabular}
\caption{Stationary conformal prediction at $T=4000$, with target coverage
$0.9$. Entries are estimates $\pm1.96$ Monte Carlo standard errors across
256 independent histories, giving approximate pointwise $95\%$ intervals
for each mean. Both metrics use the actual next observation and integrate
checkpoint selection; the intervals do not describe the spread of histories.
QT uses $\eta=0.1$; $W$ counts radii and $n$ counts calibration scores.}
\label{tab:exp-conformal-main}
\end{table}

\paragraph{Recovered coverage can conceal an outdated center.}
After the abrupt independent change, sampling-128 and rolling full
conformal have almost identical final coverages, $0.9004$ and $0.9011$,
but mean set lengths $7.40$ and $3.32$. Recalibration compensates for
the frozen center by widening intervals; refitting also learns the new
regression relationship. This is a separate model-adaptation choice.
Figure~\ref{fig:exp-conf-refitting} reports coverage, length, and
center-prediction MSE together.

\subsection{Group debiasing}
\label{sec:exp-debiasing}

We next study bias correction for a frozen predictor, allowing group
prevalence and outcomes to change at different times. Observations are
independent, with $A_t^{\rm grp}\sim\operatorname{Bernoulli}(p_t)$, two independent
Rademacher covariates $X_t$ independent of $A_t^{\rm grp}$, and
\begin{equation}
 \begin{split}
 Y_t\mid X_t,A_t^{\rm grp}&\sim\operatorname{Bernoulli}\{\sigmoid(z_t^*(X_t,A_t^{\rm grp}))\},\\
 z_t^*(x,a)&=-0.5+0.6x_1-0.4x_2+\delta_ta,
 \qquad \sigmoid(z)=(1+e^{-z})^{-1}.
 \end{split}
 \label{eq:exp-logistic-model}
\end{equation}
Group 1 becomes more common at $T=129$ ($p_t:0.01\to0.30$).
Its outcome effect either remains $\delta_t=1.5$ or changes to $0.5$
at $T=1025$; group 0's outcome law stays fixed. A group-aware logistic
predictor $f_H$, fitted on 512 historical observations with shrinkage
of its group coefficient, is frozen. Two group-specific logit corrections
start at zero and are updated with step size $0.2$ and constraint
$[-6,6]^2$. Sampling draws one of the latest $W=256$ iterates uniformly.
Mean averaging uses the same checkpoints and, for each new input, averages
their predicted event probabilities. Rolling and expanding batch fit the
same corrections to the latest $n=256$ or all available deployment labels.
We use 256 histories through $T=4096$.

For a deployed mean predictor $\widehat\mu_T$, signed group bias is
$\E[\widehat\mu_T(X_T,a)-Y_T\mid A_T^{\rm grp}=a]$.
The group-1 coordinate of the expected deployment gradient equals $p_T$
times the signed bias in that group.
We also report current excess Bayes risk, the expected logistic loss above
that of the true conditional mean. Both quantities integrate checkpoint selection.
The risk averages the two groups with their current prevalences.

\begin{figure}[tbp]
 \centering
 \includegraphics[width=\linewidth]{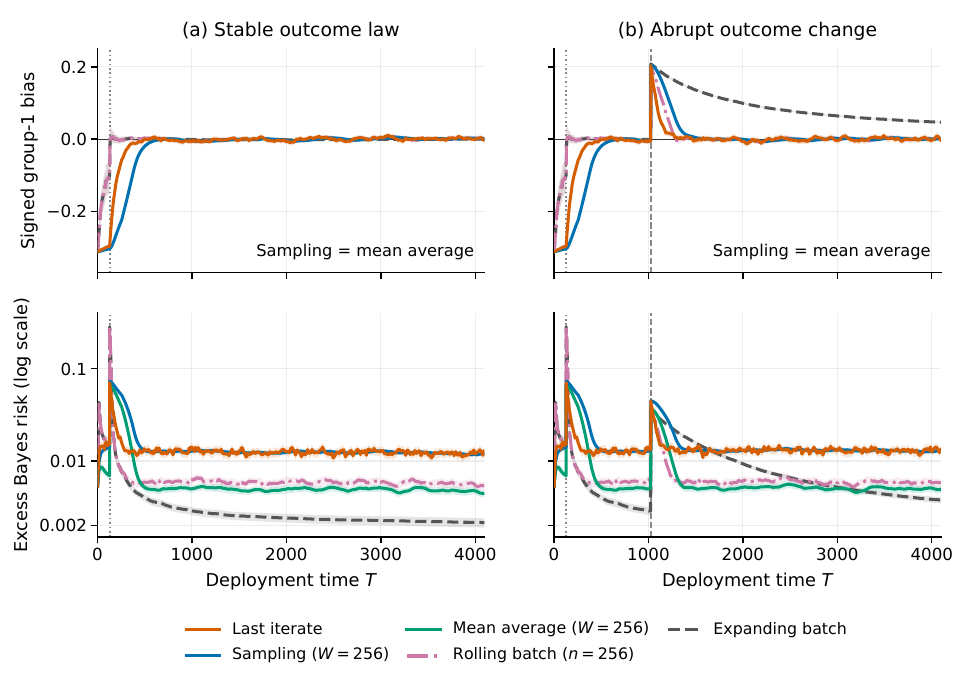}
 \caption{Group bias and risk under the same prevalence increase.
 Columns compare stable outcomes with an abrupt group-1 outcome change;
 rows show signed group-1 bias and excess Bayes risk (log scale).
 Sampling and mean averaging share $W=256$ and identical signed bias;
 rolling batch uses $n=256$ labels. Guides mark the population changes.
 Curves connect stored times; bands are pointwise $95\%$ Monte Carlo
 intervals over 256 histories.}
 \label{fig:exp-debiasing}
\end{figure}

\paragraph{Retained labels and retained iterates forget differently.}
With stable outcomes, expanding batch benefits from accumulating labels:
its group bias is small and its risk decreases
(Figure~\ref{fig:exp-debiasing}, left). An outcome change makes older
labels less representative of the changed group. At $T=1281$,
rolling-256 uses only labels $1025,\ldots,1280$ and has group-1 bias
$-0.0027$, while sampling-256 still has bias $0.0596$.
Recent iterates inherit parameter states learned before the change;
discarding older checkpoints does not erase that information.
Longer iterate windows can nevertheless lower risk once adaptation is
complete (Figure~\ref{fig:exp-debias-windows}).

\paragraph{Pooled risk and group bias can favor different choices.}
At $T=4096$ after the outcome change, expanding batch has lower pooled
risk than mean averaging-256, $0.00377$ versus $0.00492$, but greater
group-1 bias, $0.0467$ versus $0.0011$.
Its risk advantage comes mainly from the unchanged group 0, which
benefits from retaining old labels. Thus pooled risk alone can obscure
systematic error within the changed group. These comparisons concern the
specified windows; the appendix reports the effect of varying them and
the separate group contributions.

\paragraph{Mean averaging preserves residual moments and reduces loss.}
For a canonical GLM with log-partition function $b$ as in \cref{sec:derandomization}, let
$z_k(x,a)=f_H(x,a)+\theta_{k,a}$ be checkpoint $k$'s natural prediction.
Let $e_a$ select the group coordinate. The deterministic mean average satisfies
\begin{equation}
 \mu_{\mathrm{MA}}(x,a)=\sum_k w_k b'(z_k(x,a)),\qquad
 e_a\{\mu_{\mathrm{MA}}(x,a)-y\}
 =\sum_k w_ke_a\{b'(z_k(x,a))-y\}.
 \label{eq:exp-ga}
\end{equation}
Mean averaging therefore preserves the sampling mixture's residual vector
for each history and test observation.
For the squared, logistic, and Poisson losses studied here, loss is convex
in the predicted mean, so mean averaging also has no greater risk than
matched sampling. In the changed-outcome logistic case, final excess risk
falls from $0.0130$ to $0.00492$, a $62\%$ reduction.
Across all 18 loss/prevalence/outcome settings, reductions are
$36$--$63\%$ (Table~\ref{tab:exp-debias-risk-reductions}).
Parameter averaging also reduces loss for these convex losses, but need
not preserve nonlinear residual moments; neither average uniformly has
smaller risk (Figure~\ref{fig:exp-debias-representations}).

\paragraph{Continuing drift.}
Appendix~\ref{app:exp-break} studies what happens to calibration when
the population keeps moving. In the drifting uniform regimes, the residual
supports are strictly ordered. Every new score then exceeds all past
scores, so even the largest past score gives zero coverage at the next observation.

\FloatBarrier
\endgroup

\section{Discussion}
\label{sec:discussion}

\subsection{Population debiasing and calibration}

Online GEQ gives debiasing and calibration guarantees by balancing
feature-weighted residuals \citep{angelopoulos2025gradient}. At a fixed
deployment time $T$, the same residuals have a population interpretation
for both deployment rules. Write $\widehat\theta$ for either a
sampled checkpoint or a rolling batch fit, and $(X,Y)=(X_T,Y_T)$ for the
actual next observation. The expected deployment gradient
$J=\E[g(\widehat\theta,Z_T)]$ is $J_T(w)$ for sampling and
$J_T^{\mathrm{bat}}$ for batch fitting. Its expectation averages over
histories, the next observation given each history, and any checkpoint draw.

In each application below, the score is $\phi(X)r$ for a fixed feature
map $\phi$ and a signed residual $r$. Assuming integrability, an
intercept coordinate of $J$ therefore equals $\E[r]$.

For a group with $\PP(X\in A)>0$ and indicator coordinate
$\phi_j(X)=\ind{X\in A}$, we have
\[
 J_j=\PP(X\in A)\,\E[r\mid X\in A],
 \qquad
 \abs{\E[r\mid X\in A]}\le\frac{\norm{J}}{\PP(X\in A)}.
\]
Groups may overlap. At a given value of $\norm{J}$, the bound is
weaker for rarer groups.

\paragraph{Debiasing.}
For a base prediction $f(X)$, consider the additive correction
$\widetilde f_\theta(X)=f(X)+\phi(X)^\top\theta$. Under the loss
$\tfrac12\{\widetilde f_\theta(X)-Y\}^2$, the signed residual is
$r=\widetilde f_{\widehat\theta}(X)-Y$.
The intercept therefore measures overall prediction bias at deployment.
A positive group coordinate identifies overprediction in that group,
even if underprediction elsewhere offsets it in the overall mean.

\paragraph{Probabilistic classification.}
For binary $Y$ and a base logit $f(X)$, let
$p_\theta(X)=\sigmoid(f(X)+\phi(X)^\top\theta)$. The logistic score
uses $r=p_{\widehat\theta}(X)-Y$. Within a group, the normalized
coordinate is the difference between the mean predicted probability
and the group's event probability at deployment. This is the signed
group bias reported in \cref{sec:exp-debiasing}. A change in prevalence
changes the weight that the expected deployment gradient gives to this bias.

\paragraph{Quantile calibration.}
For $q_\theta(X)=\phi(X)^\top\theta$, the inclusive subgradient
in \eqref{eq:quantile-gradient} gives
$r=\ind{Y\le q_{\widehat\theta}(X)}-\tau$. The intercept coordinate
is the signed coverage error of the one-sided interval
$(-\infty,q_{\widehat\theta}(X)]$ at level $\tau$.
A negative group-indicator coordinate means the interval undercovers
that group at deployment.

\subsection{Contributions and further directions}

First, we give exact decompositions of the expected deployment gradient for
GD checkpoint sampling and rolling batch optimization. Second, we control
the sampling endpoint through population restorativity and the batch
estimation term through directional score complexity. For both rules we
derive exact mismatch formulas for logistic, quantile, and squared loss.
Third, for canonical GLMs, averaging the predicted means preserves the
residual moments of checkpoint sampling and has no greater expected loss
than sampling with the same weights when the loss is convex in the
predicted mean. The experiments show that checkpoints can retain the
influence of pre-change observations after a rolling batch has replaced
them, and that gradient balance and prediction risk can favor different
deployment rules.

The window comparisons suggest choosing batch windows or checkpoint
weights from the history used to fit the model or update the checkpoints.
This raises the question of how the data-dependent choice affects the
expected deployment gradient. Another direction is to extend checkpoint
sampling beyond GD. Time-averaged GEQ holds for a class of momentum
methods \citep{romano2026momentum} and, under conditions including
restorativity and inward flow, for lazy projected GD
\citep{ding2025calibrated}. For checkpoints sampled from these methods,
how can we decompose the expected deployment gradient under drift, and
what conditions suffice to bound each term?
Can similar bounds be obtained for more general follow-the-regularized-leader
updates? For canonical GLMs, when can a single coefficient vector
represent the mean-averaged predictor? More broadly, under what
conditions can a deployment rule achieve both small signed residual
moments and low prediction risk?

\clearpage
\appendix
\section{Related work}
\label{app:related-work}

\paragraph{Online conformal prediction and gradient equilibrium.}
Adaptive conformal inference \citep{gibbs2021} and conformal PID control
\citep{angelopoulos2023pid} establish long-run empirical coverage under
arbitrary distribution shift. For time series, \citet{zaffran2022adaptive}
study how the learning rate in adaptive conformal inference affects
prediction interval length. Local-regret methods also study coverage
over shorter intervals, with bounds requiring additional regularity and
control of quantile variation \citep{bhatnagar2023,gibbs2024}.
To see the connection to GEQ, let $S_t$ be the realized nonconformity
score and $q_t$ the threshold used at time $t$. The average quantile
subgradient $T^{-1}\sum_{t=1}^T(\ind{S_t\le q_t}-\tau)$ is precisely
the empirical coverage frequency minus its target $\tau$.
\citet{angelopoulos2025gradient} generalize this balance criterion to
vector-valued loss gradients and show that constant-step GD achieves
GEQ under restorative conditions even for adversarial loss sequences.
The choice of loss gives guarantees for debiasing and calibration in
regression, classification, and quantile prediction. Subsequent work
establishes the algorithmic equivalence of GEQ and Blackwell
approachability \citep{lee2026blackwell}, connecting GEQ to regret
minimization and calibration \citep{abernethy2011blackwell}.

\paragraph{Population and time-specific coverage.}
Empirical coverage can approach its target over time even when the
coverage probability at a particular prediction time is far from target.
In a stationary hidden-Markov setting, \citet{gibbs2021}
bound the mean-squared state-specific coverage error of constant-step
adaptive conformal inference, quantifying the tradeoff between tracking
environmental drift and fluctuations induced by the step size. Their
analysis assumes that the adaptation parameter and environment are jointly
initialized in stationarity, with fixed score and quantile functions and a
Lipschitz miscoverage map. Using decaying steps, \citet{angelopoulos2024}
establish convergence to population quantiles under i.i.d.\ observations,
bounded fixed or suitably stabilizing score functions, and quantile
regularity. \citet{areces2025} establish history-conditional coverage
consistency for asymptotically well-specified linear quantile models under
boundedness and regularity, and finite-sample bounds under stronger
conditions. With appropriate step schedules, population coverage guarantees
can coexist with long-run coverage. Weighted conformal prediction gives
finite-sample marginal coverage bounds in terms of calibration--test swap
discrepancies and weights on calibration observations
\citep{barber2023beyond}. For scalar quantile scores, our objective measures
marginal coverage error at a fixed deployment time, averaging over the
history, the next observation given that history, and any checkpoint draw.
Since checkpoint sampling leaves the online updates unchanged, any
time-averaged coverage guarantee continues to hold along the original
trajectory.

\paragraph{Online-to-batch conversion.}
More generally, online-to-batch methods convert online performance into
population-risk guarantees under i.i.d.\ sampling
\citep{cesabianchi2004generalization,dekel2005datadriven}. Extensions handle
dependence through mixing, ergodicity, or stability
\citep{agarwal2013dependent,duchi2012ergodic,abeles2025,chatterjee2025}.
\citet{mohri2012drifting} bound the risk of weighted combinations of online
hypotheses under independent drifting observations, using loss-class
discrepancies and optimizing the weights.
\citet{kuznetsov2016timeseries} develop weighted conversion bounds for
nonstationary, nonmixing time series, evaluating risk on the next
observation conditional on the observed history.
We also evaluate on the actual next observation. For checkpoint sampling,
the quantity we transfer is gradient balance. With fixed checkpoint
probabilities, constant-step telescoping separates the endpoint
contribution from predictive mismatch in the expected deployment gradient.

\paragraph{Constant-step SGD and stability.}
For a fixed law $P$, let $G_P(\theta)=\E_{Z\sim P}[g(\theta,Z)]$. If
$g$ is a loss gradient and differentiation can be passed through the
expectation, $G_P(\theta)=0$ is the first-order stationarity condition
for the unconstrained population risk. Consider constant-step SGD with a
fresh, independent draw from $P$ at each update. If the iterates are
stationary with law $\pi_\eta$ and finite first moment, then $\theta_t$
and $\theta_{t+1}$ have the same mean. Taking expectations in
$\theta_{t+1}=\theta_t-\eta g(\theta_t,Z_t)$ therefore gives
$\E_{\theta\sim\pi_\eta}[G_P(\theta)]=0$, as observed by \citet{bach2013non}.

Under ergodicity, the iterate average converges to the mean of $\pi_\eta$.
In least squares, $G_P$ is affine, so this mean solves the population
equation. \citet{bach2013non} also give an $O(1/T)$ bound on the expected
excess risk of the average of $T$ iterates. When $G_P$ is nonlinear, the
population gradient at the stationary mean can be nonzero. For smooth
strongly convex risks, \citet{dieuleveut2020} quantify the bias of this
mean relative to the minimizer, and \citet{merad2023convergence} study
how quickly the iterates approach the invariant law and how tightly that
law concentrates. In nonconvex settings, \citet{yu2021analysis} establish
a central limit theorem for iterate averages centered at the stationary
mean under dissipativity and noise conditions. \citet{bianchi2022nonsmooth}
study concentration near Clarke critical points for nonsmooth nonconvex
risks, taking the long-time limit first and then sending the step size to
zero.

A checkpoint drawn uniformly from a fixed window of the stationary run
has law $\pi_\eta$, so its expected population gradient is zero.
\citet{ghadimi2013} study a different criterion at a random iterate,
the expected squared norm of its population gradient. Away from
stationarity, summing the same SGD updates over a finite window leaves
an endpoint displacement whose expectation can be nonzero. We use
Lyapunov and negative-drift arguments \citep{borkar2000,pemantle1999moment}
to bound its contribution to the expected deployment gradient. A separate
term accounts for changes in the predictive gradient field between the
checkpoint and deployment under drift or temporal dependence.

\paragraph{Nonstationary optimization and estimation.}
Dynamic regret compares against moving benchmarks
\citep{zinkevich2003,besbes2015,mokhtari2016}. Stochastic tracking bounds
current optimizer error and suboptimality \citep{cutler2023}, which can
imply gradient control under smoothness and unconstrained minimizers.
For independent observations under drift, \citet{mazzetto2023adaptive}
adaptively select recent observations for fitting a predictor without
prior knowledge of the drift magnitude. Our rolling batch analysis asks
how fitting on a recent window affects the expected gradient at deployment.
Checkpoint sampling uses the existing GD iterates and exploits
cancellation among their expected deployment gradients.

\paragraph{Performative equilibrium.}
Performative prediction evaluates decisions under distributions they induce
\citep{perdomo2020}. \citet{farina2026} also study randomized deployment.
Under bounded losses and decision-conditioned sampling, they show that no
regret yields approximate performative stability of a mixture in
expectation. Their criterion compares losses under decision-induced
distributions. Our criterion balances gradients under an externally
specified deployment law that retains its dependence on the training history.

\section{Proofs for Section~\ref{sec:framework}}
\label{app:conversion}
\begin{proof}[Proof of Theorem~\ref{thm:joint-decomposition}]
\leavevmode\phantomsection\label{app:proof-joint-decomposition}%
Independence of $K_T^w$ from $\cF_T$ and
$\cF_{T-1}$-measurability of each $\theta_t$, $t\le T$, give
\[
 J_T(w)=\sum_{t=1}^T w_t\E[g(\theta_t,Z_T)]
       =\sum_{t=1}^T w_t\E[\bar g_T(\theta_t)].
\]
Add and subtract $\bar g_t(\theta_t)$ in each summand.  Predictability of
$\theta_t$ implies $\E \bar g_t(\theta_t)=\E g(\theta_t,Z_t)$.
To obtain the endpoint term, use
$\theta_t-\theta_{T+1}=\eta\sum_{u=t}^Tg(\theta_u,Z_u)$.
Interchanging the two finite sums and using
$\sum_{t=1}^u\Delta w_t=w_u$ gives the pathwise identity
\begin{equation}
 \sum_{t=1}^T w_tg(\theta_t,Z_t)
 =\frac1\eta\sum_{t=1}^T\Delta w_t(\theta_t-\theta_{T+1}).
 \label{eq:weighted-realized-gradient}
\end{equation}
Taking expectations in this identity proves
\eqref{eq:joint-decomposition}.
\end{proof}

\begin{proof}[Proof of \cref{rem:joint-predictive-laws}]
\leavevmode\phantomsection\label{app:proof-joint-predictive-laws}%
Since $\theta_t$ is $\cF_{t-1}$-measurable and $t\le T$, conditioning
first on $\cF_{T-1}$ and then on $\cF_{t-1}$ gives
\[
 \E[\bar g_T(\theta_t)]
 =\E[g(\theta_t,Z_T)]
 =\E\int g(\theta_t,z)Q_{t,T}(dz).
\]
Also $\bar g_t(\theta_t)=\int g(\theta_t,z)Q_t(dz)$. Subtraction proves
\eqref{eq:joint-same-information}; the equality concerns the expected
field difference, not a pathwise equality of the deployment kernels.
Under independence, $Z_t$ and $Z_T$ are each independent of
$\cF_{t-1}$, so $Q_t=\mathcal L(Z_t)$ and
$Q_{t,T}=\mathcal L(Z_T)$ almost surely. If the observations are
also identically distributed, these laws agree and every summand
vanishes.
\end{proof}

\begin{proof}[Proof of Corollary~\ref{cor:joint-window-decomposition}]
\leavevmode\phantomsection\label{app:proof-joint-window-decomposition}%
For the suffix weights, $\Delta w_s=1/W$ and all other increments
vanish.  Substituting these weights into
\eqref{eq:joint-decomposition} gives
\eqref{eq:joint-window-decomposition}.
\end{proof}

\section{Proofs and supplementary details for Section~\ref{sec:restoration}}
\label{app:restoration}
\subsection{Proofs and supplementary details for weak restorativity}
\label{app:weak}

\paragraph{The conditional energy identity.}
The weak and strong moment bounds use the one-step squared-norm increment
\begin{equation}
 \Delta_t(\theta)
 :=\norm{\theta-\eta g_t(\theta)}^2-\norm{\theta}^2
 =-2\eta\ip{g_t(\theta)}{\theta}+\eta^2\norm{g_t(\theta)}^2.
 \label{eq:increment}
\end{equation}
Conditioning on the past gives the basic energy identity
\begin{equation}
\begin{split}
 \E_{t-1}[\norm{\theta-\eta g_t(\theta)}^2]
 ={}&\norm{\theta}^2-2\eta\E_{t-1}[\ip{g_t(\theta)}{\theta}]
    +\eta^2\E_{t-1}[\norm{g_t(\theta)}^2].
\end{split}
\label{eq:population-energy-recursion}
\end{equation}
The conditional inequalities in \cref{ass:weak-l2-restoration,ass:strong-l2-restoration}
hold almost surely for all $\theta$ simultaneously, so they apply at the
predictable iterate $\theta_t$. They concern the endpoint contribution in
\cref{cor:joint-window-decomposition}. The statistical mismatch in
\cref{sec:equilibria} depends on the predictive laws.

\paragraph{Conditional, marginal, and pathwise inequalities.}
\label{app:fixed-theta-counterexample}
If $Z_t$ is independent of $\cF_{t-1}$, the two inequalities in
\cref{ass:weak-l2-restoration} reduce to
$\E\ip{g_t(\theta)}{\theta}\ge0$ for $\norm{\theta}>h_t$ and
$\E\norm{g_t(\theta)}^2\le q_t$ for all $\theta$.
Under dependence, these marginal inequalities can hold even as the
iterates grow linearly.
Let $S$ be a Rademacher random variable and reuse it at every time.  Consider
the scalar linear loss
\[
 \ell_t(\theta)=-S\theta,
 \qquad
 g_t(\theta)=-S.
\]
For every deterministic $\theta$,
\[
 \E[g_t(\theta)\theta]=0,
 \qquad
 \E\abs{g_t(\theta)}^2=1.
\]
Thus the unconditional fixed-state version of
\eqref{eq:weak-population-radial} holds with $h_t=0$, and the
corresponding second-moment bound holds with $q_t=1$.  Nevertheless, from
$\theta_1=0$, SGD gives
\[
 \theta_{t+1}=\theta_t+\eta S,
 \qquad
 \theta_t=(t-1)\eta S,
\]
so $\E\abs{\theta_t}=(t-1)\eta$.  The reason is selection by the past:
after the first update, $\theta_t$ has the same sign as $S$, and the same
gradient then drives the iterate outward at every step.  Equivalently,
\[
 \bar g_t(\theta)=\E_{t-1}[-S]=-S,
 \qquad t\ge2,
\]
so the conditional population field correctly detects that the process is
not restorative.

Now suppose the pathwise weak restorative condition of
\citet{angelopoulos2025gradient} holds at the origin with
horizon $h_t$ and deterministic gradient bound $B_t$.  Fix a deterministic
$\theta\in\R^d$.  The original uniform inequalities give
\[
 \ip{g_t(\theta)}{\theta}\ge0
 \quad\text{when }\norm{\theta}>h_t,
 \qquad
 \norm{g_t(\theta)}^2\le B_t^2
 \quad\text{a.s.}
\]
Conditional expectation preserves both pointwise inequalities.  Therefore
\[
 \ip{\bar g_t(\theta)}{\theta}\ge0
 \quad\text{when }\norm{\theta}>h_t,
 \qquad
 \E_{t-1}[\norm{g_t(\theta)}^2]\le B_t^2.
\]
Because the original conditions hold uniformly in $\theta$ on one
probability-one event, these conditional inequalities can also be chosen to
hold simultaneously in $\theta$.  Hence
\cref{ass:weak-l2-restoration} holds with $q_t=B_t^2$.

\begin{proof}[Proof of \cref{thm:weak-l2-stability}]
\leavevmode\phantomsection\label{app:proof-weak-l2-stability}%
Write $A_t:=\{\norm{\theta_t}>h_t\}$.  Since $\theta_t$ is
$\cF_{t-1}$-measurable and the inequalities in
\cref{ass:weak-l2-restoration} hold simultaneously for every $\theta$, we
may evaluate them at $\theta_t$.  Thus, almost surely,
\[
 \ip{\bar g_t(\theta_t)}{\theta_t}\ge0\quad\text{on }A_t,
 \qquad
 \E_{t-1}[\norm{g_t(\theta_t)}^2]\le q_t.
\]
Conditional Jensen also gives
\[
 \norm{\bar g_t(\theta_t)}^2
 \le\E_{t-1}[\norm{g_t(\theta_t)}^2]
 \le q_t.
\]
Using the restorative sign on $A_t$ and Cauchy--Schwarz on $A_t^c$,
\begin{align*}
 -\ip{\bar g_t(\theta_t)}{\theta_t}
 &=-\ip{\bar g_t(\theta_t)}{\theta_t}\ind{A_t}
   -\ip{\bar g_t(\theta_t)}{\theta_t}\ind{A_t^c}\\
 &\le \norm{\bar g_t(\theta_t)}\norm{\theta_t}\ind{A_t^c}
 \le h_t\sqrt{q_t}.
\end{align*}
Substituting these bounds into \eqref{eq:population-energy-recursion}
at $\theta=\theta_t$ yields
\[
 \E_{t-1}[\norm{\theta_{t+1}}^2]
 \le\norm{\theta_t}^2+2\eta h_t\sqrt{q_t}+\eta^2q_t.
\]
With $m_t:=\E\norm{\theta_t}^2$, the tower property therefore gives
\[
 m_{t+1}\le m_t+\mu_t.
\]
Iterating from the deterministic initial point gives
\[
 m_t
 \le\norm{\theta_1}^2+\sum_{j=1}^{t-1}\mu_j
 =(r_t^{\mathrm w})^2.
\]
Cauchy--Schwarz yields
$\E\norm{\theta_t}\le\sqrt{\E\norm{\theta_t}^2}\le r_t^{\mathrm w}$.
Combining this inequality with \eqref{eq:endpoint-window} at $s=1$
proves \eqref{eq:weak-expectation-guarantee}.
Under the uniform bounds $h_t\le\bar h$ and $q_t\le\bar q$,
\[
 \sum_{j=1}^T\mu_j
 \le T(2\eta\bar h\sqrt{\bar q}+\eta^2\bar q),
\]
which proves \eqref{eq:weak-sqrt-T} and the stated $O(T^{-1/2})$ rate.
\end{proof}

\begin{proof}[Proof of \cref{prop:univariate-weak-counterexample}]
\leavevmode\phantomsection\label{app:proof-univariate-weak-counterexample}%
Let $Z_t$ be i.i.d.\ Rademacher variables and set
$\ell(\theta;1)=\abs{\theta}$ and $\ell(\theta;-1)=-\theta$.
For $\abs{\theta}$, select the subgradient $-1$ at zero.
The selected score $g_t(\theta)=g(\theta,Z_t)$ equals $Z_t$ for
$\theta>0$ and $-1$ for $\theta\le0$. Hence $\abs{g_t(\theta)}=1$ and
$\theta\bar g_t(\theta)=(-\theta)_+\ge0$, verifying weak restorativity.
The scaled iterate $\theta_t/\eta$ moves from zero to one with probability
one, and from any positive integer $k$ to $k-1$ or $k+1$ with equal
probabilities. These are the transitions of $\abs{S_t}$ for a simple
symmetric random walk $S_t$ started at $S_0=0$. Thus
$\theta_{T+1}/\eta$ has the law of $\abs{S_T}$. Since
$\E S_T^2=T$ and $\E S_T^4=3T^2-2T$, H\"older's inequality and
Cauchy--Schwarz give
\[
 \sqrt{T/3}\le\frac{(\E S_T^2)^{3/2}}{(\E S_T^4)^{1/2}}
 \le\E\abs{S_T}\le\sqrt T.
\]
The i.i.d.\ observations give $Q_{t,T}=Q_t$ for every $t\le T$.
The full-trajectory identity \eqref{eq:joint-window-decomposition}
therefore gives $J_T(w^{(T)})=-\E\theta_{T+1}/(\eta T)$.
\end{proof}

\subsection{Proofs and supplementary details for strong restorativity}
\label{app:strong}

\begin{proof}[Proof of \cref{rem:strong-versus-weak}]
\leavevmode\phantomsection\label{app:strong-versus-weak}%
Under \textup{(R)}, the radial inequality
\eqref{eq:strong-radial-curvature} implies
\eqref{eq:weak-population-radial} with the same $h_t$.  Moreover, with
$U:=\norm{g_t(\theta)}$, conditional Lyapunov's inequality gives
\[
 \E_{t-1}[\norm{g_t(\theta)}^2]
 \le
 \E_{t-1}[\norm{g_t(\theta)}^p]^{2/p}
 \le L_p^2.
\]
Thus \eqref{eq:weak-population-second-moment} holds with the deterministic
choice $q_t=L_p^2$.

Under \textup{(Q)}, \eqref{eq:strong-quadratic-curvature} implies
\eqref{eq:weak-population-radial} with the same $h_t$, but a uniform second-moment
bound need not exist.  Indeed, take $d=1$, $\eta=1$, and the
deterministic squared loss
\[
 \ell(\theta)=\frac12\theta^2,
 \qquad g_t(\theta)=\bar g_t(\theta)=\theta.
\]
Then \textup{(Q)} holds with $a=\gamma=1$ and $h_t=L_t=0$, because
\[
 \bar g_t(\theta)\theta=\theta^2,
 \qquad
 \E_{t-1}[g_t(\theta)^2]=\theta^2.
\]
But \eqref{eq:weak-population-second-moment} would require
$\theta^2\le q_t$ simultaneously for every $\theta\in\R$, which is
impossible for any finite $q_t$.  Hence \textup{(Q)} does not imply the
complete weak assumption.
\end{proof}

\begin{proof}[Proof of \cref{rem:original-geq-strong}]
\leavevmode\phantomsection\label{app:original-geq-strong-details}%
\emph{Part \textup{(i)}.}  Let $S_t$ be i.i.d.\ Rademacher variables,
take $\eta=1$ and define
\[
 k_s:=1+\sqrt{1+s},\qquad
 g_s(x):=
 \begin{cases}
 x+\operatorname{sgn}(x)\sqrt{x^2+s},&\abs x>1,\\
 1+k_sx-\abs x,&\abs x\le1.
 \end{cases}
\]
For each $s\in\{-1,1\}$, $g_s$ is continuous and nondecreasing,
including at $x=-1,0,1$.  Hence
$\ell_s(x):=\int_0^xg_s(u)\,du$ is differentiable and convex.
Use the natural filtration and set $g_t=g_{S_t}$.
On $\abs x\le1$, $\abs{g_s(x)}\le1+\sqrt2$.
For $\abs x>1$, independence and direct expansion give
\begin{align*}
 \bar g_t(x)x
 &=x^2+\abs x\,\E\sqrt{x^2+S_t}\ge x^2,\\
 \E_{t-1}[g_t(x)^2]
 &=2x^2+2\abs x\,\E\sqrt{x^2+S_t}
 =2\bar g_t(x)x.
\end{align*}
Thus \eqref{eq:strong-quadratic-curvature} and
\eqref{eq:strong-local-gradient-moment} hold with
$a=1$, $\gamma=1/2$, $h_t=1$, and $L_t=1+\sqrt2$, at
$\eta=2\gamma$.

Start from $\theta_1=0$ and put $V_t=\theta_t^2$.
At $\theta_t=0$, $g_t(0)=1$, so $V_{t+1}=1$.
At $V_t\ge1$, the update gives $V_{t+1}=V_t+S_t$; this includes
$\theta_t=\pm1$ by the interior formula.  Consequently, $V_t$ takes
nonnegative integer values and follows the reflected simple random walk:
\[
 V_{t+1}=
 \begin{cases}
 1,&V_t=0,\\
 V_t+S_t,&V_t\ge1.
 \end{cases}
\]
Define
\[
 W_0:=0,\qquad W_n:=\sum_{j=1}^nS_j,\qquad n\ge1.
\]
Then $(W_n)$ is a simple symmetric random walk starting at zero.
The transition probabilities above show that $V_{n+1}$ has the law
of $\abs{W_n}$.
For $n\ge1$, $\E W_n^2=n$ and $\E W_n^4=3n^2-2n\le3n^2$.
For $A_n:=\{W_n^2\ge n/2\}$, Cauchy--Schwarz gives
\[
 n=\E W_n^2
 \le\frac n2+\sqrt{\E W_n^4\,\PP(A_n)}
 \le\frac n2+n\sqrt{3\PP(A_n)}.
\]
Hence $\PP(A_n)\ge1/12$, and
\[
 \E\abs{\theta_{n+1}}
 =\E\sqrt{\abs{W_n}}
 \ge\frac1{12}\left(\frac n2\right)^{1/4}
 \longrightarrow\infty.
\]

\emph{Part \textup{(ii)}.}  We first show that the original conditions
need not imply either
\textup{(Q)} or \textup{(R)}.  Consider the deterministic scalar loss
\[
 \ell(\theta)=\frac12\log(1+\theta^2),
 \qquad
 g(\theta)=\frac{\theta}{1+\theta^2},
\]
and take $\eta=1$, $h_t=1$, and $L=1/2$.  Since
$\abs{g(\theta)}\le1/2$ and
\[
 g(\theta)\theta
 =\frac{\theta^2}{1+\theta^2}
 >\frac12
 \ge\frac{\eta L^2}{2}
 \qquad\text{when }\abs\theta>1,
\]
the condition with a global gradient bound holds. The condition with a
local gradient bound also holds since $L_t=1/2$ is valid and, outside
the horizon,
\[
 g(\theta)\theta\ge\frac{\eta}{2}g(\theta)^2.
\]
Here $\bar g_t=g$.  Nevertheless, as $\abs{\theta}\to\infty$,
\[
 \frac{\bar g_t(\theta)\theta}{\theta^2}
 =\frac{1}{1+\theta^2}\longrightarrow0,
 \qquad
 \frac{\bar g_t(\theta)\theta}{\abs\theta}
 =\frac{\abs\theta}{1+\theta^2}\longrightarrow0.
\]
Thus no $a>0$ can satisfy \textup{(Q)}, and no $b>0$ can satisfy
\textup{(R)}.

We next verify the pathwise bounds. Under the global gradient bound
and the corresponding exterior curvature condition, if $\norm{\theta_t}\le h_t$, then
\[
 \norm{\theta_{t+1}}
 \le\norm{\theta_t}+\eta\norm{g_t(\theta_t)}
 \le h_t+\eta L
 \le\bar h+\eta L.
\]
If $\norm{\theta_t}>h_t$, expansion of the update and the two pathwise
hypotheses gives
\[
 \norm{\theta_{t+1}}^2
 \le\norm{\theta_t}^2-\eta^2L^2+\eta^2L^2
 =\norm{\theta_t}^2.
\]
Consequently,
\[
 \sup_{t\ge1}\norm{\theta_t}
 \le\max\{\norm{\theta_1},\bar h+\eta L\}
 \quad\text{almost surely}.
\]
For the local gradient bounds, write $L_{\rm in}:=\sup_tL_t<\infty$.
The gradient-quadratic condition holds pathwise with a coefficient
$\gamma\ge\eta/2$, so outside the horizon
\[
 \norm{\theta_t-\eta g_t(\theta_t)}^2
 \le\norm{\theta_t}^2-\eta(2\gamma-\eta)\norm{g_t(\theta_t)}^2
 \le\norm{\theta_t}^2.
\]
This includes equality $\eta=2\gamma$.  The same two-region argument applies.
When $\norm{\theta_t}\le h_t$, local boundedness gives
$\norm{\theta_{t+1}}\le\bar h+\eta L_{\rm in}$; outside the horizon, its pathwise
curvature condition gives $\norm{\theta_{t+1}}^2\le\norm{\theta_t}^2$.  Therefore
\[
 \sup_{t\ge1}\norm{\theta_t}
 \le\max\{\norm{\theta_1},\bar h+\eta L_{\rm in}\}
 \quad\text{almost surely}.
\]
Squaring and taking expectations proves the asserted uniform bounds.
\end{proof}

\subsubsection{Polynomial negative drift and uniform moments}
\label{app:polynomial-negative-drift}
Theorem~1 of Pemantle and Rosenthal \cite{pemantle1999moment} states the
following.  Let $R_t$ be $\cF_{t-1}$-measurable for every $t$, suppose
$R_1\le J$, and assume that, for constants $a,V>0$ and $p>2$,
\[
 \E_{t-1}[R_{t+1}-R_t]\le-a
 \quad\text{on }\{R_t>J\},
 \qquad
 \E_{t-1}[\abs{R_{t+1}-R_t}^p]\le V.
\]
Then, for every $0<r<p-1$, there is a finite constant depending only on
$(p,r,a,J,V)$ such that, with $R_t^+:=\max\{R_t,0\}$,
\begin{equation}
 \sup_{t\ge1}\E[(R_t^+)^r]
 \le\mathfrak C_{p,r}(a,J,V).
 \label{eq:polynomial-negative-drift-principle}
\end{equation}
The proof decomposes the process at its last visit to $(-\infty,J]$
and applies a Burkholder moment inequality to the subsequent centered
increments. It allows arbitrary adapted increments. The restriction
$r<p-1$ gives the threshold $p>2$ for first-moment control, and the
examples in the cited paper show that this moment range is sharp.
For $r=1$ and $J\ge0$, the remark following Corollary~2 of
\citet{pemantle1999moment} gives the choice
\[
 \mathfrak C_{p,1}(a,J,V)=J+a\,c(p,1,V/a^p,0,1),
\]
where $c$ is the explicit normalized bound in that remark. This scaling
follows by applying the normalized result to $(R_t-J)/a$.

\subsubsection{Strong population-restorative stability}
\label{app:proof-strong-l2-stability}
\begin{proof}[Proof of Theorem~\ref{thm:strong-l2-stability}]
We treat the alternatives separately.

\emph{Quadratic population curvature.}
Outside the horizon, \textup{(Q)} controls both the squared radius and the
conditional gradient second moment. This gives a contraction there, while
the local second-moment bound controls updates inside the horizon.
Fix $\theta$ with $r:=\norm{\theta}>h_t$.  Conditional
Cauchy--Schwarz and \eqref{eq:strong-quadratic-curvature} give
\[
 \ip{\bar g_t(\theta)}{\theta}^2
 \le r^2\E_{t-1}[\norm{g_t(\theta)}^2]
 \le\frac{r^2}{\gamma}\ip{\bar g_t(\theta)}{\theta}.
\]
Since $\ip{\bar g_t(\theta)}{\theta}\ge ar^2>0$, division yields
$a\le1/\gamma$.  For $s:=\eta/\gamma\in(0,2)$,
\[
 \rho_Q=a\gamma(2s-s^2)
 =a\gamma\{1-(s-1)^2\}\in(0,1].
\]
Outside the horizon, \eqref{eq:population-energy-recursion} therefore
implies
\begin{align*}
 \E_{t-1}[\norm{\theta-\eta g_t(\theta)}^2]
 &\le r^2-\eta(2-\eta/\gamma)\ip{\bar g_t(\theta)}{\theta}\\
 &\le(1-\rho_Q)r^2.
\end{align*}
Inside the horizon, conditional Cauchy--Schwarz and
\eqref{eq:strong-local-gradient-moment} give
\begin{align*}
 \E_{t-1}[\norm{\theta-\eta g_t(\theta)}^2]
 &\le r^2+2\eta rL_t+\eta^2L_t^2\\
 &\le(1-\rho_Q)r^2+\rho_Q\bar h^2+2\eta\bar hL_{\rm in}+\eta^2L_{\rm in}^2.
\end{align*}
Set $V_t:=\norm{\theta_t}^2$ and
$K:=\bar h^2+(2\eta\bar hL_{\rm in}+\eta^2L_{\rm in}^2)/\rho_Q$.
The inequalities hold simultaneously for every state, so they apply
at the predictable iterate and give
\[
 \E_{t-1}[V_{t+1}]
 \le(1-\rho_Q)V_t+\rho_Q K.
\]
Taking expectations and using $0<\rho_Q\le1$, induction yields
$\sup_t\E V_t\le\max\{V_1,K\}$.
This proves \eqref{eq:strong-quadratic-radius}.

\emph{Polynomial-moment radial population curvature.}
Put
\[
 r:=\norm{\theta},
 \qquad
 r^+:=\norm{\theta-\eta g(\theta,Z_t)},
 \qquad
 \Delta:=r^+-r,
 \qquad
 U:=\norm{g(\theta,Z_t)}.
\]
Outside the horizon, \textup{(R)} gives a mean inward radial force of at
least $b$. The moment bound allows unbounded gradients and controls their
tails by Markov's inequality, $\PP(U>x\mid\cF_{t-1})\le(L_p/x)^p$ for $x>0$.
This combination applies to logistic and quantile loss with unbounded
features in \cref{subsec:logistic-example,subsec:quantile-example}.
The reverse triangle inequality gives
\begin{equation}
 \abs{\Delta}\le\eta U.
 \label{eq:radial-increment-bound}
\end{equation}
Conditional Lyapunov's inequality and
\eqref{eq:strong-radial-polynomial-moment} give
\begin{equation}
 \E_{t-1}[U^2]
 \le L_p^2=m_2.
 \label{eq:radial-polynomial-second-moment}
\end{equation}
For $r>0$, concavity of the square root gives the tangent-line bound
\[
 \sqrt{x}\le r+\frac{x-r^2}{2r},
 \qquad x\ge0.
\]
Apply this inequality with
\[
 x=(r^+)^2
 =r^2-2\eta\ip{g(\theta,Z_t)}{\theta}
       +\eta^2\norm{g(\theta,Z_t)}^2.
\]
Subtracting $r$ then gives
\begin{align*}
 \Delta
 &=\sqrt{r^2-2\eta\ip{g(\theta,Z_t)}{\theta}
          +\eta^2\norm{g(\theta,Z_t)}^2}-r\\
 &\le-\eta\ip{g(\theta,Z_t)}
              {\frac{\theta}{r}}
       +\frac{\eta^2\norm{g(\theta,Z_t)}^2}{2r}.
\end{align*}
If $r>R_0$, then $r>\bar h\ge h_t$, so
\eqref{eq:strong-radial-curvature} applies.  Taking conditional
expectations in the last display and using
\eqref{eq:radial-polynomial-second-moment}
gives
\begin{align}
 \E_{t-1}[\Delta]
 &\le-\eta b+\frac{\eta^2m_2}{2r}\notag\\*
 &\le-\frac{\eta b}{2},
 \label{eq:negative-radial-drift}
\end{align}
because $r>R_0\ge\eta m_2/b$.

Now evaluate at the predictable iterate and set
\[
 R_t:=\norm{\theta_t},
 \qquad \Delta R_t:=R_{t+1}-R_t.
\]
The preceding calculation and the simultaneous formulation of
\textup{(R)} imply
\[
 \E_{t-1}[\Delta R_t]\le-a_0
 \quad\text{on }\{R_t>R_0\},
 \qquad a_0=\frac{\eta b}{2}.
\]
Moreover, \eqref{eq:radial-increment-bound} and the conditional $p$th
moment assumption give
\[
 \E_{t-1}[\abs{\Delta R_t}^p]
 \le\eta^p\E_{t-1}[\norm{g_t(\theta_t)}^p]
 \le(\eta L_p)^p=V_p.
\]
Thus the radius process satisfies the two hypotheses of
\eqref{eq:polynomial-negative-drift-principle}, except possibly for its
initial location.  Put
\[
 d_0:=(R_1-R_0)_+,
 \qquad \widetilde R_t:=R_t-d_0.
\]
Then $\widetilde R_1\le R_0$, its increments equal those of $R_t$, and
$\widetilde R_t>R_0$ implies $R_t>R_0$.  Hence
\eqref{eq:polynomial-negative-drift-principle} with
$(a,J,V,r)=(a_0,R_0,V_p,1)$ yields
\[
 \sup_{t\ge1}\E[\widetilde R_t^+]
 \le\mathfrak C_{p,1}(a_0,R_0,V_p).
\]
Since $R_t\le\widetilde R_t^++d_0$, it follows that
\[
 \sup_{t\ge1}\E R_t
 \le\mathfrak C_{p,1}(a_0,R_0,V_p)+d_0
 =R_\star.
\]
This proves \eqref{eq:strong-radial-radius}.

Under \textup{(Q)}, Cauchy--Schwarz gives
$\E\norm{\theta_t}\le\{\E\norm{\theta_t}^2\}^{1/2}\le R_\star$.
Together with the preceding radial argument, this proves
\eqref{eq:strong-uniform-l1} under both alternatives.
\end{proof}

\subsubsection{Logarithmic growth under radial curvature and second moments}
\label{app:radial-second-moment-log-growth}
\begin{proof}[Upper bound in \cref{rem:radial-second-moment}]
Retain
\eqref{eq:strong-radial-curvature} with $b>0$ and
$\bar h:=\sup_t h_t<\infty$, but replace
\eqref{eq:strong-radial-polynomial-moment} by
\[
 \E_{t-1}[\norm{g_t(\theta)}^2]\le B^2
 \quad\text{uniformly in }t,\theta.
\]
Set
\[
 J:=\max\left\{\norm{\theta_1},\bar h,\frac{\eta B^2}{b}\right\},
 \qquad a_0:=\frac{\eta b}{2},
 \qquad V:=\eta^2B^2.
\]
Then, for every integer $T\ge1$,
\begin{equation}
 \E\norm{\theta_{T+1}}
 \le J+\sqrt V+a_0+
       \frac{32V}{a_0}\bigl(1+\lfloor\log_2 T\rfloor\bigr).
 \label{eq:radial-logarithmic-bound}
\end{equation}

Write $R_t:=\norm{\theta_t}$ and $\Delta R_t:=R_{t+1}-R_t$.
The reverse triangle inequality gives
$\E_{t-1}[(\Delta R_t)^2]\le V$.  For $R_t>J$, the tangent-line inequality for
the square root, applied to \eqref{eq:population-energy-recursion}, gives
\[
 \E_{t-1}[\Delta R_t]
 \le-\eta b+\frac{\eta^2 B^2}{2R_t}
 \le-a_0.
\]
Thus the radius has a fixed negative conditional drift outside $[0,J]$.
Put
\[
 m_t^\Delta:=\E_{t-1}[\Delta R_t],\qquad
 M_0:=0,\qquad M_n:=\sum_{t=1}^n(\Delta R_t-m_t^\Delta).
\]
Since $\Delta R_t$ is $\cF_t$-measurable and $m_t^\Delta$ is
$\cF_{t-1}$-measurable, the centered increment
$\xi_t:=\Delta R_t-m_t^\Delta$ is $\cF_t$-measurable and satisfies
\[
 \E_{t-1}[\xi_t]=0,\qquad
 \E_{t-1}[\xi_t^2]
 =\E_{t-1}[(\Delta R_t)^2]-(m_t^\Delta)^2\le V.
\]
Thus each $\xi_t$ is square-integrable, with conditional variance at
most $V$.  Consequently, $M_n$ is an $\cF_n$-measurable finite sum of
square-integrable increments, and
$\E_{n-1}[M_n]=M_{n-1}+\E_{n-1}[\xi_n]=M_{n-1}$.
This proves that $(M_n)$ is a square-integrable martingale with respect
to $(\cF_n)$.  Conditional Jensen's inequality also gives
$\abs{m_t^\Delta}^2\le\E_{t-1}[(\Delta R_t)^2]\le V$.

Moreover, for $s<t$, the earlier increment $\xi_s$ is
$\cF_{t-1}$-measurable, so the tower property gives
\[
 \E[\xi_s\xi_t]
 =\E\!\left[\E_{t-1}[\xi_s\xi_t]\right]
 =\E\!\left[\xi_s\E_{t-1}[\xi_t]\right]=0.
\]
The product is integrable by Cauchy--Schwarz.  Hence distinct centered
increments are orthogonal in $L^2$, and all cross terms vanish:
\[
 \E[M_n^2]
 =\sum_{t=1}^n\E[\xi_t^2]
   +2\sum_{1\le s<t\le n}\E[\xi_s\xi_t]
 =\sum_{t=1}^n\E[\xi_t^2]\le nV.
\]
The same argument gives $\E\abs{M_v-M_u}^2\le(v-u)V$ for any
deterministic integers $0\le u\le v$.

Fix $T\ge1$ and $x\ge0$, and set $C:=J+\sqrt V+a_0$.
On $\{R_{T+1}>C+x\}$, let $s$ be the last index in
$\{1,\ldots,T\}$ for which $R_s\le J$; such an index exists because
$R_1\le J$.  Since $R_s\le J$, the negative-drift condition need not
apply at time $s$, and we use the bound $m_s^\Delta\le\sqrt V$ instead.
For each of the remaining $T-s$ steps, $R_t>J$ and hence
$m_t^\Delta\le-a_0$, for $t=s+1,\ldots,T$.  Therefore,
\[
 \begin{aligned}
 R_{T+1}
 &=R_s+\sum_{t=s}^T m_t^\Delta+M_T-M_{s-1}\\
 &=R_s+m_s^\Delta+\sum_{t=s+1}^T m_t^\Delta+M_T-M_{s-1}\\
 &\le J+\sqrt V-a_0(T-s)+M_T-M_{s-1}\\
 &=C-a_0(T+1-s)+M_T-M_{s-1}.
 \end{aligned}
\]
Write $k:=T+1-s\in\{1,\ldots,T\}$ for the excursion length.
The preceding inequality implies that, on $\{R_{T+1}>C+x\}$,
$M_T-M_{s-1}>x+a_0k$.  Group the possible values of $k$ into
dyadic intervals $[m,2m)$, where $m=2^j$ and
$j=0,\ldots,\lfloor\log_2 T\rfloor$.  For a fixed such $m$, put
\[
 u:=\max\{0,T-2m\},\qquad
 Z_j:=\max_{u\le i\le T}\abs{M_i-M_u}.
\]
If $m\le k<2m$, then $s-1=T-k\in[u,T]$, so
\[
 M_T-M_{s-1}
 \le\abs{M_T-M_u}+\abs{M_{s-1}-M_u}\le2Z_j.
\]
It follows that
\[
 \{R_{T+1}>C+x,\ m\le k<2m\}
 \subseteq\left\{Z_j>\frac{x+a_0m}{2}\right\}.
\]
Doob's $L^2$ maximal inequality on the deterministic interval $[u,T]$
and the increment bound proved above give
\[
 \E[Z_j^2]\le4\E\abs{M_T-M_u}^2
 \le4(T-u)V\le8mV.
\]
Thus Markov's inequality applied to $Z_j^2$ yields
\[
 \PP(R_{T+1}>C+x,\ m\le k<2m)
 \le\PP\!\left(Z_j>\frac{x+a_0m}{2}\right)
 \le\frac{4\E[Z_j^2]}{(x+a_0m)^2}
 \le\frac{32Vm}{(x+a_0m)^2}.
\]
Every possible excursion length belongs to one of these dyadic
intervals.  Taking a union bound therefore gives
\[
 \PP(R_{T+1}>C+x)
 \le\sum_{j=0}^{\lfloor\log_2 T\rfloor}
       \frac{32V\,2^j}{(x+a_0 2^j)^2}.
\]

To integrate this bound, note that for every $m>0$,
\[
 \int_0^\infty\frac{m}{(x+a_0m)^2}\,dx
 =\left[-\frac{m}{x+a_0m}\right]_0^\infty=\frac1{a_0}.
\]
Using the tail-integral formula for the nonnegative random variable
$(R_{T+1}-C)_+$, we obtain
\[
 \begin{aligned}
 \E[(R_{T+1}-C)_+]
 &=\int_0^\infty\PP(R_{T+1}>C+x)\,dx\\
 &\le32V\sum_{j=0}^{\lfloor\log_2 T\rfloor}
       \int_0^\infty\frac{2^j}{(x+a_0 2^j)^2}\,dx\\
 &=\frac{32V}{a_0}\bigl(1+\lfloor\log_2 T\rfloor\bigr).
 \end{aligned}
\]
Each dyadic interval contributes the same constant $32V/a_0$, and
there are $1+\lfloor\log_2 T\rfloor$ such intervals; this is the source
of the logarithmic factor.  Finally,
$\E R_{T+1}\le C+\E[(R_{T+1}-C)_+]$ proves
\eqref{eq:radial-logarithmic-bound}.  This argument uses neither
independence nor a Markov assumption.
\end{proof}

\subsubsection{A matching logarithmic counterexample}
\label{app:radial-second-moment-counterexample}
\begin{proof}[Lower bound in \cref{rem:radial-second-moment}]
We construct a scalar sequence of convex losses that satisfies the radial
population inequality and a uniform conditional gradient second-moment
bound, but attains logarithmic first-moment growth along a sequence of times.
The construction is a convex-loss realization of the sharp $p=2$
phenomenon in the negative-drift theorem.

Let $\eta=1$ and $\theta_1=0$.  Arrange time into blocks indexed by
$j\ge1$, and set $M_j:=2^j$.  Block $j$ consists of an active phase of
$M_j$ steps followed by a cleanup phase of $2M_j$ steps.  Index the active
steps in reverse order by $k=M_j,M_j-1,\ldots,1$.  At the step indexed by
$k$, draw, independently of the past,
\[
 B_{j,k}\sim\operatorname{Bernoulli}(k^{-2}).
\]
If $B_{j,k}=0$, use the loss $\ell_{j,k}(\theta)=\abs\theta$ and select
$g_{j,k}(0)=0$.  If $B_{j,k}=1$, use
\[
 \ell_{j,k}(\theta)=\max\{\theta,-2k\theta\}
\]
and select $g_{j,k}(0)=-2k$.  Away from zero, these selections are
\[
 g_{j,k}(\theta)=
 \begin{cases}
  -1,&\theta<0, B_{j,k}=0,\\
  -2k,&\theta<0, B_{j,k}=1,\\
  1,&\theta>0.
 \end{cases}
\]
Every displayed loss is convex, and each selected value at zero is a valid
subgradient.  During the cleanup phase use $\abs\theta$, with the same
selection $g(0)=0$.

At an active step, direct calculation gives, simultaneously for every
$\theta$,
\[
 \E_{t-1}[g_{j,k}(\theta)^2]
 =
 \begin{cases}
  5-k^{-2},&\theta<0,\\
  4,&\theta=0,\\
  1,&\theta>0,
 \end{cases}
 \le5,
\]
whereas the conditional mean gradient is
\[
 \bar g_t(\theta)=
 \begin{cases}
  -(1+2/k-k^{-2}),&\theta<0,\\
  -2/k,&\theta=0,\\
  1,&\theta>0.
 \end{cases}
\]
Hence
\begin{equation}
 \theta \bar g_t(\theta)\ge\abs\theta
 \qquad\text{for every }\theta\ne0.
 \label{eq:block-counterexample-radial}
\end{equation}
The cleanup steps satisfy the same radial inequality and have squared
gradient at most one.  Thus the radial condition holds with $b=1$ and
$h_t=0$, while
\begin{equation}
 \E_{t-1}[g_t(\theta)^2]\le5
 \quad\text{uniformly in }t\text{ and }\theta.
 \label{eq:block-counterexample-second-moment}
\end{equation}

It remains to examine the iterates.  Every active phase begins at zero.
Indeed, while the iterate is zero it remains there until the first
$B_{j,k}=1$, at which point it jumps to $2k$; it then decreases by one at
every remaining active step.  Its value at the end of the active phase is
therefore $k+1$.  The subsequent $2M_j$ cleanup steps return it to zero
before the next block.

Let $K_j$ be the index of the first successful Bernoulli variable in block
$j$.  Since $B_{j,1}=1$ almost surely, $K_j$ is well-defined, and
\[
 \PP(K_j=k)
 =\frac1{k^2}\prod_{r=k+1}^{M_j}\left(1-\frac1{r^2}\right)
 =\frac{M_j+1}{M_jk(k+1)}.
\]
Let $\tau_j$ denote the iterate index immediately after the active phase.
Since the preceding blocks use $3\sum_{i<j}M_i$ updates,
$\tau_j=1+3\sum_{i<j}M_i+M_j=4M_j-5$.  Hence
\begin{equation}
 \E\abs{\theta_{\tau_j}}
 =\sum_{k=1}^{M_j}(k+1)\PP(K_j=k)
 =\frac{M_j+1}{M_j}\sum_{k=1}^{M_j}\frac1k
 \asymp\log M_j\asymp\log\tau_j.
 \label{eq:block-counterexample-divergence}
\end{equation}
Together with \eqref{eq:radial-logarithmic-bound}, this proves the
claimed tightness.  The lower bound is along the active-phase endpoints;
the cleanup phases return the iterates to zero.  Since all iterates are
nonnegative and $\theta_1=0$, telescoping also gives, for $T_j:=\tau_j-1$,
\[
 \left|\E\left[\frac1{T_j}\sum_{t=1}^{T_j}g_t(\theta_t)\right]\right|
 =\E\left|\frac1{T_j}\sum_{t=1}^{T_j}g_t(\theta_t)\right|
 =\frac{\E\abs{\theta_{\tau_j}}}{T_j}
 \asymp\frac{\log T_j}{T_j}.
\]
Thus the logarithmic factor in the full-trajectory endpoint and
empirical-gradient bounds cannot generally be removed.  Consistently,
for every $p>2$, at
$\theta=0$ the active step indexed by $k$ satisfies
\[
 \E_{t-1}[\abs{g_{j,k}(0)}^p]=2^p k^{p-2},
\]
which is unbounded over the sequence of blocks; thus
\eqref{eq:strong-radial-polynomial-moment} fails for every $p>2$.
\end{proof}

\subsubsection{Why the conditional analogues of the pathwise conditions are not
sufficient}
\label{app:conditional-strong-analogues}

Consider the following conditional versions of the two pathwise
conditions of \citet{angelopoulos2025gradient}. Suppose that, almost surely,
simultaneously for every deterministic $\theta\in\R^d$, either
\begin{enumerate}[label=\textup{(\roman*)}]
\item
\[
 \E_{t-1}[\norm{g(\theta,Z_t)}^2]\le L^2
 \quad\text{for every }\theta\in\R^d,
\]
and
\[
 \E_{t-1}[\ip{g(\theta,Z_t)}{\theta}]
 \ge\frac{\eta L^2}{2}
 \quad\text{when }\norm{\theta}>h_t;
\]
or
\item
\[
 \E_{t-1}[\ip{g(\theta,Z_t)}{\theta}]
 \ge\frac{\eta}{2}
 \E_{t-1}[\norm{g(\theta,Z_t)}^2]
 \quad\text{when }\norm{\theta}>h_t,
\]
together with
\[
 \E_{t-1}[\norm{g(\theta,Z_t)}^2]
 \le L_t^2
 \quad\text{when }\norm{\theta}\le h_t.
\]
\end{enumerate}
The simultaneous formulation allows these inequalities to be evaluated at
the $\cF_{t-1}$-measurable iterate $\theta_t$.  Put
$V_t:=\norm{\theta_t}^2$.  On the event
$\{\norm{\theta_t}>h_t\}$, the conditional energy identity shows under
either condition that
\[
 \E_{t-1}[V_{t+1}]\le V_t.
\]
On the complementary event, conditional Minkowski gives
\[
 \{\E_{t-1}[V_{t+1}]\}^{1/2}
 \le\norm{\theta_t}+\eta
 \{\E_{t-1}[\norm{g(\theta_t,Z_t)}^2]\}^{1/2}
 \le h_t+\eta\widetilde L_t,
\]
where $\widetilde L_t=L$ in \textup{(i)} and
$\widetilde L_t=L_t$ in \textup{(ii)}.

To see exactly why these two bounds do not close, define
\[
 A_t:=\{\norm{\theta_t}>h_t\},
 \qquad
 C_t:=(h_t+\eta\widetilde L_t)^2.
\]
The event $A_t$ is $\cF_{t-1}$-measurable.  Combining the outside and
inside bounds gives the valid conditional inequality
\begin{equation}
 \E_{t-1}[V_{t+1}]
 \le V_t\ind{A_t}+C_t\ind{A_t^c}.
 \label{eq:conditional-naive-two-region}
\end{equation}
Taking expectations does not give $\E V_{t+1}\le\E V_t$.  Instead, with
$m_t:=\E V_t$,
\begin{align}
 m_{t+1}
 &\le \E[V_t\ind{A_t}]+C_t\PP(A_t^c)\notag\\
 &=m_t+\E[(C_t-V_t)\ind{A_t^c}]\notag\\
 &\le m_t+C_t\PP(A_t^c).
 \label{eq:conditional-naive-unclosed}
\end{align}
The outside inequality is useful only on $A_t$; neither conditional
analogue controls the accumulated inside contributions.  Even if
$C_t\le\bar C$ uniformly, iteration gives only
\[
 m_{T+1}
 \le m_1+\bar C\sum_{t=1}^T\PP(A_t^c)
 \le m_1+\bar C T,
\]
not a uniform bound.

The pathwise induction in \citet{angelopoulos2025gradient} relies on
the stronger inequality
\[
 V_{t+1}
 \le V_t\ind{A_t}+C_t\ind{A_t^c}
 \le\max\{V_t,C_t\}
 \qquad\text{almost surely}.
\]
The conditional analogues bound only the conditional mean of
$V_{t+1}$, so an outward realized overshoot can exceed both $V_t$ and
$C_t$ and no deterministic envelope can be propagated.

\paragraph{Logarithmic growth under both analogues.}
The block construction in
Appendix~\ref{app:radial-second-moment-counterexample} already provides
a counterexample to the sufficiency of both conditions.  Recall that it has
$\eta=1$ and
\[
 \theta \bar g_t(\theta)\ge\abs\theta,
 \qquad
 \E_{t-1}[g_t(\theta)^2]\le5.
\]
Take
\[
 h_t\equiv3,
 \qquad
 L=L_t=\sqrt5.
\]
Whenever $\abs\theta>3$,
\[
 \E_{t-1}[\theta g_t(\theta)]
 =\theta \bar g_t(\theta)
 \ge\abs\theta
 >3>\frac52
 =\frac{L^2}{2}
 \ge\frac12\E_{t-1}[g_t(\theta)^2].
\]
The global second-moment bound verifies the other requirement in
\textup{(i)}, and it also verifies the inside-horizon requirement in
\textup{(ii)}.  Thus both conditional analogues hold.  Nevertheless, the
calculation in Appendix~\ref{app:radial-second-moment-counterexample}
shows that
\[
 \E\abs{\theta_{\tau_j}}\asymp\log\tau_j\longrightarrow\infty.
\]
Hence neither conditional analogue implies the uniform $L^1$ bound of the
strong theorem.  This example still has only a logarithmic loss relative
to the $O(T^{-1})$ endpoint rate.  The next two examples show a polynomial
loss: $\E\abs{\theta_{T+1}}\asymp T^{1/2}$ under \textup{(i)} and
$\E\abs{\theta_{T+1}}\asymp T^{1/4}$ under \textup{(ii)}.
Their expected endpoint vectors have the same orders, so neither analogue
guarantees the fast endpoint rate even if logarithmic factors are ignored.

\paragraph{Analogue \textup{(i)}: square-root first-moment growth.}
\label{app:conditional-i-counterexample}
Take $d=1$, $\eta=1$, $\theta_1=0$, and let $(U_t)$ be independent
uniform random variables on $[0,1]$, with their natural filtration.
Define
\[
 a_t:=t+3,\qquad r_t:=\sqrt{a_t},\qquad
 \delta_t:=r_{t+1}-r_t
 =\frac1{r_{t+1}+r_t}\le\frac1{2r_t},
\]
and the random values
\[
 A_t:=-r_{t+1}\ind{U_t\le1/a_t},
 \qquad
 B_t:=
 \begin{cases}
 r_t,&U_t\le3/a_t,\\
 -\delta_t,&U_t>3/a_t.
 \end{cases}
\]
Define the gradient $g_t$ by linear interpolation between the five knots
\[
 \begin{array}{c|ccccc}
 \theta&-1&0&1&r_t&r_t+1\\ \hline
 g_t(\theta)&-2&A_t&2&B_t&2
 \end{array}
\]
and set $g_t(\theta)=-2$ for $\theta\le-1$ and
$g_t(\theta)=2$ for $\theta\ge r_t+1$.
The knots are distinct because $r_t\ge2$.
This continuous field is the gradient of the differentiable, coercive loss
$\ell_t(\theta):=\int_0^\theta g_t(u)\,du$.
It fits the observation model by taking $Z_t=(t,U_t)$; observations are
independent, although their distributions vary with time.

\emph{Verification of \textup{(i)}.}
We show that \textup{(i)} holds with $h_t=1$ and $L=2$.
Independence gives
\[
 \E_{t-1}[A_t^2]=\frac{a_t+1}{a_t}\le\frac54,
 \qquad
 \E_{t-1}[B_t^2]
 =3+\left(1-\frac3{a_t}\right)\delta_t^2
 \le3+\frac1{4a_t}<4.
\]
The squared gradients at the other knots and on the two tails equal four.
For any interpolation $g=(1-\lambda)g_0+\lambda g_1$, convexity of the
square gives
$\E_{t-1}[g^2]\le(1-\lambda)\E_{t-1}[g_0^2]
+\lambda\E_{t-1}[g_1^2]$.
Therefore
\[
 \E_{t-1}[g_t(\theta)^2]\le4
 \quad\text{for every }t,\theta.
\]
For the radial inequality, observe that
\[
 r_t\bar g_t(r_t)
 =r_t\E_{t-1}[B_t]
 =3-\left(1-\frac3{a_t}\right)r_t\delta_t
 \ge\frac52.
\]
Together with the deterministic values at the other positive knots, this
gives
\[
 \bar g_t(1)=2,\qquad
 \bar g_t(r_t)\ge\frac{5}{2r_t}\ge\frac2{r_t},\qquad
 \bar g_t(r_t+1)=2\ge\frac2{r_t+1}.
\]
To extend the bound $\bar g_t(\theta)\ge2/\theta$ between the knots,
take adjacent knots $a<b$, either $(a,b)=(1,r_t)$ or
$(a,b)=(r_t,r_t+1)$, and write
$\theta=(1-\lambda)a+\lambda b$ with $\lambda\in[0,1]$.
Taking conditional expectations in the linear interpolation gives
\[
 \begin{aligned}
 \bar g_t(\theta)
 &=(1-\lambda)\bar g_t(a)+\lambda\bar g_t(b)\\
 &\ge(1-\lambda)\frac2a+\lambda\frac2b\\
 &\ge\frac2{(1-\lambda)a+\lambda b}=\frac2\theta.
 \end{aligned}
\]
The last inequality follows from convexity of $x\mapsto2/x$ on
$(0,\infty)$: its graph lies below the chord joining its values at
$a$ and $b$.  On the positive tail $\theta\ge r_t+1>1$, the gradient
is deterministically two, so $\bar g_t(\theta)=2\ge2/\theta$ there
as well.  For $\theta<-1$, the gradient is $-2$, giving
$\theta\bar g_t(\theta)=-2\theta>2$.  Thus, simultaneously for every
$\abs\theta>1$,
\[
 \theta\bar g_t(\theta)\ge2=\frac{\eta L^2}{2},
\]
which completes the verification.

\emph{Exact iterate distribution.}
The update keeps $\theta_t$ in $\{0,r_t\}$.
From zero it jumps to $r_{t+1}$ with probability $1/a_t$ and otherwise
stays at zero.  From $r_t$ it returns to zero with probability $3/a_t$
and otherwise moves to $r_{t+1}$.
Consequently, with $p_t:=\PP(\theta_t=r_t)$,
\[
 p_{t+1}
 =\frac{1-p_t}{a_t}+\left(1-\frac3{a_t}\right)p_t
 =\frac1{a_t}+\left(1-\frac4{a_t}\right)p_t.
\]
Since $p_1=0$ and $a_1=4$, we have $p_2=1/4$; the recursion then gives
$p_t=1/4$ for every $t\ge2$.  Hence, for every $T\ge1$,
\begin{equation}
 \E\abs{\theta_{T+1}}=\E\theta_{T+1}
 =\frac{\sqrt{T+4}}4,
 \qquad
 \E\theta_{T+1}^2=\frac{T+4}{4}.
 \label{eq:conditional-i-growth}
\end{equation}
So
\[
 \left|\E\left[\frac1T\sum_{t=1}^Tg_t(\theta_t)\right]\right|
 =\frac{\sqrt{T+4}}{4T}\asymp T^{-1/2}.
\]

\paragraph{Analogue \textup{(ii)}: fourth-root first-moment growth.}
\label{app:conditional-ii-counterexample}
Use the i.i.d.\ scalar gradient fields $g_{S_t}$ from the proof of
\cref{rem:original-geq-strong}\textup{(i)} in
\proofappendix{app:original-geq-strong-details}, with $\eta=1$ and
$\theta_1=0$.  The calculations there give
\[
 \theta\bar g_t(\theta)
 =\frac12\E_{t-1}[g_t(\theta)^2]
 \quad\text{for }\abs\theta>1,
 \qquad
 \abs{g_t(\theta)}\le1+\sqrt2
 \quad\text{for }\abs\theta\le1.
\]
Thus \textup{(ii)} holds with $h_t=1$ and $L_t=1+\sqrt2$.
The squared iterates follow a reflected simple random walk, so
$\theta_{T+1}^2$ has the law of $\abs{W_T}$, where $W_T$ is a simple
symmetric random walk after $T$ steps.  The lower bound proved there,
together with $\E W_T^2=T$, yields
\begin{equation}
 \frac1{12}\left(\frac T2\right)^{1/4}
 \le\E\abs{\theta_{T+1}}
 =\E\abs{W_T}^{1/2}
 \le T^{1/4},
 \qquad T\ge1.
 \label{eq:conditional-ii-growth}
\end{equation}
The update recursion gives
$\theta_{T+1}=(-1)^T\abs{\theta_{T+1}}$, so telescoping yields
\[
 \left|\E\left[\frac1T\sum_{t=1}^Tg_t(\theta_t)\right]\right|
 =\frac{\E\abs{\theta_{T+1}}}{T}
 \asymp T^{-3/4}.
\]

\subsection{Restorativity, convexity, and dissipativity}
\label{app:convexity-dissipativity}

\paragraph{Convexity and smoothness.}
Work under the hypotheses of Section~\ref{subsec:convexity-dissipativity},
conditionally on the past. The assumed inclusion
$\bar g_t(\theta)\in\partial\bar\ell_t(\theta)$ gives
\[
 \bar\ell_t(w)\ge\bar\ell_t(\theta)
                     +\ip{\bar g_t(\theta)}{w-\theta}.
\]
Taking $w=0$ proves the stated weak radial inequality; the assumed
linear lower bound on the excess risk gives the radial inequality in
\textup{(R)}.

For the smooth comparison, fix $t$ and write $F=\bar\ell_t$.
Adding the two strong-convexity inequalities at $\theta$ and zero, and
using $\nabla F(0)=0$, gives
\[
 \ip{\nabla F(\theta)}{\theta}\ge\alpha\norm{\theta}^2.
\]
For completeness, co-coercivity follows from convexity and smoothness
as follows.  For fixed $y$, the function
$H_y(x):=F(x)-\ip{\nabla F(y)}x$ is convex, has a
$\beta$-Lipschitz gradient, and is minimized at $y$.  The descent
inequality at $x$ yields
\[
 H_y(y)\le H_y\bigl(x-\beta^{-1}\nabla H_y(x)\bigr)
 \le H_y(x)-\frac1{2\beta}\norm{\nabla F(x)-\nabla F(y)}^2.
\]
Interchanging $x,y$ and adding gives
\[
 \ip{\nabla F(x)-\nabla F(y)}{x-y}
 \ge\frac1\beta\norm{\nabla F(x)-\nabla F(y)}^2.
\]
Taking $y=0$ proves the claimed inequality for the mean gradient.

Now assume the uniform conditional variance bound in
Section~\ref{subsec:convexity-dissipativity}.  Given $0<\eta<2/\beta$,
choose $\eta/2<\gamma<1/\beta$ and set
\[
 a:=\alpha,\qquad
 h_t:=h:=\sqrt{\frac{\gamma\sigma^2}{\alpha(1-\gamma\beta)}},
 \qquad L_t:=L_{\rm in}:=\sqrt{\beta^2h^2+\sigma^2}.
\]
The conditional variance decomposition and co-coercivity imply
\[
 \E_{t-1}[\norm{g_t(\theta)}^2]
 \le\beta\ip{\bar g_t(\theta)}{\theta}+\sigma^2.
\]
Consequently, for $\norm{\theta}>h$,
\begin{align*}
 \ip{\bar g_t(\theta)}{\theta}
 -\gamma\E_{t-1}[\norm{g_t(\theta)}^2]
 &\ge(1-\gamma\beta)\alpha\norm{\theta}^2-\gamma\sigma^2\\
 &\ge0.
\end{align*}
The parameter-quadratic inequality already holds globally.  Inside
the horizon, $\bar g_t(0)=0$ and smoothness give
\[
 \E_{t-1}[\norm{g_t(\theta)}^2]
 \le\beta^2\norm{\theta}^2+\sigma^2\le L_{\rm in}^2.
\]
Together with $\eta<2\gamma$, these are all the requirements of
\textup{(Q)}.

\paragraph{Curvature between distant points.}
\citet[Assumption~(A3), pp.~4--5]{cheng2020nonconvex}
assume, for a fixed smooth potential $U$,
\[
 \ip{\nabla U(x)-\nabla U(y)}{x-y}\ge m\norm{x-y}^2
 \quad\text{for every }x,y\text{ with }\norm{x-y}>R.
\]
If $\nabla U(0)=0$, taking $y=0$ gives the parameter-quadratic
inequality in \textup{(Q)} for $\bar g_t=\nabla U$.  Our radial requirement
compares each point only with the origin, and is weaker than
requiring this inequality between every sufficiently separated pair.
They call the radial comparison \emph{one-point strong convexity outside
a ball}. Our restorative conditions also control stochastic-gradient
moments and permit time-varying conditional fields. In the general theory,
the origin need not minimize the conditional risk.

\paragraph{Dissipativity.}
\citet[Assumption~(A.3), p.~5]{raginsky2017nonconvex} require
\[
 \ip{w}{\nabla f(w,z)}\ge m\norm w^2-c
 \quad\text{for every }w,z,
 \qquad m>0,\quad c\ge0.
\]
For $\norm w^2\ge2c/m$, this is at least $(m/2)\norm w^2$.
Conditional averaging therefore gives the parameter-quadratic part
of \textup{(Q)} about zero, and hence the weak radial sign outside a
ball.  Their dissipativity requirement holds for every observation
$z$, whereas ours concerns the conditional mean gradient.  As above,
this radial inequality alone does not supply the gradient-moment
control or step-size restriction in full \textup{(Q)}.

\subsection{Stationary endpoint control through geometric mixing}
\label{subsec:geometric-mixing}

The restorative conditions of \cref{sec:restoration} give endpoint control without
stationarity.  When the data are i.i.d., a common invariant law can provide a
sharper mechanism after burn-in.  In this case $\bar g_t=\bar g$ for
every $t$, the mismatch term vanishes, and $(\theta_t)$ is a
time-homogeneous Markov chain.  This argument is not asserted for the general
drifting or dependent setting, where there need not be a single kernel or a
common invariant law.

\begin{assumption}[Geometric $W_1$ mixing]
\label{ass:geometric-w1}
The observations are i.i.d.  The Markov chain $(\theta_t)$ has an invariant
probability measure $\pi$ with finite first moment, and there are
$A<\infty$ and $\rho_{\mathrm{mix}}\in(0,1)$, possibly depending on $\eta$, such that
\begin{equation}
    W_1(\mathcal L(\theta_t),\pi)\le A\rho_{\mathrm{mix}}^{t-1},
    \qquad t\ge1.
    \label{eq:geometric-w1}
\end{equation}
Write $m_\pi:=\int\theta\,\pi(d\theta)$.
\end{assumption}

Only the weaker consequence
\begin{equation}
    \norm{\E\theta_t-m_\pi}\le A\rho_{\mathrm{mix}}^{t-1}
    \label{eq:geometric-mean-consequence}
\end{equation}
is needed below.  Equation~\eqref{eq:geometric-mean-consequence} may itself
be taken as the assumption.

\begin{theorem}[Exponential endpoint decay after i.i.d. burn-in]
\label{thm:geometric-mixing-window}
Under \cref{ass:geometric-w1}, for every $1\le s\le T$ and
$W=T-s+1$,
\begin{align}
    \norm{\E(\theta_s-\theta_{T+1})}
    &\le A(\rho_{\mathrm{mix}}^{s-1}+\rho_{\mathrm{mix}}^T),
        \label{eq:geometric-endpoint}\\
    \norm{J_T(w^{(W)})}
    =\norm{\E[\bar g(\widehat\theta_{s,T})]}
    &\le\frac{A(\rho_{\mathrm{mix}}^{s-1}+\rho_{\mathrm{mix}}^T)}{\eta W},
        \label{eq:geometric-population-geq}
\end{align}
where $w^{(W)}$ is uniform on $\{s,\ldots,T\}$.
\end{theorem}

For a fixed suffix length $W$, so that $s=T-W+1$, the endpoint in
\eqref{eq:geometric-endpoint} is $O(\rho_{\mathrm{mix}}^{T-W})$, and the population-GEQ
bound is exponentially small in the burn-in time.  This is the improvement
over the generic $W^{-1}$ endpoint envelope.  For the full prefix $s=1$,
however, the term $\rho_{\mathrm{mix}}^{s-1}=1$ remains, so the conclusion is only
$O(T^{-1})$; mixing does not erase the fixed initial endpoint.

The next condition gives a self-contained way to verify the mixing
assumption.  Let $\Phi_z(x):=x-\eta g(x,z)$.

\begin{proposition}[Contractive i.i.d. updates imply geometric mixing]
\label{prop:contractive-geometric-mixing}
Suppose $Z_1,Z_2,\ldots$ are i.i.d.,
$\E\norm{g(0,Z_1)}<\infty$, and for some $\rho_{\mathrm{mix}}\in(0,1)$,
\begin{equation}
    \E\norm{\Phi_{Z_1}(x)-\Phi_{Z_1}(y)}
    \le\rho_{\mathrm{mix}}\norm{x-y}
    \qquad\text{for all }x,y\in\R^d.
    \label{eq:mean-contractive-update}
\end{equation}
Then the SGD Markov kernel has a unique invariant law in
$\mathcal P_1(\R^d)$, denoted by $\pi$, and
\begin{equation}
    W_1(\mathcal L(\theta_t),\pi)
    \le\rho_{\mathrm{mix}}^{t-1}W_1(\delta_{\theta_1},\pi).
    \label{eq:contractive-w1-rate}
\end{equation}
Thus \cref{ass:geometric-w1} holds with
$A=W_1(\delta_{\theta_1},\pi)$.

In particular, \eqref{eq:mean-contractive-update} holds with
$\rho_{\mathrm{mix}}=(1-2\eta m+\eta^2L^2)^{1/2}<1$
(or any $\rho_{\mathrm{mix}}\in(0,1)$ if this expression is zero) if, almost surely for every $x,y$,
\begin{equation}
\begin{split}
    \ip{g(x,Z_1)-g(y,Z_1)}{x-y}&\ge m\norm{x-y}^2,\qquad m>0,\\
    \norm{g(x,Z_1)-g(y,Z_1)}&\le L\norm{x-y},
\end{split}
\label{eq:sample-contractive-conditions}
\end{equation}
and $0<\eta<2m/L^2$.
\end{proposition}

\begin{proof}[Proof of Theorem~\ref{thm:geometric-mixing-window}]
For any coupling $(X_t,X_\pi)$ of $\mathcal L(\theta_t)$ and $\pi$,
\[
    \norm{\E\theta_t-m_\pi}
    =\norm{\E(X_t-X_\pi)}
    \le\E\norm{X_t-X_\pi}.
\]
Taking the infimum over couplings and using
\eqref{eq:geometric-w1} proves
\eqref{eq:geometric-mean-consequence}.  Therefore
\[
\begin{split}
    \norm{\E(\theta_s-\theta_{T+1})}
    &\le\norm{\E\theta_s-m_\pi}
       +\norm{\E\theta_{T+1}-m_\pi}\\
    &\le A(\rho_{\mathrm{mix}}^{s-1}+\rho_{\mathrm{mix}}^T),
\end{split}
\]
which is \eqref{eq:geometric-endpoint}.  Since the observations are i.i.d.,
$\bar g_t=\bar g$ for every $t$, so the mismatch term in
\eqref{eq:joint-window-decomposition} vanishes.  Substitution proves
\eqref{eq:geometric-population-geq}.
\end{proof}

\begin{proof}[Proof of Proposition~\ref{prop:contractive-geometric-mixing}]
We first define the one-step transition kernel explicitly.  For
$x\in\R^d$ and a Borel set $B\subseteq\R^d$, let
\[
 \mathcal K(x,B)
 :=\PP\{\Phi_{Z_1}(x)\in B\}
 =\PP\{x-\eta g(x,Z_1)\in B\}.
\]
Thus, if the current iterate equals $x$, then
$\mathcal K(x,\cdot)$ is the probability distribution of the next
iterate.  For a probability measure $\mu$ on $\R^d$, define
\[
 (\mu\mathcal K)(B):=\int_{\R^d}\mathcal K(x,B)\,\mu(dx).
\]
Equivalently, if $X\sim\mu$ is independent of $Z_1$, then
\[
 \mu\mathcal K=\mathcal L\{\Phi_{Z_1}(X)\}.
\]
The i.i.d. assumption is what makes the same kernel $\mathcal K$ apply at
every time.

We next check that $\mathcal K$ maps $\mathcal P_1(\R^d)$ into itself.
Let $\mu\in\mathcal P_1(\R^d)$, take $X\sim\mu$ independently of $Z_1$,
and apply \eqref{eq:mean-contractive-update} with $y=0$.  The triangle
inequality gives
\[
\begin{split}
    \E\norm{\Phi_{Z_1}(X)}
    &\le\E\norm{\Phi_{Z_1}(X)-\Phi_{Z_1}(0)}
       +\E\norm{\Phi_{Z_1}(0)}\\
    &\le\rho_{\mathrm{mix}}\E\norm X+\eta\E\norm{g(0,Z_1)}<\infty.
\end{split}
\]
Hence the law $\mu\mathcal K$ has a finite first moment.

For any coupling $(X,Y)$ of $\mu,\nu\in\mathcal P_1(\R^d)$, take $Z_1$
independent of $(X,Y)$ and use this same observation in both updates.
The ordered pair
\[
 \bigl(\Phi_{Z_1}(X),\Phi_{Z_1}(Y)\bigr)
\]
is a coupling of $\mu\mathcal K$ and $\nu\mathcal K$.  Therefore,
conditioning first on $(X,Y)$ and using
\eqref{eq:mean-contractive-update},
\[
    W_1(\mu\mathcal K,\nu\mathcal K)
    \le\E\norm{\Phi_{Z_1}(X)-\Phi_{Z_1}(Y)}
    \le\rho_{\mathrm{mix}}\E\norm{X-Y}.
\]
Taking the infimum over all couplings $(X,Y)$ gives
\[
 W_1(\mu\mathcal K,\nu\mathcal K)\le\rho_{\mathrm{mix}} W_1(\mu,\nu).
\]
Thus the map $\mu\mapsto\mu\mathcal K$ is a $\rho_{\mathrm{mix}}$-contraction on the
complete metric space $(\mathcal P_1(\R^d),W_1)$.  The Banach fixed-point
theorem gives a unique $\pi\in\mathcal P_1(\R^d)$ satisfying
$\pi\mathcal K=\pi$.

Finally, the SGD recursion and the i.i.d. assumption imply
\[
 \mathcal L(\theta_t)=\delta_{\theta_1}\mathcal K^{t-1}.
\]
Applying the contraction $t-1$ times and using
$\pi\mathcal K^{t-1}=\pi$ gives
\[
 W_1(\mathcal L(\theta_t),\pi)
 =W_1(\delta_{\theta_1}\mathcal K^{t-1},
      \pi\mathcal K^{t-1})
 \le\rho_{\mathrm{mix}}^{t-1}W_1(\delta_{\theta_1},\pi),
\]
which is \eqref{eq:contractive-w1-rate}.

Finally, under \eqref{eq:sample-contractive-conditions},
\begin{align*}
\norm{\Phi_{Z_1}(x)-\Phi_{Z_1}(y)}^2
&=\norm{x-y}^2
 -2\eta\ip{g(x,Z_1)-g(y,Z_1)}{x-y}\\
&\qquad+\eta^2\norm{g(x,Z_1)-g(y,Z_1)}^2\\
&\le(1-2\eta m+\eta^2L^2)\norm{x-y}^2.
\end{align*}
The stated step-size range makes the square-root factor strictly smaller than
one, proving \eqref{eq:mean-contractive-update}.
\end{proof}

\section{Proofs for Section~\ref{sec:equilibria}}
\label{app:equilibria}
\begin{proof}[Proof of \cref{prop:joint-mismatch-envelopes}]
\leavevmode\phantomsection\label{app:proof-joint-mismatch-envelopes}%
Fix $\theta$ and suppose $\int\norm{g(\theta,z)}^p\,R(dz)\le L_{\mathrm{mom}}^p$
for each $R\in\{P,Q\}$. The total variation measure obeys $|P-Q|\le P+Q$ and
$|P-Q|(\mathsf Z)=2\TV(P,Q)$. H\"older's inequality gives
\begin{align*}
 \norm{\int g(\theta,z)(P-Q)(dz)}
 &\le\int\norm{g(\theta,z)}\,|P-Q|(dz)\\*
 &\le\left(\int\norm{g(\theta,z)}^p\,|P-Q|(dz)\right)^{1/p}
       |P-Q|(\mathsf Z)^{1-1/p}\\*
 &\le(2L_{\mathrm{mom}}^p)^{1/p}(2\TV(P,Q))^{1-1/p}
 =2L_{\mathrm{mom}}\TV(P,Q)^{1-1/p}.
\end{align*}

The simultaneous conditional bound in
\eqref{eq:mismatch-envelope-moment} can be evaluated at the
$\cF_{t-1}$-measurable checkpoint $\theta_t$. Thus
\[
 \int\norm{g(\theta_t,z)}^pQ_t(dz)
 =\E_{t-1}[\norm{g(\theta_t,Z_t)}^p]\le L_{\mathrm{mom}}^p.
\]
Since $\theta_t$ is also $\cF_{T-1}$-measurable, the tower property gives
\begin{align*}
 \int\norm{g(\theta_t,z)}^pQ_{t,T}(dz)
 &=\E_{t-1}[\norm{g(\theta_t,Z_T)}^p]\\
 &=\E_{t-1}\!\left[\E_{T-1}[\norm{g(\theta_t,Z_T)}^p]\right]
 \le L_{\mathrm{mom}}^p.
\end{align*}
Apply the pairwise inequality to $Q_{t,T},Q_t$ at $\theta_t$, history
by history, and use \eqref{eq:joint-same-information} and
$\norm{\E V}\le\E\norm V$. This proves
\eqref{eq:joint-kernel-envelopes}. Under the almost-sure gradient bound,
$\norm{g(\theta_t,z)}\le L_{\mathrm{mom}}$ holds almost everywhere under both predictive
laws, so direct integration against $|Q_{t,T}-Q_t|$ gives the linear TV
bound.
\end{proof}

\begin{proof}[Proof of \cref{prop:affine-mismatch}]
\leavevmode\phantomsection\label{app:proof-affine-mismatch}%
Square integrability of the coefficients and
checkpoint makes their products integrable. By predictability and the
tower property,
\[
 \E[(\bar g_T-\bar g_t)(\theta_t)]
 =\E[(A_{t,T}-A_t)\theta_t]+\E(c_T-c_t).
\]
The triangle inequality and Cauchy--Schwarz give
\[
 \norm{\E[(A_{t,T}-A_t)\theta_t]}
 \le\{\E\op{A_{t,T}-A_t}^2\}^{1/2}
      \{\E\norm{\theta_t}^2\}^{1/2},
\]
which proves the claim without an independence assumption.
\end{proof}

\begin{proof}[Proof of \cref{prop:joint-increments}]
\leavevmode\phantomsection\label{app:proof-joint-increments}%
Telescope at the same checkpoint and take expectations:
\[
 r_{t,T}=\norm{\sum_{u=t}^{T-1}\E[(\bar g_{u+1}-\bar g_u)(\theta_t)]}
 \le\sum_{u=t}^{T-1}\kappa_u.
\]
Summing over $t=s,\ldots,T$ counts $\kappa_u$ exactly $u-s+1$ times,
proving \eqref{eq:joint-incremental-envelope}. Empty sums give
$r_{T,T}=0$.

To see why fixed-parameter expectations are insufficient, let $S$ be a
uniform sign and use the convex loss $\ell(\theta;z)=z\theta^2/2$,
with $\eta=1$, $\theta_1=1$, $Z_1=Z_3=1+S$, and $Z_2=1$.
Then $\theta_2=-S$, $\bar g_2(\theta)=\theta$, and
$\bar g_3(\theta)=(1+S)\theta$. Thus
\[
 \E[(\bar g_3-\bar g_2)(\theta)]=0\quad\text{for every fixed }\theta,
 \qquad \E[(\bar g_3-\bar g_2)(\theta_2)]=-1.
\]
The checkpoint condition correctly retains this dependence.
\end{proof}

\begin{proof}[Proof of \cref{cor:restoration-population-geq}]
\leavevmode\phantomsection\label{app:proof-restoration-population-geq}%
Take the norm in \eqref{eq:joint-window-decomposition} and apply the
triangle inequality. This proves \eqref{eq:joint-envelope-bound}.
Moreover,
\[
 \norm{\E(\theta_s-\theta_{T+1})}
 \le\E\norm{\theta_s}+\E\norm{\theta_{T+1}}.
\]
Use \cref{thm:weak-l2-stability} or \cref{thm:strong-l2-stability}
to obtain \eqref{eq:joint-restoration-geq}.
\end{proof}

\begin{proof}[Proof of \cref{cor:bounded-incremental-drift}]
\leavevmode\phantomsection\label{app:proof-bounded-incremental-drift}%
Combine \cref{prop:joint-increments,cor:restoration-population-geq}
and use $W^{-1}\sum_{u=s}^{T-1}(u-s+1)=(W-1)/2$.
\end{proof}

\section{Proofs and supplementary details for Section~\ref{sec:examples}}
\label{app:examples-proofs}
\subsection{Small-ball and moment conditions}
\begin{proof}[Proof of \Cref{lem:small-ball}]
\leavevmode\phantomsection\label{app:proof-small-ball}%
Work with the conditional feature law given $\cF_{t-1}$. For every unit
vector $u$, set $z=u^\top X_t$. If $\operatorname{SB}(\kappa_0,\pi_0)$
holds, then
\[
 u^\top\Sigma_tu=\E_{t-1}[z^2]
 \ge \kappa_0^2\PP(\abs z\ge\kappa_0\mid\cF_{t-1})
 \ge\kappa_0^2\pi_0.
\]
Conversely, suppose $\Sigma_t\succeq\alpha I$ and set
$\kappa_0=\sqrt{\alpha/2}$. Split the second moment at $\kappa_0$ and
apply H\"older's inequality on $\{\abs z\ge\kappa_0\}$. Since
$\E_{t-1}[\abs z^p]\le L_X^p$,
\[
 \alpha\le\E_{t-1}[z^2]
 \le\kappa_0^2+
      L_X^2\PP(\abs z\ge\kappa_0\mid\cF_{t-1})^{1-2/p}.
\]
Here $L_X^2\ge\alpha>0$. Rearranging proves the small-ball condition
with $\pi_0=(\alpha/(2L_X^2))^{p/(p-2)}$, uniformly in $u$ and $t$.
\end{proof}

\begin{proof}[Proof of \Cref{rem:feature-designs}]
\leavevmode\phantomsection\label{app:design-certificates}%
Condition on $\cF_{t-1}$ and set $A_t=\Sigma_t^{1/2}$. The trace bound
gives $\norm{A_t z}\le\sqrt{S}\norm z$. In the Gaussian case,
$X_t$ has the conditional law of $A_t Z$ for $Z\sim N(0,I_d)$. Thus
\[
 \E_{t-1}\norm{X_t}^p\le S^{p/2}\E\norm Z^p
 = (2S)^{p/2}\frac{\Gamma((d+p)/2)}{\Gamma(d/2)}.
\]
For each unit $u$, the Gaussian projection $u^\top X_t$ has conditional
variance at least $\alpha$. Its probability of exceeding
$\sqrt{\alpha/2}$ in absolute value is at least $2\Phi(-1/\sqrt{2})>1/12$,
where $\Phi$ is the standard normal CDF.

In the Student-$t_\nu$ case the corresponding representation is
$\sqrt{(\nu-2)/U}\,A_t Z$, where $U\sim\chi_\nu^2$ is independent of $Z$.
The factor $\nu-2$ gives covariance $\Sigma_t$ because
$\E[U^{-1}]=1/(\nu-2)$. For $2<p<\nu$, the Gaussian bound and
the inverse moment of $U$ yield
\[
 \E_{t-1}\norm{X_t}^p\le
 [S(\nu-2)]^{p/2}
 \frac{\Gamma((\nu-p)/2)\Gamma((d+p)/2)}
      {\Gamma(\nu/2)\Gamma(d/2)}.
\]
Both bounds are uniform in $t$. The lower bound $\Sigma_t\succeq\alpha I$
and \Cref{lem:small-ball} now give the small-ball condition in each case.
\end{proof}

\subsection{Logistic loss}
\begin{proof}[Proof of \cref{prop:logistic-unbounded}]
\leavevmode\phantomsection\label{app:proof-logistic-unbounded}%
The gradient bound $\norm{g_t(\theta)}\le\norm{X_t}$ gives
\[
 \norm{\bar g_t(\theta)}\le L_X,
 \qquad
 \E_{t-1}[\norm{g_t(\theta)}^p]\le L_X^p.
\]
Fix a unit vector $u$ and put $a:=X_t^\top \theta_t^*$ and
$z:=u^\top X_t$.  The score equation gives
\[
 u^\top \bar g_t(\theta_t^*+ru)
 =\E_{t-1}[\{\sigmoid(a+rz)-\sigmoid(a)\}z].
\]
The integrand is nonnegative and nondecreasing in $r\ge0$, since its
derivative is $\sigmoid'(a+rz)z^2\ge0$.
With $K$ as in \eqref{eq:logistic-radial-constants}, define
\[
 A_{t,u}:=\{\abs{u^\top X_t}\ge\kappa_0,\ \norm{X_t}\le K\}.
\]
Small-ball and conditional Markov give
\[
 \PP(A_{t,u}\mid\cF_{t-1})
 \ge\pi_0-\frac{L_X^2}{K^2}=\frac{\pi_0}{2}.
\]
On $A_{t,u}$, for $0\le s\le r_0$,
$\abs{a+sz}\le K(B+r_0)$.  Since $\sigmoid'$ is positive,
even, and decreasing on $[0,\infty)$,
\[
 \{\sigmoid(a+r_0z)-\sigmoid(a)\}z
 =z^2\int_0^{r_0}\sigmoid'(a+sz)\,ds
 \ge r_0\kappa_0^2
       \sigmoid'\!\bigl(K(B+r_0)\bigr)
 \quad\text{on }A_{t,u}.
\]
The integrand is nonnegative off this event.  Taking expectations
and using monotonicity in $r$ therefore gives
$u^\top \bar g_t(\theta_t^*+ru)\ge b_0$ for every $r>r_0$.  Equivalently,
\[
 \ip{\bar g_t(\theta)}{\theta-\theta_t^*}
 \ge b_0\norm{\theta-\theta_t^*}
 \qquad\text{if }\norm{\theta-\theta_t^*}>r_0.
\]

If $\norm{\theta}>B+r_0$, the last inequality and
$\norm{\bar g_t(\theta)}\le L_X$ imply
\begin{align*}
 \ip{\bar g_t(\theta)}{\theta}
 &=\ip{\bar g_t(\theta)}{\theta-\theta_t^*}
   +\ip{\bar g_t(\theta)}{\theta_t^*}\\
 &\ge b_0\norm{\theta-\theta_t^*}-L_XB\\
 &\ge b_0\norm{\theta}-(b_0+L_X)B.
\end{align*}
For $\norm{\theta}>h_{\rm log}$, this is at least
$b_{\rm log}\norm{\theta}$.  Thus \textup{(R)} holds with
\eqref{eq:logistic-strong-parameters}.
Substitution into \eqref{eq:strong-radial-radius} gives
\eqref{eq:logistic-expectation-radius}; \cref{thm:strong-l2-stability}
gives \eqref{eq:logistic-strong-guarantee}.
\end{proof}

\begin{proof}[Construction and proof for \cref{rem:logistic-score-misspecification}]
\leavevmode\phantomsection\label{app:proof-logistic-score-misspecification}%
Under $\operatorname{PM}_p(L_X)$, define the conditional risk
\[
 \mathcal L_t(\theta):=\E_{t-1}[\ell(\theta;Z_t)].
\]
It is finite, convex, and differentiable. Indeed,
$0\le\ell(\theta;(X_t,Y_t))\le\log2+\norm{X_t}\norm\theta$ and
$\norm{g_t(\theta)}\le\norm{X_t}$ justify differentiation under the
conditional expectation.  Hence
\[
 \nabla\mathcal L_t(\theta_t^*)=\bar g_t(\theta_t^*)
 =\E_{t-1}[\{\sigmoid(X_t^\top \theta_t^*)-p_t(X_t)\}X_t].
\]
The score equation is therefore equivalent to $\theta_t^*$ minimizing
$\mathcal L_t$.  Conditional well-specification at $\theta_t^*$ makes
the probability residual zero almost surely, and hence implies the
score equation.

For strictness, take i.i.d. copies of $(X,Y)$ with their natural
filtration, where $X=(1,Z)^\top$, $Z$ is uniform on $\{-1,0,1\}$, and
\[
 Y\mid Z=z\sim\operatorname{Bernoulli}(p_z),
 \qquad
 p_{-1}=p_1=\frac58,
 \qquad p_0=\frac14.
\]
At $\theta_t^*=0$, $\sigmoid(X^\top \theta_t^*)=1/2$, and direct calculation gives
\[
 \E[(1/2-p_Z)X]
 =\frac13\left\{
 -\frac18\binom{1}{-1}
 +\frac14\binom{1}{0}
 -\frac18\binom{1}{1}\right\}=0.
\]
Moreover, $\norm X\le\sqrt2$ and
$\E[XX^\top]=\operatorname{diag}(1,2/3)\succ0$; thus the feature
conditions hold, and the minimizer bound holds with $B=0$.
If $\theta=(a,b)^\top$ fitted all three probabilities,
then $p_{-1}=p_1$ and strict monotonicity of $\sigmoid$ would give
$b=0$.  All three fitted probabilities would then coincide,
contradicting $p_0\ne p_1$.  Thus the model is misspecified for every
$\theta$, although \eqref{eq:logistic-score-condition} holds at $\theta_t^*=0$.
\end{proof}

\begin{proof}[Proof of \Cref{prop:log-j,rem:log-special}]
\leavevmode\phantomsection\label{app:proof-log-j}%
The checkpoint $\theta_t$ is $\cF_{t-1}$-measurable. For $u=t,T$,
conditioning on $\cF_{t-1}$ therefore gives
\[
 \E_{t-1}[g(\theta_t,Z_u)]
 =\int x\,\sigmoid(x^\top\theta_t)\,
       \mathcal L(X_u\mid\cF_{t-1})(dx)-\E_{t-1}[X_uY_u].
\]
Both terms are integrable because $Y_u\in\{0,1\}$,
$0<\sigmoid<1$, and $\E\norm{X_u}<\infty$.
Subtract the identity at $u=t$ from the one at $u=T$ and take expectations.
By \eqref{eq:joint-same-information}, the result is $d_{t,T}$ in
\eqref{eq:log-exact-mismatch}. Under a common deterministic conditional
feature law, for every Borel set $A$,
\[
 \nu_{t,T}(A)=\E_{t-1}[\nu_T(A)]=\nu_X(A)=\nu_t(A)
 \quad\text{almost surely}.
\]
Thus the two feature kernels agree and the integral in
\eqref{eq:log-exact-mismatch} vanishes.
\end{proof}

\begin{proof}[Proof of \Cref{cor:logistic-population-geq}]
\leavevmode\phantomsection\label{app:proof-log-final}%
The feature moment condition in \Cref{prop:logistic-unbounded} gives
$\E\norm{X_u}\le L_X$, so \eqref{eq:log-exact-mismatch} applies.
\Cref{cor:joint-window-decomposition} gives
\[
 J_T(w^{(W)})=\frac{\E[\theta_s-\theta_{T+1}]}{\eta W}
                    +\frac1W\sum_{t=s}^T d_{t,T}.
\]
By \eqref{eq:logistic-strong-guarantee},
$\norm{\E[\theta_s-\theta_{T+1}]}\le\E\norm{\theta_s}+\E\norm{\theta_{T+1}}
\le 2R_{\rm log}$. Taking the norm gives \eqref{eq:log-final-j}.
\end{proof}

\subsection{Quantile loss}
\begin{proof}[Proof of \cref{prop:quantile-unbounded}]
\leavevmode\phantomsection\label{app:proof-quantile-unbounded}%
The check loss is $B_\tau$-Lipschitz, so
\[
 \abs{\ell(w;(X_t,Y_t))-\ell(0;(X_t,Y_t))}
 \le B_\tau\norm{X_t}\norm w.
\]
Thus the centered conditional risk in
\eqref{eq:quantile-population-minimizer} is finite.
Also, $\norm{g_t(\theta)}\le B_\tau\norm{X_t}$ gives
\[
 \norm{\bar g_t(\theta)}\le B_\tau L_X,
 \qquad
 \E_{t-1}[\norm{g_t(\theta)}^p]
 \le(B_\tau L_X)^p.
\]

Fix $\theta$ and put $v=\theta-\theta_t^*$, $a=X_t^\top \theta_t^*$,
and $s=X_t^\top v$.  Conditional on $(\cF_{t-1},X_t)$,
\[
 \E[\ip{g_t(\theta)}v\mid\cF_{t-1},X_t]
 =s\{F_t(a+s\mid X_t)-\tau\}.
\]
If $s>\bar c$, the upper margin in \eqref{eq:quantile-cdf-margin}
makes this at least $\underline\delta s$.
If $s<-\bar c$, the lower margin makes it at least
$\underline\delta\abs s$.
For $\abs s\le\bar c$, it is at least $-B_\tau\abs s$.
Consequently, in all cases,
\[
 s\{F_t(a+s\mid X_t)-\tau\}
 \ge\underline\delta\abs s-(\underline\delta+B_\tau)\bar c.
\]
Small-ball implies
$\E_{t-1}[\abs{X_t^\top v}]
 \ge\pi_0\kappa_0\norm v$.
Taking conditional expectations therefore gives
\[
 \ip{\bar g_t(\theta)}{\theta-\theta_t^*}
 \ge b_0\norm{\theta-\theta_t^*}
       -(\underline\delta+B_\tau)\bar c.
\]
Using the minimizer bound and $\norm{\bar g_t(\theta)}\le B_\tau L_X$,
\begin{align*}
 \ip{\bar g_t(\theta)}{\theta}
 &=\ip{\bar g_t(\theta)}{\theta-\theta_t^*}
   +\ip{\bar g_t(\theta)}{\theta_t^*}\\
 &\ge b_0\norm{\theta}
       -(b_0+B_\tau L_X)B-(\underline\delta+B_\tau)\bar c.
\end{align*}
For $\norm{\theta}>h_{\rm q}$, the right-hand side is at least
$b_{\rm q}\norm{\theta}$.  This proves \textup{(R)} with
\eqref{eq:quantile-strong-parameters}.
Substitution into \eqref{eq:strong-radial-radius} gives
\eqref{eq:quantile-expectation-radius}; \cref{thm:strong-l2-stability}
gives \eqref{eq:quantile-strong-guarantee}.
\end{proof}

\begin{proof}[Counterexample for \Cref{rem:quantile-cdf-margin}]
\leavevmode\phantomsection\label{app:proof-quantile-bounded-minimizers}%
Let $\tau=1/2$, $X_t=1$, and $\varepsilon_t=2^{-t}$.
Take mutually independent variables $I_t\sim
\operatorname{Bernoulli}(\varepsilon_t)$ and Rademacher signs $S_t$,
and set
\[
 Y_t=(1-I_t)tS_t.
\]
Use the natural filtration of the observations.  Since
\[
 \PP(Y_t<0)=\frac{1-\varepsilon_t}{2}
 <\frac12<
 \PP(Y_t\le0)=\frac{1+\varepsilon_t}{2},
\]
the unique median, and hence the unique conditional population
minimizer, is $\theta_t^*=0$ for every $t$.
Thus \eqref{eq:quantile-minimizer-bound} holds with $B=0$.
The features satisfy $\operatorname{SB}(1,1)$ and
$\operatorname{PM}_p(1)$ for every $p>2$; for example,
$c_t=1$ and $\delta_t=1/4$ satisfy
\eqref{eq:quantile-margin-parameters}.
However, no choice satisfying \eqref{eq:quantile-margin-parameters}
can give the CDF margin uniformly in $t$: once $t>\bar c$,
\[
 F_t(-c_t\mid1)=\frac12-\frac{\varepsilon_t}{2},
 \qquad
 F_t(c_t\mid1)=\frac12+\frac{\varepsilon_t}{2},
\]
and $\varepsilon_t/2<\underline\delta$ eventually.

Now take $\theta_1=0$ and $\eta=1$.  Every update has magnitude $1/2$,
so $\abs{\theta_t}\le(t-1)/2<t$.
On $\{I_t=0\}$, the sign of $Y_t-\theta_t$ is $S_t$, and hence
$\theta_{t+1}-\theta_t=S_t/2$.
On $\{I_t=1\}$, the difference between the actual increment and
$S_t/2$ has magnitude at most one.  Defining
\[
 W_n:=\sum_{t=1}^nS_t,
\]
we obtain
\[
 \E\abs{\theta_{n+1}-W_n/2}
 \le\sum_{t=1}^n\PP(I_t=1)\le1.
\]
Moreover, $\E W_n^2=n$ and $\E W_n^4=3n^2-2n\le3n^2$.
H\"older's inequality yields
\[
 \E W_n^2
 \le(\E\abs{W_n})^{2/3}(\E W_n^4)^{1/3},
 \qquad
 \E\abs{W_n}\ge\sqrt{n/3}.
\]
Therefore
\[
 \E\abs{\theta_{n+1}}
 \ge\frac12\E\abs{W_n}-1
 \ge\frac12\sqrt{n/3}-1\longrightarrow\infty.
\]
\end{proof}

\begin{proof}[Proof of \Cref{prop:q-j,rem:q-special}]
\leavevmode\phantomsection\label{app:proof-q-j}%
In the selected score \eqref{eq:quantile-gradient}, condition first on
$\cF_{t-1}$ and the feature. For the deployment observation, $\theta_t$
is known given $\cF_{t-1}$, so the conditional probability of the event
$Y_T\le X_T^\top\theta_t$ at $X_T=x$ is $F_{t,T}(x^\top\theta_t\mid x)$.
Integrating against $\nu_{t,T}$ gives the first integral in
\eqref{eq:q-exact-mismatch}. For the historical observation the same
calculation uses $F_t$ and $\nu_t$, giving the second integral.
Each integrand has norm at most $B_\tau\norm x$. Taking the expectation
of their difference gives $d_{t,T}$ by \eqref{eq:joint-same-information}.
With a common conditional feature law, the tower property gives
$\nu_{t,T}=\nu_t=\nu_X$, so the two terms containing $\tau$ cancel.
The inclusive CDF accounts for ties in the selected score.
\end{proof}

\begin{proof}[Proof of \Cref{cor:quantile-population-geq}]
\leavevmode\phantomsection\label{app:proof-q-final}%
\Cref{prop:quantile-unbounded} gives $\E\norm{X_u}\le L_X$ and
$\E\norm{\theta_u}\le R_{\rm q}$. Use the first bound in
\Cref{prop:q-j} and the second to obtain
$\norm{\E[\theta_s-\theta_{T+1}]}\le 2R_{\rm q}$.
Substitution in the exact suffix identity \eqref{eq:joint-window-decomposition}
and the triangle inequality give \eqref{eq:q-final-j}.
\end{proof}

\subsection{Squared loss}

\begin{proof}[Proof of \Cref{prop:squared-unbounded}]
\leavevmode\phantomsection\label{app:proof-squared-unbounded}%
All moment comparisons below are conditional on $\cF_{t-1}$. The three
bounds in \eqref{eq:squared-scalar-fourth-moments} give
$\E_{t-1}Y_t^2=\E_{t-1}[m_t(X_t)^2+\sigma_t(X_t)^2]
\le K_m^2+K_\sigma^2$. Thus the conditional squared risk is finite.
The normal equations give $\Sigma_t\theta_t^*=\E_{t-1}[X_tY_t]$ as in
\eqref{eq:squared-projection}.
In particular, writing $v_t=(\theta_t^*)^\top\Sigma_t\theta_t^*$ gives
\[
 v_t=\E_{t-1}[(X_t^\top\theta_t^*)m_t(X_t)]
 \le \sqrt{v_t}\,(\E_{t-1}[m_t(X_t)^2])^{1/2}\le K_m\sqrt{v_t}.
\]
Since $\alpha\norm{\theta_t^*}^2\le v_t\le K_m^2$, the stated predictor
bound follows.

Write $M_t=\E_{t-1}[\norm{X_t}^2X_tX_t^\top]$. For each unit vector $u$,
$u^\top M_tu\le\E_{t-1}\norm{X_t}^4\le K_X^4$.
Hence $M_t\preceq K_X^4 I\preceq\beta\Sigma_t$ with
$\beta=K_X^4/\alpha$. Conditioning first on $(\cF_{t-1},X_t)$ and
applying conditional Cauchy--Schwarz to each term gives
\[
 \E_{t-1}[\norm{X_tY_t}^2]
 =\E_{t-1}[\norm{X_t}^2\{m_t(X_t)^2+\sigma_t(X_t)^2\}]
 \le K_X^2(K_m^2+K_\sigma^2)=C^2 .
\]

The rest of the proof uses only $\Sigma_t\succeq\alpha I$,
$M_t\preceq\beta\Sigma_t$, and $\E_{t-1}\norm{X_tY_t}^2\le C^2$.
Conditional Jensen gives
$\norm{\Sigma_tu}^2\le\E_{t-1}\norm{X_t(X_t^\top u)}^2=u^\top M_tu$.
Thus $\Sigma_t^2\preceq M_t\preceq\beta\Sigma_t$, which implies
$\Sigma_t\preceq\beta I$ and $\alpha\le\beta$.
Fix $\theta$, put $r=\norm\theta$ and $S=\theta^\top\Sigma_t\theta$, and use
$\norm{\E_{t-1}[X_tY_t]}\le C$. The mean field and conditional Minkowski
give
\[
 \ip{\bar g_t(\theta)}{\theta}\ge S-Cr,\qquad
 (\E_{t-1}\norm{g_t(\theta)}^2)^{1/2}
 \le\sqrt{\theta^\top M_t\theta}+C\le\sqrt{\beta S}+C .
\]
Fix $0<\eta<2/\beta$ and $\eta/2<\gamma<1/\beta$. Using
$\alpha r^2\le S\le\beta r^2$ yields
\begin{align*}
 \ip{\bar g_t(\theta)}{\theta}-\gamma\E_{t-1}\norm{g_t(\theta)}^2
 &\ge (1-\gamma\beta)S-Cr-2\gamma C\sqrt{\beta S}-\gamma C^2\\
 &\ge (1-\gamma\beta)\alpha r^2-(1+2\gamma\beta)Cr-\gamma C^2 .
\end{align*}
The leading coefficient is positive. Choose a deterministic $h\ge2C/\alpha$
large enough that the last quadratic is nonnegative for every $r>h$.
For such $r$, the radial lower bound also gives
$\ip{\bar g_t(\theta)}{\theta}\ge\alpha r^2-Cr\ge(\alpha/2)r^2$.
For $r\le h$, the gradient second moment is at most $(\beta h+C)^2$.
These are the requirements of \textup{(Q)}.

For the iterate bound, set $H_t=I-\eta X_tX_t^\top$. Then
\[
 \E_{t-1}[H_t^\top H_t]
 =I-2\eta\Sigma_t+\eta^2M_t
 \preceq I-\eta(2-\eta\beta)\Sigma_t\preceq(1-\rho_{\rm sq})I.
\]
Here $0<\rho_{\rm sq}\le\alpha/\beta\le1$ because
$\eta(2-\eta\beta)\le1/\beta$. The update is
$\theta_{t+1}=H_t\theta_t+\eta X_tY_t$.
For $s_t=(\E\norm{\theta_t}^2)^{1/2}$, predictability of $\theta_t$,
the conditional bounds, and Minkowski give
$s_{t+1}\le\sqrt{1-\rho_{\rm sq}}\,s_t+\eta C$. As
$s_1=\norm{\theta_1}$, induction gives $s_t\le R_{\rm sq}$ and
\eqref{eq:squared-strong-bound} follows.

Finally, fix a unit vector $u$. Since $\norm{\Sigma_tu}\ge\alpha$ and
$\norm{\E_{t-1}[X_tY_t]}\le C$, conditional Jensen gives
$\E_{t-1}\norm{g_t(ru)}^2\ge\norm{r\Sigma_tu-\E_{t-1}[X_tY_t]}^2
\ge(\alpha r-C)^2$ for $r\ge C/\alpha$.
\end{proof}

\begin{proof}[Proof of \Cref{rem:squared-general-conditions}]
\leavevmode\phantomsection\label{app:proof-squared-general-conditions}%
It remains to bound $\E_{t-1}\norm{X_tY_t}^2$. Write
$\epsilon_t=Y_t-X_t^\top\theta_t^*=\mathfrak r_t(X_t)+\xi_t$,
where $\xi_t=Y_t-m_t(X_t)$.
Conditional on $(\cF_{t-1},X_t)$, $\xi_t$ has mean zero and variance
$\sigma_t(X_t)^2$. Consequently,
\[
 \E_{t-1}[\norm{X_t}^2\epsilon_t^2]
 =\E_{t-1}[\norm{X_t}^2\{\mathfrak r_t(X_t)^2+\sigma_t(X_t)^2\}]
 \le A^2+N^2 .
\]
As in the preceding proof, $\Sigma_t^2\preceq M_t\preceq\beta\Sigma_t$
gives $M_t\preceq\beta^2 I$. By conditional Minkowski and
$Y_t=X_t^\top\theta_t^*+\epsilon_t$,
\[
 (\E_{t-1}\norm{X_tY_t}^2)^{1/2}
 \le \sqrt{(\theta_t^*)^\top M_t\theta_t^*}+\sqrt{A^2+N^2}
 \le\beta B+\sqrt{A^2+N^2}.
\]
Applying the restorative and iterate bounds from the preceding proof with
these constants proves the remark.

For comparison, the scalar fourth-moment assumptions imply the hypotheses
of the remark. Take $B=K_m/\sqrt{\alpha}$ and $\beta=K_X^4/\alpha$ as in
the proposition. Conditional Cauchy--Schwarz gives $N=K_XK_\sigma$.
For the approximation error, conditional Minkowski gives
\[
 (\E_{t-1}[\norm{X_t}^2\mathfrak r_t(X_t)^2])^{1/2}
 \le (\E_{t-1}[\norm{X_t}^2m_t(X_t)^2])^{1/2}
      + B(\E_{t-1}\norm{X_t}^4)^{1/2}
 \le K_XK_m+BK_X^2 ,
\]
which is a valid choice of $A$.
\end{proof}

\begin{proof}[Proof of \Cref{prop:sq-j,rem:sq-special}]
\leavevmode\phantomsection\label{app:proof-sq-j}%
For $u=t,T$, predictability of $\theta_t$ gives
\[
 \E_{t-1}[g(\theta_t,Z_u)]
 =\E_{t-1}[X_uX_u^\top]\theta_t-\E_{t-1}[X_uY_u].
\]
The assumed moments ensure integrability of both terms. Subtract at the
two times and take expectations to obtain \eqref{eq:sq-exact-mismatch}
by \eqref{eq:joint-same-information}.
If $\Sigma_u=\Sigma$ for a common deterministic matrix, then
$\Sigma_{t,T}=\E_{t-1}[\Sigma_T]=\Sigma_t$. A common deterministic
feature law $\nu_X$ gives this condition with $\Sigma=\int xx^\top\nu_X(dx)$.
\end{proof}

\begin{proof}[Proof of \Cref{cor:squared-population-geq}]
\leavevmode\phantomsection\label{app:proof-sq-final}%
The bounds established for \Cref{prop:squared-unbounded,rem:squared-general-conditions} give
$\Sigma_u\preceq\beta I$ and $\E_{u-1}\norm{X_uY_u}^2\le C^2$.
For $u=t,T$, $\theta_t$ is $\cF_{u-1}$-measurable, so
\[
 \E[\norm{X_u}^2(1+\norm{\theta_t})]
 =\E[(1+\norm{\theta_t})\operatorname{tr}(\Sigma_u)]
 \le d\beta(1+R_{\rm sq}).
\]
Thus \Cref{prop:sq-j} applies. By \eqref{eq:squared-strong-bound},
$\norm{\E[\theta_s-\theta_{T+1}]}\le 2R_{\rm sq}$.
Substitution in \eqref{eq:joint-window-decomposition} and the triangle
inequality give \eqref{eq:sq-final-j}.
\end{proof}

\section{Proofs and supplementary details for Section~\ref{sec:derandomization}}
\label{app:derandomization}
\subsection{Preservation of residual moments}
\begin{proof}[Proof of \cref{prop:derand-preservation}]
\leavevmode\phantomsection\label{app:proof-derand-preservation}%
Fix the history. Since $\sum_t w_t=1$,
\[
 g(\bar\mu_T^w;x,y)
 =x\left\{\sum_t w_t\mu_{\theta_t}(x)-y\right\}
 =\sum_t w_t x\{\mu_{\theta_t}(x)-y\}
 =\sum_t w_tg(\theta_t;x,y).
\]
Evaluating at $(X_T,Y_T)$ and taking expectation gives
\[
 \E[g(\bar\mu_T^w;X_T,Y_T)]
 =\sum_t w_t\E[g(\theta_t;X_T,Y_T)]
 =J_T(w).
\]
Each $\theta_t$, $t\le T$, is $\cF_{T-1}$-measurable, so conditioning
instead on $\cF_{T-1}$ gives
\[
 \E_{T-1}[g(\bar\mu_T^w;X_T,Y_T)]
 =\sum_t w_t\bar g_T(\theta_t).
\]
These arguments use only integrability and the pointwise identity;
the observation law need not be a member of the GLM family.
\end{proof}

\paragraph{Checkpoint variation.}
There is also an exact second-moment identity at each fixed history
and pair $(x,y)$:
\begin{equation}
 \sum_t w_t\norm{g(\theta_t;x,y)}^2
 -\norm{g(\bar\mu_T^w;x,y)}^2
 =\norm{x}^2\sum_t w_t
       \{\mu_{\theta_t}(x)-\bar\mu_T^w(x)\}^2.
 \label{eq:derand-score-variation}
\end{equation}
Indeed, expand each residual as
$\mu_{\theta_t}(x)-y=(\mu_{\theta_t}(x)-\bar\mu_T^w(x))
+(\bar\mu_T^w(x)-y)$; the weighted cross term vanishes.
This reduction concerns the checkpoint draw at fixed data, not
variation across training histories, and requires no mean-loss
convexity.

\subsection{Mean-space convexity and loss improvement}
\begin{proof}[Proof of \cref{prop:derand-loss}]
\leavevmode\phantomsection\label{app:proof-derand-loss}%
Convexity of $L(\cdot;y)$ and Jensen's inequality give
\[
 L\!\left(\sum_t w_t\mu_{\theta_t}(x);y\right)
 \le\sum_t w_t L(\mu_{\theta_t}(x);y)
 =\sum_t w_t\ell(\theta_t;x,y).
\]
Independence of $K_T^w$ from $\cF_T$ identifies the right side as
the expected loss over the checkpoint draw at fixed history and
$(x,y)$. Consequently, when the losses are integrable,
\[
 \E_{T-1}[L(\bar\mu_T^w(X_T);Y_T)]
 \le\E_{T-1}[\ell(\widehat\theta_T^w;X_T,Y_T)].
\]
Taking full expectation gives the unconditional comparison.

To prove the sufficient condition, put
$s=(b')^{-1}(\mu)$ and $V(\mu)=b''(s)>0$. Since
$ds/d\mu=1/V(\mu)$, differentiation gives
\begin{equation}
 \partial_\mu L(\mu;y)=\frac{\mu-y}{V(\mu)},
 \qquad
 \partial_\mu^2 L(\mu;y)
 =\frac{V(\mu)- (\mu-y)V'(\mu)}{V(\mu)^2}.
 \label{eq:derand-curvature}
\end{equation}
In particular, for $b\in C^3(I)$ the exact necessary and sufficient
condition for convexity for every allowed response is
\begin{equation}
 V(\mu)+(y-\mu)V'(\mu)\ge0,
 \qquad \mu\in\mathcal M,\quad y\in\mathcal Y.
 \label{eq:derand-exact-convexity}
\end{equation}
For $b\in C^4(I)$, another differentiation yields
\[
 V'(\mu)=\frac{b'''(s)}{b''(s)},\qquad
 V''(\mu)
 =\frac{b''''(s)b''(s)-b'''(s)^2}{b''(s)^3}
 =\frac{(\log b'')''(s)}{b''(s)}.
\]
Thus log-concavity of $b''$ makes $V$ concave on $\mathcal M$.
For any $v\in\mathcal M$, the tangent inequality gives
\[
 V(\mu)+(v-\mu)V'(\mu)\ge V(v)>0.
\]
If $y\in\mathcal Y\subseteq\overline{\mathcal M}$, choose
$v_n\in\mathcal M$ with $v_n\to y$. Passing to the limit on the
left establishes \eqref{eq:derand-exact-convexity}, proving the result.
The exact criterion is \eqref{eq:derand-exact-convexity}; log-concavity
is used only as a sufficient condition.
\end{proof}

\subsection{The four likelihood families}
\begin{proof}[Proof of \cref{prop:derand-families}]
\leavevmode\phantomsection\label{app:proof-derand-families}%
We omit fixed positive dispersion factors and terms depending only
on $y$, as in \eqref{eq:derand-glm}.

\emph{Gaussian.} Take $b(s)=s^2/2$ on $I=\R$. Then
$b'(s)=s$, $b''(s)=1$, and $\log b''(s)=0$ is concave.
The mean domain and response range are both $\R$.
Moreover,
\[
 \bar\mu_T^w(x)=\sum_t w_t x^\top\theta_t
 =x^\top\sum_t w_t\theta_t,
\]
so the rule is parameter averaging. The mean-space loss is
$\tfrac12(\mu-y)^2$ up to a response-only term.

\emph{Bernoulli.} Take $b(s)=\log(1+e^s)$ on $I=\R$.
Writing $p=\sigmoid(s)$, we have $b'(s)=p$,
$b''(s)=p(1-p)$, and
\[
 \log b''(s)=s-2\log(1+e^s),\qquad
 (\log b'')''(s)=-2p(1-p)<0.
\]
Here $\mathcal M=(0,1)$ and $\mathcal Y=\{0,1\}$ is contained
in its closure. The mean-space loss is
$-y\log\mu-(1-y)\log(1-\mu)$.

\emph{Poisson.} Take $b(s)=e^s$ on $I=\R$. Then
$b'(s)=b''(s)=e^s$, so $\log b''(s)=s$ is affine.
Here $\mathcal M=(0,\infty)$ and
$\mathcal Y=\{0,1,2,\ldots\}\subseteq\overline{\mathcal M}$.
The mean-space loss is $\mu-y\log\mu$.

\emph{Gamma with fixed shape.} After dividing by the fixed shape
factor, take $b(s)=-\log(-s)$ on $I=(-\infty,0)$.
Then $b'(s)=-1/s$, $b''(s)=1/s^2$, and
\[
 (\log b'')''(s)=\frac{2}{s^2}>0.
\]
Both the mean domain and response range are $(0,\infty)$, but
log-concavity fails. More directly,
\[
 L(\mu;y)=\log\mu+\frac y\mu,\qquad
 \partial_\mu^2 L(\mu;y)=\frac{2y-\mu}{\mu^3},
\]
which is negative when $\mu>2y$. For any fixed $y>0$, choose
distinct means $\mu_1,\mu_2>2y$. Strict concavity on their connecting
interval gives
\[
 L\!\left(\frac{\mu_1+\mu_2}{2};y\right)
 >\frac{L(\mu_1;y)+L(\mu_2;y)}2,
\]
so the loss comparison can fail even with two admissible checkpoint
predictions. The residual identity still follows from
\cref{prop:derand-preservation}.
\end{proof}

\section{Proofs and supplementary details for Section~\ref{sec:batch}}
\label{app:batch}

\subsection{Exact decomposition and the empirical residual}
\label{app:batch-decomposition}

\begin{proof}[Proof of \cref{thm:batch-decomposition}]
Since $\widehat b_T$ is $\cF_{T-1}$-measurable, the defining conditional
kernel gives
\[
 \E[g(\widehat b_T,Z_T)\mid\cF_{T-1}]
 =\int g(\widehat b_T,z)Q_T(dz)=\bar g_T(\widehat b_T).
\]
Add and subtract $n^{-1}\sum_{t=s}^{T-1}g_t(\widehat b_T)$ and
$n^{-1}\sum_{t=s}^{T-1}\bar g_t(\widehat b_T)$ on the right, then take
expectations to obtain \eqref{eq:batch-decomposition}. At a finite
unconstrained minimizer of a differentiable empirical loss, the
first-order condition is $n^{-1}\sum_{t=s}^{T-1}g_t(\widehat b_T)=0$.
\end{proof}

For \cref{rem:batch-residual}, a differentiable convex empirical loss
minimized over a closed convex set $\Theta$ satisfies
\[
 0\in\frac1n\sum_{t=s}^{T-1}g_t(\widehat b_T)+N_\Theta(\widehat b_T),
\]
where $N_\Theta$ is the normal cone. Thus a constrained fit need not
have zero empirical gradient. With a differentiable empirical loss
and differentiable penalty $r$, an unconstrained regularized fit instead satisfies
\[
 \frac1n\sum_{t=s}^{T-1}g_t(\widehat b_T)=-\nabla r(\widehat b_T).
\]
For a finite convex nonsmooth loss, the subgradient sum rule ensures
that zero belongs to the sum of the subdifferentials at an unconstrained
minimizer; it does not prescribe a particular selection from each one.

For a concrete existence example, take intercept-only logistic loss
with i.i.d.\ $Y_t\sim\operatorname{Bernoulli}(p_0)$,
$0<p_0<1$. The population minimizer is the finite number
$\log\{p_0/(1-p_0)\}$. On the event that all $n$ training labels are
one, of probability $p_0^n>0$, the empirical loss decreases to its
infimum as $\theta\to+\infty$ and has no finite minimizer.

\subsection{Directional complexity and empirical optimality}
\label{app:batch-uniform}

\begin{proof}[Proof of \cref{prop:batch-uniform}]
Fix a deterministic unit vector $u$. Since $\widehat b_T\in\Theta$,
\[
 \E[u^\top H_n(\widehat b_T)]
 \le \E\sup_{\theta\in\Theta}u^\top H_n(\theta).
\]
Maximizing over $u$ gives \eqref{eq:batch-directional-bound}.

For \eqref{eq:batch-convex-bound}, work on a history where the assumptions
hold. Write $b=\widehat b_T$ and let $L_n$ denote the empirical loss.
Each $g_t(\theta)$ is the prescribed choice from
$\partial_\theta\ell(\theta;Z_t)$, so averaging the subgradient inequalities
gives $\widehat g_I(\theta):=n^{-1}\sum_{t\in I}g_t(\theta)\in\partial L_n(\theta)$.
Since $b$ is interior to $\Theta$, $b-hu\in\Theta$ for all sufficiently
small $h>0$. Apply the subgradient inequality at $b-hu$ with comparison
point $b$. The displacement is $hu$, and $b$ minimizes $L_n$, so
\[
 h\,u^\top\widehat g_I(b-hu)\le L_n(b)-L_n(b-hu)\le0.
\]
Thus $u^\top\widehat g_I(b-hu)\le0$. Using $\bar g_I=H_n+\widehat g_I$
and then $b-hu\in\Theta$, we obtain
\[
 u^\top\bar g_I(b-hu)
 =u^\top H_n(b-hu)+u^\top\widehat g_I(b-hu)
 \le u^\top H_n(b-hu)
 \le\sup_{\theta\in\Theta}u^\top H_n(\theta).
\]
The right-hand side is independent of $h$. Let $h\downarrow0$ on the left
using continuity of $\bar g_I$ at $b$, then take expectations and the
supremum over unit vectors $u$ to obtain \eqref{eq:batch-convex-bound}.
\end{proof}

\paragraph{Symmetrization and entropy for \cref{rem:batch-rademacher}.}
Write $f_\theta(z)=u^\top g(\theta,z)$. For independent observations, let
$Z'_t$ be independent copies, each with its own time-$t$ law.
Conditional Jensen and invariance under swapping the members of each pair give
\[
 \E\sup_\theta u^\top H_n(\theta)
 \le \E\sup_\theta\frac1n\sum_{t\in I}
       \varepsilon_t\{f_\theta(Z'_t)-f_\theta(Z_t)\}
 \le 2\E\widehat{\mathfrak R}_I(\mathcal G_u).
\]
Here and below the supremum is over $\Theta$. The last inequality uses
subadditivity of the supremum and symmetry of the signs, giving
\eqref{eq:batch-rademacher} even when the time-specific laws differ.

Conditionally on the data, Rademacher increments have sub-Gaussian
scale $d_I(f,h)/\sqrt n$, by the moment generating function of a
Rademacher sign. Applying Dudley's entropy bound after subtracting any
one class member (whose signed sum has mean zero) yields
\[
 \widehat{\mathfrak R}_I(\mathcal G_u)
 \le \frac{C}{\sqrt n}\int_0^{\operatorname{diam}(\mathcal G_u,d_I)}
  \sqrt{\log N(\delta,\mathcal G_u,d_I)}\,d\delta .
\]
Here $N(\delta,\mathcal G_u,d_I)$ is the minimum number of radius-$\delta$
balls needed to cover the class in the empirical distance. See
\citet[Section~2.2]{vdvwellner1996}.

\begin{proof}[Proof of \cref{cor:batch-lipschitz}]
\leavevmode\phantomsection\label{app:proof-batch-lipschitz}%
Fix a unit vector $u$ and put $V_\theta=u^\top H_n(\theta)$.
For fixed $\theta,\theta'$, Cauchy--Schwarz
and the Lipschitz bound give
$|u^\top\{g_t(\theta)-g_t(\theta')\}|\le L_{\rm Lip}\norm{\theta-\theta'}$.
Given $\cF_{t-1}$, subtracting this scalar from its conditional mean
gives a mean-zero variable in an interval of the same width,
$2L_{\rm Lip}\norm{\theta-\theta'}$. Conditional Hoeffding's lemma therefore gives
\[
 \E_{t-1}\exp\!\left\{\frac{\lambda}{n}\,u^\top
 \big[(\bar g_t(\theta)-\bar g_t(\theta'))-(g_t(\theta)-g_t(\theta'))\big]\right\}
 \le \exp\!\left\{\frac{\lambda^2L_{\rm Lip}^2\norm{\theta-\theta'}^2}{2n^2}\right\}.
\]
The exponents on the left sum to $\lambda(V_\theta-V_{\theta'})$.
Conditioning first on $\cF_{T-2}$ leaves all earlier terms fixed, so the
bound applies to the last exponential factor. Repeating backwards
through time $s$ gives one factor for each of the $n$ observations, hence
\[
 \E e^{\lambda(V_\theta-V_{\theta'})}
 \le\left[\exp\!\left\{\frac{\lambda^2L_{\rm Lip}^2\norm{\theta-\theta'}^2}{2n^2}\right\}\right]^n
 =\exp\!\left\{\frac{\lambda^2L_{\rm Lip}^2\norm{\theta-\theta'}^2}{2n}\right\}.
\]
For the first bound, the last display gives sub-Gaussian increments with
distance $(L_{\rm Lip}/\sqrt n)\norm{\theta-\theta'}$. Fix any $\theta'\in\Theta$.
Each summand of $V_{\theta'}$ has mean zero by iterated expectation, so
$\E\sup_\theta V_\theta=\E\sup_\theta(V_\theta-V_{\theta'})$.
Dudley's entropy bound for these increments, written in Euclidean
covering radii $a$, gives
\[
 \E\sup_\theta V_\theta
 \le \frac{CL_{\rm Lip}}{\sqrt n}\int_0^{2R}
       \sqrt{\log N(a,\Theta,\norm{\cdot})}\,da .
\]
The factor $L_{\rm Lip}/\sqrt n$ converts Euclidean radii into the increment
distance, and $2R$ bounds the Euclidean diameter of $\Theta$.
A maximal $a$-separated subset is an $a$-net. The radius-$a/2$ balls
about its points have disjoint interiors and lie in a ball of radius
$R+a/2$, so comparing volumes gives $N(a,\Theta,\norm{\cdot})\le(1+2R/a)^d$.
Substituting this in the integral and setting $a=2Rx$ yields
\[
 \int_0^{2R}\sqrt{d\log(1+2R/a)}\,da
 = 2R\sqrt d\int_0^1\sqrt{\log(1+1/x)}\,dx
 \le C R\sqrt d ,
\]
since $\log(1+1/x)\le\log(2/x)$ for $0<x\le1$. This proves the first
bound uniformly in $u$.

For the second bound, fix a Euclidean $a$-net with points $\theta_j$
as above. For each $\theta_j$, $u^\top g_t(\theta_j)\in[-G,G]$, so
the same conditional Hoeffding argument gives
$\E e^{\lambda V_{\theta_j}}\le e^{\lambda^2G^2/(2n)}$.
For $\lambda>0$, Jensen's inequality followed by
$\max_j e^{\lambda V_{\theta_j}}\le\sum_j e^{\lambda V_{\theta_j}}$ gives
\[
 \E\max_j V_{\theta_j}
 \le \frac1\lambda\log\E e^{\lambda\max_j V_{\theta_j}}
 \le \frac1\lambda\log\sum_j\E e^{\lambda V_{\theta_j}}
 \le \frac{d\log(1+2R/a)}{\lambda}+\frac{\lambda G^2}{2n}.
\]
Taking the infimum over $\lambda>0$ gives
$\E\max_j V_{\theta_j}\le G\sqrt{2d\log(1+2R/a)/n}$.
To pass from the net to $\Theta$, choose for each $\theta$ a net point
$\theta_j$ with $\norm{\theta-\theta_j}\le a$.
Conditional expectation preserves the Lipschitz bound on $g_t$, so
\[
 |V_\theta-V_{\theta_j}|
 \le \frac1n\sum_{t\in I}
 \bigl(\norm{\bar g_t(\theta)-\bar g_t(\theta_j)}
       +\norm{g_t(\theta)-g_t(\theta_j)}\bigr)
 \le 2L_{\rm Lip}\norm{\theta-\theta_j}\le 2L_{\rm Lip}a .
\]
Thus $\sup_{\theta\in\Theta} V_\theta\le\max_j V_{\theta_j}+2L_{\rm Lip}a$
on every history where the Lipschitz bounds hold. Taking expectations,
setting $a=R/n$, and taking the supremum over unit vectors $u$ gives
the second bound.
\end{proof}

\subsection{Quantile regression}
\label{app:batch-quantile-regression}

\begin{proof}[Proof of \Cref{prop:batch-quantile-regression}\textup{(i)}]
Under independence, $\bar g_t(\theta)=\E[g_t(\theta)]$ is a deterministic field.
Conditioning on $X_t$ gives
$\bar g_t(\theta)=\E[X_t\{F_t(X_t^\top\theta\mid X_t)-\tau\}]$.
For each $t\in I$, the conditional CDF is almost surely continuous by
atomlessness, and $\E\norm{X_t}<\infty$. Dominated convergence therefore
gives continuity of $\bar g_t$ and hence of $\bar g_I$. The empirical pinball loss
is finite and convex, with the inclusive subgradient in
\eqref{eq:quantile-gradient}. Thus \eqref{eq:batch-convex-bound} applies
with $\Theta=\R^d$. Combining it with symmetrization in
\eqref{eq:batch-rademacher} gives
\[
 \norm{\E \bar g_I(\widehat b_T)}
 \le \mathcal C_n(\R^d)
 \le 2\sup_{\norm u=1}\E\widehat{\mathfrak R}_I(\mathcal G_u).
\]

Fix a unit vector $u$ and hold the data fixed. The functions in
$\mathcal G_u$ are $f_\theta(x,y)=(u^\top x)(\mathbf 1_{A_\theta}(x,y)-\tau)$,
where $A_\theta=\{(x,y):y\le x^\top\theta\}$. Put $w_t=u^\top X_t$ and
$W_u^2=n^{-1}\sum_{t\in I}w_t^2$. If $W_u=0$, every score on the sample
is zero. Otherwise, define the probability measure
$\widehat P_u=\sum_{t\in I}w_t^2\delta_{Z_t}/(nW_u^2)$.
When two scores are subtracted, $\tau$ cancels and the squared difference
is nonzero only where the two halfspaces disagree. Thus
\[
 d_I(f_\theta,f_{\theta'})^2
 =\frac1n\sum_{t\in I}w_t^2\mathbf 1_{A_\theta\triangle A_{\theta'}}(Z_t)
 =W_u^2\,\widehat P_u(A_\theta\triangle A_{\theta'}).
\]
In particular the diameter is at most $W_u$, and an $L_2(\widehat P_u)$ cover
of the halfspace indicators at radius $r$ gives a $d_I$ cover of the
scores at radius $rW_u$. The sets $A_\theta$ are halfspaces in $\R^{d+1}$, so their
VC dimension is at most $d+2$. The VC covering bound
\citep[Theorem~2.6.4]{vdvwellner1996} gives
$\log N(rW_u,\mathcal G_u,d_I)\le Cd\log(C/r)$ for $0<r<1$.
Substituting radius $rW_u$ in the entropy integral of
\cref{app:batch-uniform} yields
\[
 \widehat{\mathfrak R}_I(\mathcal G_u)
 \le \frac{CW_u}{\sqrt n}\int_0^1\sqrt{d\log(C/r)}\,dr
 \le CW_u\sqrt{d/n}.
\]
Finally, Jensen's inequality and the definition of $\sigma_X$ give
\[
 (\E W_u)^2\le \E W_u^2
 =u^\top\!\left(\frac1n\sum_{t\in I}\E[X_tX_t^\top]\right)u
 \le \sigma_X^2 .
\]
This holds for each fixed $u$, so taking the supremum over $u$ proves
\eqref{eq:batch-quantile-regression}.
\end{proof}

\begin{proof}[Proof of \Cref{prop:batch-quantile-regression}\textup{(ii)}]
Fix $r>R$ and let $\Theta=\{\theta:\norm\theta\le r\}$. Given
$(X_t,\cF_{t-1})$, the response CDF
$F_t(v)=\int_{-\infty}^v f_t(y)\,dy$ is continuous in $v$. Thus
$F_t(X_t^\top\theta)$ is continuous in $\theta$. Since
$\E_{t-1}\norm{X_t}<\infty$ almost surely, conditional dominated convergence
gives continuity of $\bar g_t(\theta)=\E_{t-1}[X_t\{F_t(X_t^\top\theta)-\tau\}]$
and hence of $\bar g_I$.
For a fixed unit vector $u$, write $S_u=\sup_{\theta\in\Theta}u^\top H_n(\theta)$.
On $\{\norm{\widehat b_T}\le R\}$ the fit is interior to $\Theta$, so
the pathwise subgradient argument for \eqref{eq:batch-convex-bound} gives
$u^\top\bar g_I(\widehat b_T)\le S_u$. On the complementary event we use
$S_u\ge u^\top H_n(0)$. Thus
\[
 \E[u^\top\bar g_I(\widehat b_T)]\le \E S_u+
 \E\!\left[\ind{\norm{\widehat b_T}>R}
       \bigl(|u^\top\bar g_I(\widehat b_T)|+|u^\top H_n(0)|\bigr)\right].
\]
Put $w_t=u^\top X_t$. For every $\theta$,
$|u^\top\bar g_I(\theta)|\le n^{-1}\sum_{t\in I}\E_{t-1}|w_t|$,
whose $L_2$ norm is at most $\sigma_X$ by Jensen's inequality.
The centered scores in $u^\top H_n(0)$ are martingale differences with
second moments at most $\E w_t^2$, so its $L_2$ norm is at most
$\sigma_X/\sqrt n$. Cauchy--Schwarz bounds the last expectation by
$2\sigma_X\sqrt{p_R}$.

It remains to bound $\E S_u$. Put $w=u^\top x$ and write the projected score as
$h_\theta(x,y)=w(\ind{y\le x^\top\theta}-\tau)$.
Take an $a$-net $\{\theta_1,\ldots,\theta_N\}$ of $\Theta$, with
$N\le(1+2r/a)^d$. If $\norm{\theta-\theta_j}\le a$, then
$|x^\top\theta-x^\top\theta_j|\le a\norm x$. Define the smaller of the
two endpoint scores by
\[
 \ell_j(x,y)=\min_{\delta\in\{-1,1\}}
       w\bigl(\ind{y\le x^\top\theta_j+\delta a\norm x}-\tau\bigr).
\]
Outside the interval $[x^\top\theta_j-a\norm x,x^\top\theta_j+a\norm x]$,
both endpoint indicators agree with the indicator at $x^\top\theta$.
Inside the interval, each score equals either $-w\tau$ or $w(1-\tau)$,
which differ by $|w|$. Since the indicator is monotone in the threshold,
$h_\theta$ lies between the endpoint scores for either sign of $w$. Hence
\[
 0\le h_\theta(x,y)-\ell_j(x,y)
 \le |w|\ind{|y-x^\top\theta_j|\le a\norm x},
 \qquad |\ell_j(x,y)|\le |w|.
\]
Write $\norm{f_t}_2^2=\int_{\R} f_t(y)^2\,dy$. Given
$(X_t,\cF_{t-1})$, the interval
$A_{tj}=[X_t^\top\theta_j-a\norm{X_t},X_t^\top\theta_j+a\norm{X_t}]$
is fixed and has length $2a\norm{X_t}$. Cauchy--Schwarz gives
\[
 \PP(Y_t\in A_{tj}\mid X_t,\cF_{t-1})
 =\int_{A_{tj}} f_t(y)\,dy
 \le \left(\int_{A_{tj}}1\,dy\right)^{1/2}
      \left(\int_{A_{tj}} f_t(y)^2\,dy\right)^{1/2}
 \le (2a\norm{X_t}\norm{f_t}_2^2)^{1/2}.
\]
This probability is also at most one. For $0\le z\le1$ we have
$z^{1/2}\le z^{1/3}$, and for $z\ge1$ we have $1\le z^{1/3}$.
Taking $z=2a\norm{X_t}\norm{f_t}_2^2$ therefore bounds the probability by
$(2a\norm{X_t}\norm{f_t}_2^2)^{1/3}$ for every $j$.

Fix $\theta$ and choose $\theta_j$ with $\norm{\theta-\theta_j}\le a$.
Put $\xi_{tj}=\E_{t-1}\ell_j(Z_t)-\ell_j(Z_t)$. Since
$(h_\theta-\ell_j)(Z_t)\ge0$, we have
\[
 \begin{aligned}
 \E_{t-1}h_\theta(Z_t)-h_\theta(Z_t)
 &=\xi_{tj}+\E_{t-1}[(h_\theta-\ell_j)(Z_t)]-(h_\theta-\ell_j)(Z_t)\\
 &\le \xi_{tj}+\E_{t-1}[(h_\theta-\ell_j)(Z_t)] .
 \end{aligned}
\]
The score difference is bounded by $|w_t|\ind{Y_t\in A_{tj}}$.
Conditioning first on $(X_t,\cF_{t-1})$ fixes $w_t=u^\top X_t$, so the
tower property and the interval bound give
\[
 \begin{aligned}
 \E_{t-1}[(h_\theta-\ell_j)(Z_t)]
 &\le \E_{t-1}\!\left[|w_t|\,\PP(Y_t\in A_{tj}\mid X_t,\cF_{t-1})\right]\\
 &\le (2a)^{1/3}\E_{t-1}\!\left[|w_t|\norm{X_t}^{1/3}\norm{f_t}_2^{2/3}\right].
 \end{aligned}
\]
Averaging over $t\in I$ now yields
\[
 u^\top H_n(\theta)
 =\frac1n\sum_{t\in I}\{\E_{t-1}h_\theta(Z_t)-h_\theta(Z_t)\}
 \le \frac1n\sum_{t\in I}\xi_{tj}
   +\frac{(2a)^{1/3}}n\sum_{t\in I}
         \E_{t-1}\!\left[|w_t|\norm{X_t}^{1/3}\norm{f_t}_2^{2/3}\right].
\]
The second term is common to every net point. Let $J$ be uniform on $I$,
independently of the data. By the tower property its expectation is
$(2a)^{1/3}\E[|w_J|\norm{X_J}^{1/3}\norm{f_J}_2^{2/3}]$. H\"older's inequality
with exponents $2,6,3$ gives
\[
 \E[|w_J|\norm{X_J}^{1/3}\norm{f_J}_2^{2/3}]
 \le (\E w_J^2)^{1/2}(\E\norm{X_J}^2)^{1/6}(\E \norm{f_J}_2^2)^{1/3}
 \le \sigma_X M_2^{1/3}L_{\rm dens}^{1/3},
\]
since $\E w_J^2=n^{-1}\sum_{t\in I}\E w_t^2\le\sigma_X^2$,
$\E\norm{X_J}^2=M_2^2$, and $\E \norm{f_J}_2^2\le L_{\rm dens}$. Thus
\[
 \E\sup_{\theta\in\Theta}u^\top H_n(\theta)
 \le \frac1n\E\max_{j\le N}\sum_{t\in I}\xi_{tj}+\sigma_X(2aM_2L_{\rm dens})^{1/3}.
\]

To bound the maximum, fix $\lambda>0$ and let
$\Phi(v)=\lambda^{-1}\log\sum_{j=1}^N e^{\lambda v_j}$. Along the line
$F(b)=\Phi(v+bz)$, write
$p_j(b)=e^{\lambda(v_j+bz_j)}/\sum_k e^{\lambda(v_k+bz_k)}$.
Then $F'(b)=\sum_j p_j(b)z_j$ and $p_j'(b)=\lambda p_j(b)(z_j-F'(b))$, so
\[
 F''(b)=\lambda\left\{\sum_j p_j(b)z_j^2-
                    \left(\sum_j p_j(b)z_j\right)^2\right\}
 \le \lambda\norm z_\infty^2 .
\]
Put $\xi_t=(\xi_{tj})_{j=1}^N$, $S_{s-1}=0$, and $S_t=S_{t-1}+\xi_t$.
Taylor's inequality from $b=0$ to $b=1$ with $v=S_{t-1}$ and $z=\xi_t$ gives
\[
 \Phi(S_t)\le\Phi(S_{t-1})+\nabla\Phi(S_{t-1})^\top\xi_t
                    +\tfrac{\lambda}{2}\norm{\xi_t}_\infty^2.
\]
Since $S_{t-1}$ is $\cF_{t-1}$-measurable, the conditional mean of the
linear term is $\nabla\Phi(S_{t-1})^\top\E_{t-1}\xi_t=0$.
Also, $|\ell_j(Z_t)|\le|w_t|$ for every $j$, so
$\norm{\xi_t}_\infty\le\E_{t-1}|w_t|+|w_t|$. Squaring and applying
conditional Jensen gives
\[
 \E\norm{\xi_t}_\infty^2
 \le 2\E[(\E_{t-1}|w_t|)^2]+2\E w_t^2\le4\E w_t^2 .
\]
Thus $\E\Phi(S_t)-\E\Phi(S_{t-1})\le2\lambda\E w_t^2$.
Summing over $t\in I$ telescopes. Using $\max_j v_j\le\Phi(v)$ and
$\Phi(0)=(\log N)/\lambda$, we obtain
\[
 \frac1n\E\max_{j\le N}\sum_{t\in I}\xi_{tj}
 \le \frac{\E\Phi(S_{T-1})}{n}
 \le \frac{\log N}{n\lambda}+\frac{2\lambda}{n}\sum_{t\in I}\E w_t^2
 \le \frac{\log N}{n\lambda}+2\lambda\sigma_X^2 .
\]
This holds for every $\lambda>0$. Taking the infimum on the right gives
$2\sigma_X\sqrt{2\log N/n}$.
Finally, take $a=r/n^3$. Then $\log N\le d\log(1+2n^3)\le3d\log(1+2n)$
and $(2aM_2L_{\rm dens})^{1/3}=(2rM_2L_{\rm dens})^{1/3}/n$. Taking the supremum over $u$ and
letting $r\downarrow R$ proves \eqref{eq:batch-quantile-dependent}.
If $\E\norm{\widehat b_T}^2\le K^2$, Markov's inequality gives
$p_{K\sqrt n}\le1/n$ for $K>0$.
\end{proof}

\begin{proof}[Proof of \Cref{rem:batch-quantile-mismatch}]
\leavevmode\phantomsection\label{app:proof-batch-quantile-mismatch}%
For a fixed $\theta$, integrate the selected score \eqref{eq:quantile-gradient}
first over the response given $(\cF_{u-1},X_u)$ and then over $X_u$ to obtain
\[
 \bar g_u(\theta)=\int x\{F_u(x^\top\theta\mid x)-\tau\}\,\nu_u(dx).
\]
This kernel formula defines the field simultaneously for all $\theta$.
Evaluate it at $\widehat b_T$ for each $u\in I\cup\{T\}$ and subtract
the average historical field from the deployment field. The integrands
are bounded in norm by $B_\tau\norm x$, so taking expectations gives
\eqref{eq:batch-q-exact}. With a common feature law the terms containing
$\tau$ cancel inside the integral, yielding \eqref{eq:batch-q-fixed}.

Under independence through time $T$, the fields are deterministic, so
the mismatch norm is bounded by $\sup_\theta\norm{\bar g_T(\theta)-\bar g_I(\theta)}$.
With a common feature law, taking the norm inside the integral and
bounding the absolute CDF difference at $x^\top\theta$ by its supremum
over $a\in\R$ gives \eqref{eq:batch-quantile-mixture-cdf}.
\end{proof}

\subsection{Logistic and squared loss}
\label{app:batch-glm-estimation}

\begin{proof}[Proof of \Cref{prop:batch-logistic-estimation}]
The response contributes $n^{-1}\sum_{t\in I}\{X_tY_t-\E_{t-1}[X_tY_t]\}$
to $H_n(\widehat b_T)$. Its expectation is zero by the tower property.
If $M=0$, the historical features vanish almost
surely. If $R=0$, the fit is fixed at zero and $\E H_n(0)=0$. Assume
$M,R>0$. Fix a unit vector $u$, and write
\[
 f_\theta(x)=(u^\top x)\sigmoid(x^\top\theta),\qquad
 V(f)=\frac1n\sum_{t\in I}\{\E_{t-1}f(X_t)-f(X_t)\}.
\]
Since $\norm{\widehat b_T}\le R$, the fixed-direction bound in the proof
of \eqref{eq:batch-directional-bound} gives
$u^\top\E H_n(\widehat b_T)\le\E\sup_{\norm\theta\le R}V(f_\theta)$.

First take a radius-$R/n$ net of the parameter ball, with points $\theta_j$
and log cardinality at most $v=d\log(1+2n)$, as in \cref{app:batch-uniform}.
Since $|\sigmoid'|\le1/4$, for each $\theta$ and a net point $\theta_j$
within $R/n$,
\[
 |f_\theta(x)-f_{\theta_j}(x)|
 \le \tfrac14|u^\top x|\,|x^\top(\theta-\theta_j)|
 \le \frac{R}{4n}\norm{x}^2.
\]
In $V$ this bounds both the conditional and the observed difference. Hence
\[
 \E\sup_{\norm\theta\le R}V(f_\theta)
 \le \E\max_j V(f_{\theta_j})
    +\frac{R}{4n^2}\sum_{t\in I}\E\{\E_{t-1}\norm{X_t}^2+\norm{X_t}^2\}
 \le \E\max_j V(f_{\theta_j})+\frac{RM^2}{2n}.
\]

To bound the maximum, truncate at $K>0$ by setting
$f_{\theta,K}(x)=f_\theta(x)\ind{\norm{x}\le K}$.
Since $|f_\theta(x)|\le\norm{x}$, the discarded part is bounded by
$\norm{x}\ind{\norm{x}>K}$ at every net point. Applying this envelope
to both terms of $V$ gives
\[
 \begin{aligned}
 \E\max_j |V(f_{\theta_j})-V(f_{\theta_j,K})|
 &\le \frac2n\sum_{t\in I}\E[\norm{X_t}\ind{\norm{X_t}>K}]\\
 &\le \frac{2}{nK}\sum_{t\in I}\E\norm{X_t}^2
 \le \frac{2M^2}{K}.
 \end{aligned}
\]
Indeed, on $\{\norm{X_t}>K\}$ we have $\norm{X_t}\le\norm{X_t}^2/K$,
and outside this event the indicator is zero. The last inequality uses
$\E\norm{X_t}^2=\E[\E_{t-1}\norm{X_t}^2]\le M^2$ for each of the $n$ terms.
At a fixed net point write $\xi_t=\E_{t-1}f_{\theta_j,K}(X_t)-f_{\theta_j,K}(X_t)$.
It has conditional mean zero, $|\xi_t|\le2K$, and
$\E_{t-1}\xi_t^2\le\E_{t-1}[f_{\theta_j,K}(X_t)^2]\le M^2$.
Using $e^x\le1+x+x^2$ for $|x|\le1$ and then conditioning successively
from $T-1$ down to $s$ gives
\[
 \E_{t-1}e^{\xi_t/(2K)}\le 1+\frac{M^2}{4K^2}\le e^{M^2/(4K^2)},
 \qquad
 \E e^{nV(f_{\theta_j,K})/(2K)}\le e^{nM^2/(4K^2)} .
\]
Jensen's inequality and the sum over at most $e^v$ net points now give
\[
 \E\max_j V(f_{\theta_j,K})
 \le \frac{2K}{n}\log\sum_j\E e^{nV(f_{\theta_j,K})/(2K)}
 \le \frac{2Kv}{n}+\frac{M^2}{2K}.
\]
Combining the three bounds and taking $K=M\sqrt{n/v}$ gives
\[
 \E\sup_{\norm\theta\le R}V(f_\theta)
 \le \frac{RM^2}{2n}+\frac{2Kv}{n}+\frac{5M^2}{2K}
 \le \frac{RM^2}{2n}+CM\sqrt{v/n}.
\]
Taking the supremum over unit vectors $u$ proves \eqref{eq:batch-logistic-moment}.
\end{proof}

\begin{proof}[Proof of \Cref{rem:batch-logistic-mismatch}]
\leavevmode\phantomsection\label{app:proof-batch-logistic-mismatch}%
At a fixed $\theta$, the conditional logistic field is
\[
 \bar g_u(\theta)=\int x\,\sigmoid(x^\top\theta)\,\nu_u(dx)-\E_{u-1}[X_uY_u].
\]
Evaluate these fields at $\widehat b_T$ and subtract the historical
average from the deployment field. The tower property removes the conditioning
from each response--feature moment after taking expectation, giving
\eqref{eq:batch-logistic-exact}. If $\nu_T=\nu_I$ almost surely, the integral
against their difference is zero.
\end{proof}

\begin{proof}[Proof of \Cref{prop:batch-squared-estimation}]
\leavevmode\phantomsection\label{app:proof-batch-squared-estimation}%
As for logistic loss, the response term has mean zero.
The feature term in the score is $X_tX_t^\top\theta$,
so its conditional mean minus its observed value is $-D_t\theta$.
Since $\E D_t=0$, we may subtract the fixed vector $\E\widehat b_T$
inside the product to obtain
\[
 \E H_n(\widehat b_T)
 =-\frac1n\E\!\left[\left(\sum_{t\in I}D_t\right)
                  (\widehat b_T-\E\widehat b_T)\right].
\]
Fix a unit vector $u$. By symmetry of $D_t$ and Cauchy--Schwarz,
\[
 |u^\top\E H_n(\widehat b_T)|
 \le \frac{r_b}{n}\left(\E\norm{\sum_{t\in I}D_tu}^2\right)^{1/2}.
\]
For $j<t$, $D_ju$ is $\cF_{t-1}$-measurable and $\E_{t-1}D_t=0$, so
\[
 \E\langle D_ju,D_tu\rangle
 =\E\langle D_ju,(\E_{t-1}D_t)u\rangle=0 .
\]
Expanding the square and dropping these zero cross terms gives
\[
 \E\norm{\sum_{t\in I}D_tu}^2
 =\sum_{t\in I}\E\norm{D_tu}^2
 =u^\top\!\left(\sum_{t\in I}\E[D_t^2]\right)u .
\]
Taking the supremum over unit $u$ gives \eqref{eq:batch-squared-moment}.
Finally, subtracting a conditional mean reduces the expected squared
norm, so $\E\norm{D_tu}^2\le\E\norm{X_tX_t^\top u}^2\le\E\norm{X_t}^4$.
With uniformly bounded fourth moments, the sum is $O(n)$ uniformly in $u$,
giving the stated $O(r_b/\sqrt n)$ bound.
\end{proof}

\begin{proof}[Proof of \Cref{rem:batch-squared-mismatch}]
\leavevmode\phantomsection\label{app:proof-batch-squared-mismatch}%
The conditional squared-loss field is
$\bar g_u(\theta)=\Sigma_u\theta-\E_{u-1}[X_uY_u]$.
At $\theta=\widehat b_T$ the difference of the feature terms is
$(\Sigma_T-\Sigma_I)\widehat b_T$. Taking expectations and applying the
tower property to the response--feature moments gives \eqref{eq:batch-squared-exact}.
If $\Sigma_T=\Sigma_I$ almost surely, the feature term vanishes.
\end{proof}

\subsection{Time-averaged GEQ and forgetting after a change}
\label{app:batch-time-average}

\begin{remark}[A distinction in time-average GEQ]
\label{rem:batch-time-average}
There is a deterministic absolute-loss sequence satisfying strong radial
condition \textup{(R)} in \Cref{ass:strong-l2-restoration} for which every
rolling-window median satisfies $T^{-1}\sum_{t=1}^Tg(\widehat b_t,Y_t)=-1$,
whereas constant-step GD has
$|T^{-1}\sum_{t=1}^Tg(\theta_t,Y_t)|\le 1/T$.
\end{remark}

\begin{proof}[Proof of \Cref{rem:batch-time-average}]
Take the deterministic responses $Y_t=t/(t+1)$ for $t\ge0$, with
$Y_0=0$ as initial history, and use
\[
 \ell(\theta;y)=|\theta-y|,
 \qquad g(\theta,y)=\operatorname{sign}(\theta-y),
 \qquad \operatorname{sign}(0)=0.
\]
At each time $t\ge1$, let $1\le n_t\le t$ be any window length,
and let $\widehat b_t$ be any minimizer of the average absolute loss over
$Y_{t-n_t},\ldots,Y_{t-1}$. All observations in this window are strictly
less than $Y_t$. Every minimizer of its empirical absolute loss is a
median and belongs to the interval from its smallest to its largest
observation. Thus $\widehat b_t\le Y_{t-1}<Y_t$, proving
$g(\widehat b_t,Y_t)=-1$, regardless of the window or median selection. Hence
\begin{equation}
 \frac1T\sum_{t=1}^Tg(\widehat b_t,Y_t)=-1
 \quad\text{for every }T.
 \label{eq:batch-median-failure}
\end{equation}
For $|\theta|>1$ and $Y_t\in(0,1)$, the sign of $\theta-Y_t$
is the sign of $\theta$. Hence
$\theta g_t(\theta)=|\theta|$ and $|g_t(\theta)|\le1$.
The strong radial condition holds with $b=1$, $h_t=1$, and $L_p=1$
for any $p>2$; since the sequence is deterministic, these are also
the corresponding conditional population inequalities.

Starting GD at $\theta_1=0$ with step size $\eta=1$ gives $\theta_t=0$ for odd $t$
and $\theta_t=1$ for even $t$, by induction. Its gradients are
$-1,+1,-1,+1,\ldots$, so their partial sums have magnitude at most
one. Thus
\begin{equation}
 \left|\frac1T\sum_{t=1}^Tg(\theta_t,Y_t)\right|\le\frac1T.
 \label{eq:batch-gd-time-average}
\end{equation}
The mechanism is a persistent sign of the historical lag, even when
its magnitude vanishes. The GD trajectory is the last-checkpoint
member of the sampling family.

For window one, $\widehat b_t=Y_{t-1}$ and
\[
 \sum_{t=1}^T|\widehat b_t-Y_t|
 =\sum_{t=1}^T(Y_t-Y_{t-1})=Y_T<1.
\]
The GD loss is $1-1/(t+1)$ at odd $t$ and $1/(t+1)$ at even $t$.
Consequently,
\[
 \sum_{t=1}^T|\theta_t-Y_t|
 =\left\lceil\frac T2\right\rceil
   +\sum_{t=1}^T\frac{(-1)^t}{t+1}
 =\frac T2+O(1),
\]
because the alternating sum is uniformly bounded.
\end{proof}

The loss comparison shows that the time-average GEQ separation need
not favor the same method as prediction loss. More generally, these
GEQ guarantees do not imply a population-risk ordering. Mean-space
averaging provides a separate loss improvement over checkpoint
sampling under the conditions in \cref{sec:derandomization}.

\paragraph{Forgetting after a change.}
In the squared-loss example of \cref{subsec:batch-comparison},
$g(\theta,Y_t)=\theta-Y_t$. For a window of length $n$ the rolling fit is
$\widehat b_T=n^{-1}\sum_{k=T-n}^{T-1}Y_k$. If $T-n\ge t_0$, each
summand has mean $m=\E Y_T$, so $J_T^{\mathrm{bat}}=0$. For fixed $n$,
advancing the window gives
$\widehat b_{T+1}=\widehat b_T+(Y_T-Y_{T-n})/n$.

The checkpoint $\theta_{t_0}$ precedes the first post-change response.
For $k\ge t_0$, taking expectations in
$\theta_{k+1}=(1-\eta)\theta_k+\eta Y_k$ gives
$\E\theta_{k+1}-m=(1-\eta)(\E\theta_k-m)$.
Iterating and then averaging over a uniform draw from the last $W$
checkpoints, with $s=T-W+1\ge t_0$, yields
\[
 J_T(w^{(W)})=\frac1W\sum_{k=s}^T(\E\theta_k-m)
 =(\E\theta_{t_0}-m)\frac1W\sum_{k=s}^T(1-\eta)^{k-t_0}.
\]
For $0<\eta<1$ the multiplier is positive, including when $s>t_0$ and
every retained checkpoint has received a post-change update. Moreover,
$\bar g_u(\theta)=\theta-\E_{u-1}Y_u$, so for each $k$ in the window,
$\E[(\bar g_T-\bar g_k)(\theta_k)]=\E Y_k-\E Y_T=0$.
Thus \eqref{eq:joint-window-decomposition} identifies the displayed bias
with the endpoint term even when the responses are dependent.

\begingroup
\captionsetup{font=small,labelfont=bf}
\setlength{\emergencystretch}{1.5em}
\renewcommand{\topfraction}{0.85}
\renewcommand{\textfraction}{0.10}
\renewcommand{\floatpagefraction}{0.75}

\section{Additional experimental details and results}
\label{app:experiments}

\subsection{Common deployment and evaluation conventions}
\label{app:exp-evaluation}

The history at time $T$ is $H=H_{T-1}=(H_0,Z_1,\ldots,Z_{T-1})$,
where $H_0$ denotes the data collected before deployment. Checkpoint $\theta_k$ uses
deployment labels only through $k-1$, so $\theta_T$ is available before
observing $Z_T$. For a suffix of length $W$ and exponential weights of
scale $b_{\rm exp}$, respectively, the selection probabilities are
\[
 w_{T,k}^{(W)}=\frac{\ind{\max(1,T-W+1)\le k\le T}}{\min(W,T)},
 \qquad
 w_{T,k}^{(b_{\rm exp})}=\frac{e^{-(T-k)/b_{\rm exp}}}{\sum_{j=1}^T e^{-(T-j)/b_{\rm exp}}}.
\]
Uniform sampling over the full history uses $w_{T,k}=1/T$.
At fixed $T$ we write $w_k=w_{T,k}$. A single index $K$ selects the
whole checkpoint, including both group offsets in the debiasing study.
All step sizes, windows, and weight scales are prespecified.

\begin{table}[htbp]
 \centering\small
 \begin{tabular}{@{}p{0.22\linewidth}p{0.73\linewidth}@{}}
 \toprule
 Deployment rule & Definition\\
 \midrule
 Last iterate & Deploy $\theta_T$, or the radius $q_T$.\\
 Checkpoint sampling & Draw $K$ with probabilities $w_{T,k}$ and deploy
 $\theta_K$; integrate $K$ when evaluating population performance.\\
 Parameter average (average iterate) & Deploy $\sum_k w_{T,k}\theta_k$
 with the same weights. For scalar radii this is called radius averaging.\\
 Mean average & For the GLM corrections, deploy the average of the
 mean predictions, $\sum_k w_{T,k} b'(z_k(x,a))$, where $z_k$ is the
 checkpoint's natural prediction and $b$ is the GLM log-partition function.\\
 \bottomrule
 \end{tabular}
 \caption{Deployment rules for a common checkpoint trajectory.
 Tables~\ref{tab:exp-coverage-methods} and~\ref{tab:exp-debiasing-methods}
 give the calibration, refitting, and batch comparators.}
 \label{tab:exp-methods}
\end{table}

\paragraph{Coverage and gradient error.}
For a prediction set $C_T(X_T;H,K)$, actual-next coverage and its two
fixed-time summaries are
\begin{equation}
 \begin{split}
 c_T^{\rm next}(H)&=\Pr\{Y_T\in C_T(X_T;H,K)\mid H\},\\
 M_T^{\rm next}&=\E_H[c_T^{\rm next}(H)],\qquad
 A_T^{\rm next}=\E_H|c_T^{\rm next}(H)-\tau|,\qquad \tau=0.9.
 \end{split}
 \label{eq:exp-next-coverage}
\end{equation}
The conditional probability averages over the next observation and any
checkpoint draw. Each curve for an individual history traces this
probability over time. At a fixed $T$, histories can have errors of
opposite signs, so $|M_T^{\rm next}-\tau|\le A_T^{\rm next}$.

For a vector gradient, let $G_T(H,k)=\E[g(\theta_k,Z_T)\mid H]$ and
$G_T^w(H)=\sum_k w_kG_T(H,k)$. Jensen's inequality gives
\begin{equation}
 \norm{\E_HG_T^w(H)}\le\E_H\norm{G_T^w(H)}
 \le\E_H\sum_k w_k\norm{G_T(H,k)}.
 \label{eq:exp-expectation-order}
\end{equation}
From left to right these are the population GEQ error, the average
history-specific error after integrating checkpoint selection, and the
average error of a drawn checkpoint.

\paragraph{Monte Carlo intervals and reporting times.}
At each reporting time, a pointwise $95\%$ Monte Carlo interval is the
mean across independent histories plus or minus $1.96$ times its standard
error. For paired risk gains, the standard error is computed from
within-history risk differences. The bands show uncertainty in the mean.
The spread of the history curves shows how coverage varies across histories.
Table~\ref{tab:exp-evaluation-times} gives the reporting grids. The online
updates use every observation.

\begin{table}[htbp]
\centering\small
\renewcommand{\arraystretch}{1.12}
\begin{tabular}{@{}>{\raggedright\arraybackslash}p{0.29\linewidth}>{\raggedright\arraybackslash}p{0.59\linewidth}r@{}}
\toprule
Experiment and methods & Evaluation times $T$ & Count\\
\midrule
Conformal: frozen/rolling calibration, QT and its sampled/averaged iterates
& Every $T=1,\ldots,4000$, including step-size variants. & $4000$\\
Conformal: expanding/rolling split
& $20,40,\ldots,4000$; every $5$ on $[900,1200]$ and $[1400,1600]$;
also $1,999,1001,1499,1501$. & $280$\\
Conformal: expanding/rolling full
& $100,200,\ldots,4000$; also $1,999,1001,1499,1501$. & $45$\\
Sustained drift: across-history mean curves for all compared methods
& $19,38,\ldots,3990$; also $1,2,5,10$ and every $T=3961,\ldots,4000$. & $252$\\
Debiasing: all methods
& $16,32,\ldots,4096$; every $4$ from $b-64$ to $b+64$ for
$b\in\{129,641,1025,1537\}$; also each $b+1$ and $1,1281,1793$. & $395$\\
\bottomrule
\end{tabular}
\caption{Evaluation times by study. Counts are distinct times within each grid.
 Conformal history plots use every time. The main conformal trajectory and
 window and step-size comparisons use the 280-time summaries. Full conformal
 uses 45 times. The sustained-drift temporal averages use every update.}
\label{tab:exp-evaluation-times}
\end{table}

\FloatBarrier
\subsection{Conformal prediction after a change in feature relevance}
\label{app:exp-conformal}

\paragraph{Design and calibration.}
The six cases in model~\eqref{eq:exp-conformal-model} cross three
feature-change profiles with $\rho\in\{0,0.8\}$ in the Gaussian error
process of Section~\ref{sec:exp-conformal}.
The stationary and abrupt profiles use $\omega_t=0$ and $\omega_t=\ind{t\ge1000}$.
The smooth profile uses $\omega_t=u_t^2(3-2u_t)$ with
$u_t=\min\{1,\max\{0,(t-1000)/500\}\}$.
Each case uses 256 independent histories (seed 20261030). Within each
history, the first error is standard normal and the error chain runs
continuously through training, calibration, and all 4000 deployment times.
All historical observations use the initial slope. Only the stationary
independent control is exchangeable throughout deployment.

Fit OLS with an intercept on the 512 training observations. For $n$
absolute residual scores, the calibration radius is the
$\lceil(n+1)\tau\rceil$-th order statistic, with $+\infty$ if this rank
exceeds $n$. At $\tau=0.9$, the 232nd smallest of the 256 held-out
calibration scores initializes QT. For each window length
$n\in\{32,128,256,512\}$, rolling calibration uses up to $n$ of the latest
scores from the calibration sample and subsequent deployment observations.

\begin{table}[htbp]
\centering\small
\renewcommand{\arraystretch}{1.12}
\begin{tabular}{@{}p{0.27\linewidth}p{0.68\linewidth}@{}}
\toprule
Method or figure label & Definition and data used before time $T$\\
\midrule
Frozen calibration (Frozen) & Keep the historical fitted center and
calibration radius $q_1$ fixed throughout deployment.\\
Rolling calibration (Rolling) & Keep the center fixed; use the
conformal-corrected quantile of the latest $n$ residual scores from
historical calibration and past deployment observations.\\
Expanding calibration (Expanding, drift study) & Keep the center fixed;
use the same corrected quantile of all historical calibration and past
deployment scores.\\
Expanding split conformal & Refit OLS on all available records except
the latest 256; use those 256 held-out records to calibrate the refitted
center.\\
Rolling split conformal & Use the latest 768 records: fit OLS on the
first 512 and calibrate on the last 256.\\
Expanding full conformal & Use all available records and candidate-response
refitting to construct the full-conformal set; no calibration block is
held out.\\
Rolling full conformal & Apply the same full-conformal construction to
the latest 768 records.\\
Past maximum (uniform diagnostic) & Keep the center fixed and use the
largest historical calibration or previously observed deployment score
as the radius.\\
Current-law oracle (drift diagnostic) & Use the exact current residual
$0.9$-quantile. This population benchmark is available only to the evaluator.\\
\bottomrule
\end{tabular}
\caption{Calibration and refitting rules. In the regression study, all
available records comprise 768 historical observations and the first
$T-1$ deployment observations. The two rolling refits use the same
768-record budget. Appendix~\ref{app:exp-break} uses the fixed-center
rules and the two drift diagnostics.}
\label{tab:exp-coverage-methods}
\end{table}

The QT update in \eqref{eq:exp-qt} uses the frozen training fit.
A negative radius gives an empty set and enters the pinball loss at its
actual value. At the primary step size $\eta=0.1$, the checkpoint rules
use recent windows $W=32,128,512$, all available checkpoints, or
exponential weights proportional to $\exp\{-(T-k)/128\}$. Each has a
matched radius average. For $\eta\in\{0.005,0.01,0.05,0.1,0.2,0.5,1,2\}$,
we also evaluate the last iterate, sampling-128 and its matched average.

\paragraph{Full-conformal refitting.}
For the $n$ full-conformal records selected in Table~\ref{tab:exp-coverage-methods}, let $Z$
have rows $z_i^\top=(1,x_i^\top)$, let $\widehat b$ be their OLS fit and
$r_i=y_i-z_i^\top\widehat b$ their residuals. For a test covariate
$z=(1,x^\top)^\top$, put $v=Z(Z^\top Z)^{-1}z$ and
$h=z^\top(Z^\top Z)^{-1}z$. Appending a candidate response $y$ and
refitting gives candidate residual $u=(y-z^\top\widehat b)/(1+h)$ and
training residuals $r_i-v_i u$. The exact test gives
\begin{equation}
 p(u)=\frac{1+\sum_{i=1}^n\ind{|r_i-v_i u|\ge|u|}}{n+1},\qquad
 C_T(x)=\{z^\top\widehat b+(1+h)u:p(u)>0.1\}.
 \label{eq:exp-full-conformal-set}
\end{equation}
Solving $r_i-v_i u=\pm u$ gives the breakpoints. The rank test retains
ties and any unbounded components of the accepted interval union.

\paragraph{Coverage and loss.}
For a fitted center $f(x)=a+x^\top b$ and history $H$,
$Y_T-f(X_T)\mid H\sim N(m_H,v_H)$ with
\[
 m_H=\rho\epsilon_{T-1}-a,\qquad v_H=\|\beta_T-b\|^2+1-\rho^2.
\]
Writing $\Phi$ for the standard-normal CDF, for $q\ge0$ the conditional coverage is
$c_T(H;q)=\Phi((q-m_H)/\sqrt{v_H})-\Phi((-q-m_H)/\sqrt{v_H})$.
Sampling averages $c_T(H;q_k)$ over checkpoints. Radius averaging
evaluates $c_T$ at $\sum_k w_kq_k$. Length uses $2\max(q,0)$ under each
rule. The same Gaussian law gives the
scalar-radius pinball risk $\E[\rho_\tau(|Y_T-f(X_T)|-q)\mid H]$,
with $\rho_\tau(u)=u(\tau-\ind{u<0})$, and the center-prediction MSE
$\E_H[m_H^2+v_H]$, which includes outcome noise.

For the fresh-marginal comparison, draw
$(\widetilde X_T,\widetilde Y_T)$ independently of $H$ and the checkpoint
index $K$ from the time-$T$ marginal law. For prediction set $C_T$,
\begin{equation}
 c_T^{\rm fresh}(H)=
 \Pr\{\widetilde Y_T\in C_T(\widetilde X_T;H,K)\mid H\},\qquad
 A_T^{\rm fresh}=\E_H|c_T^{\rm fresh}(H)-\tau|.
 \label{eq:exp-fresh-coverage}
\end{equation}
This replaces $m_H,v_H$ by $-a,\|\beta_T-b\|^2+1$. At $\rho=0$, fresh
and actual-next coverage coincide.

For full conformal, the point predictor used for MSE is the OLS fit
before appending a candidate response. To evaluate coverage, sum the
conditional Gaussian probabilities of the
disjoint intervals in $C_T(x)$ under
$Y_T\mid H,X_T=x\sim N(x^\top\beta_T+\rho\epsilon_{T-1},1-\rho^2)$.
Averaging over 64 independent test covariates per history, reused across
times and full-conformal methods, gives $\widehat c_T(H)$. This
covariate sampling contributes to the Monte Carlo uncertainty and can
inflate absolute error since
$\E_{\rm test\,X}|\widehat c_T(H)-\tau|\ge|c_T(H)-\tau|$.
Full-conformal sets retain their interval-union lengths and receive no
scalar-radius pinball score.

\subsubsection{History-specific coverage and sensitivity to tuning}
\label{app:exp-conformal-results}

\paragraph{Dispersion across histories and fluctuations over time.}
Table~\ref{tab:exp-conformal-targets} adds between-history dispersion and
fresh-marginal error to the stationary comparison in
Table~\ref{tab:exp-conformal-main}. At each fixed $T$, the mean squared
calibration error across histories satisfies
\[
 \E_H[(c_T(H)-\tau)^2]=(M_T-\tau)^2+\operatorname{Var}_H(c_T(H)).
\]
The table reports the square root of this variance alongside the
mean absolute error $A_T$, which has no such additive decomposition.

\begin{table}[htbp]
\centering\small
\setlength{\tabcolsep}{4pt}
\begin{tabular}{@{}llrrrr@{}}
\toprule
$\rho$ & Rule & $M_T^{\rm next}$ & History SD & $A_T^{\rm next}$ & $A_T^{\rm fresh}$\\
\midrule
$0$ & Last ($W=1$) & $0.9039$ & $0.0293$ & $0.0243$ & $0.0243$\\
$0$ & Sampling ($W=128$) & $0.9010$ & $0.0224$ & $0.0177$ & $0.0177$\\
$0.8$ & Last ($W=1$) & $0.9058$ & $0.1184$ & $0.0817$ & $0.0462$\\
$0.8$ & Sampling ($W=128$) & $0.9003$ & $0.1391$ & $0.0918$ & $0.0309$\\
\bottomrule
\end{tabular}
\caption{Stationary controls at $T=4000$ and $\eta=0.1$. History SD is
the empirical standard deviation of actual-next conditional coverage over
256 histories. Actual-next and fresh-marginal errors are defined in
\eqref{eq:exp-next-coverage} and \eqref{eq:exp-fresh-coverage}, respectively.}
\label{tab:exp-conformal-targets}
\end{table}

The history plots also show how coverage moves along each trajectory.
In the stationary independent case, the CDF $F$ of the absolute residual is fixed given
the historical fit. Two successive windows of $W$ radii share $W-1$
checkpoints, so for $T\ge W$,
\begin{equation}
 c_T^{(W)}=\frac1W\sum_{k=T-W+1}^{T}F(q_k),\qquad
 c_{T+1}^{(W)}-c_T^{(W)}=\frac{F(q_{T+1})-F(q_{T-W+1})}{W}.
 \label{eq:exp-sliding-coverage}
\end{equation}
Successive changes in mixture coverage are therefore at most $1/W$ in
absolute value (Figure~\ref{fig:exp-conf-cloud-iid}). This bound concerns
smoothness within a history. Table~\ref{tab:exp-conformal-targets}
measures dispersion across histories.

\begin{figure}[htbp]
 \centering
 \includegraphics[width=\linewidth,height=0.72\textheight,keepaspectratio]{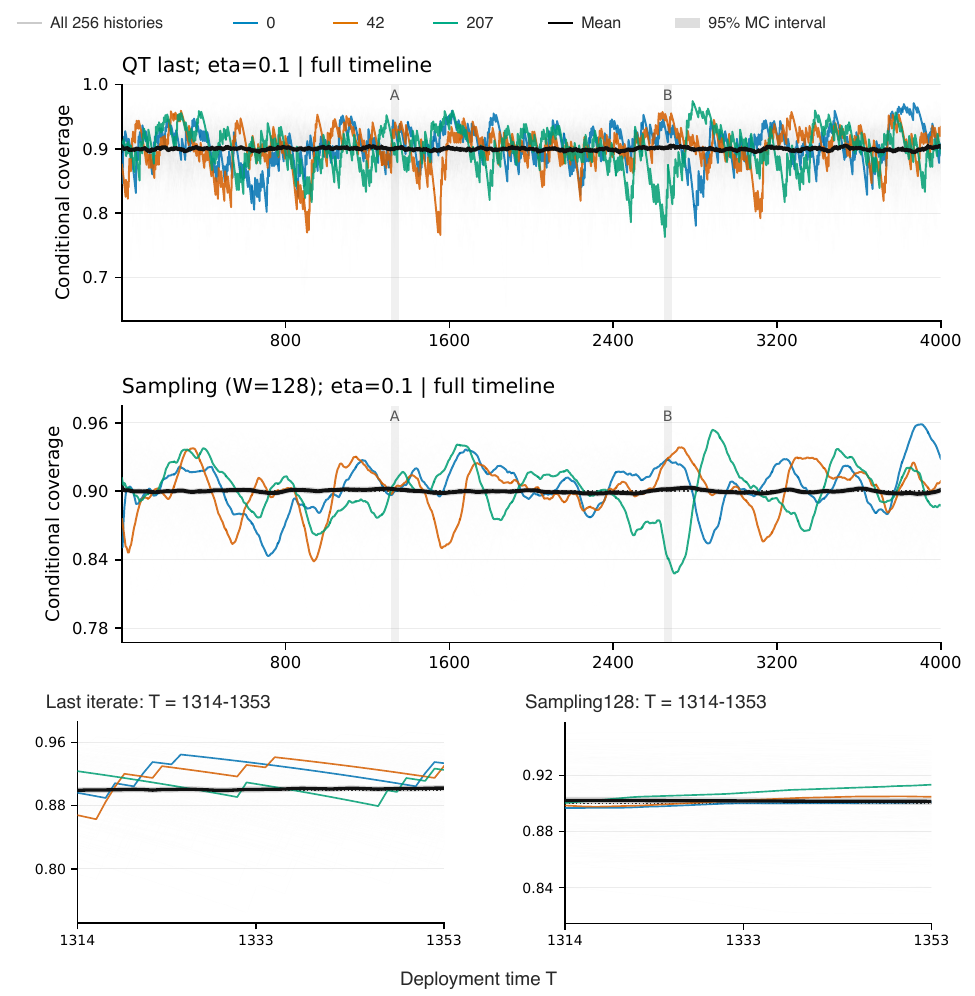}
 \caption{Conditional next-response coverage at every deployment time in
 the stationary independent control, for QT last iterate and sampling-128
 ($\eta=0.1$). Gray curves show all 256 histories. The same three
 histories, chosen independently of outcomes, are highlighted in both
 methods. Bottom panels enlarge $T=1314$--$1353$. Vertical scales differ
 by panel. The band is a pointwise $95\%$ Monte Carlo interval for the mean.}
\label{fig:exp-conf-cloud-iid}
\end{figure}
\FloatBarrier

With AR errors, the conditional residual law changes with the latest
error even for a fixed radius (Figure~\ref{fig:exp-conf-cloud-ar}).
Sampling-128 has larger estimated actual-next $A_T$ than last iterate at
98 of the 101 reporting times $T=2000,2020,\ldots,4000$, and smaller
fresh-marginal $A_T$ at all 101. These counts describe the same 256
histories followed over time.

\begin{figure}[htbp]
 \centering
 \includegraphics[width=\linewidth,height=0.72\textheight,keepaspectratio]{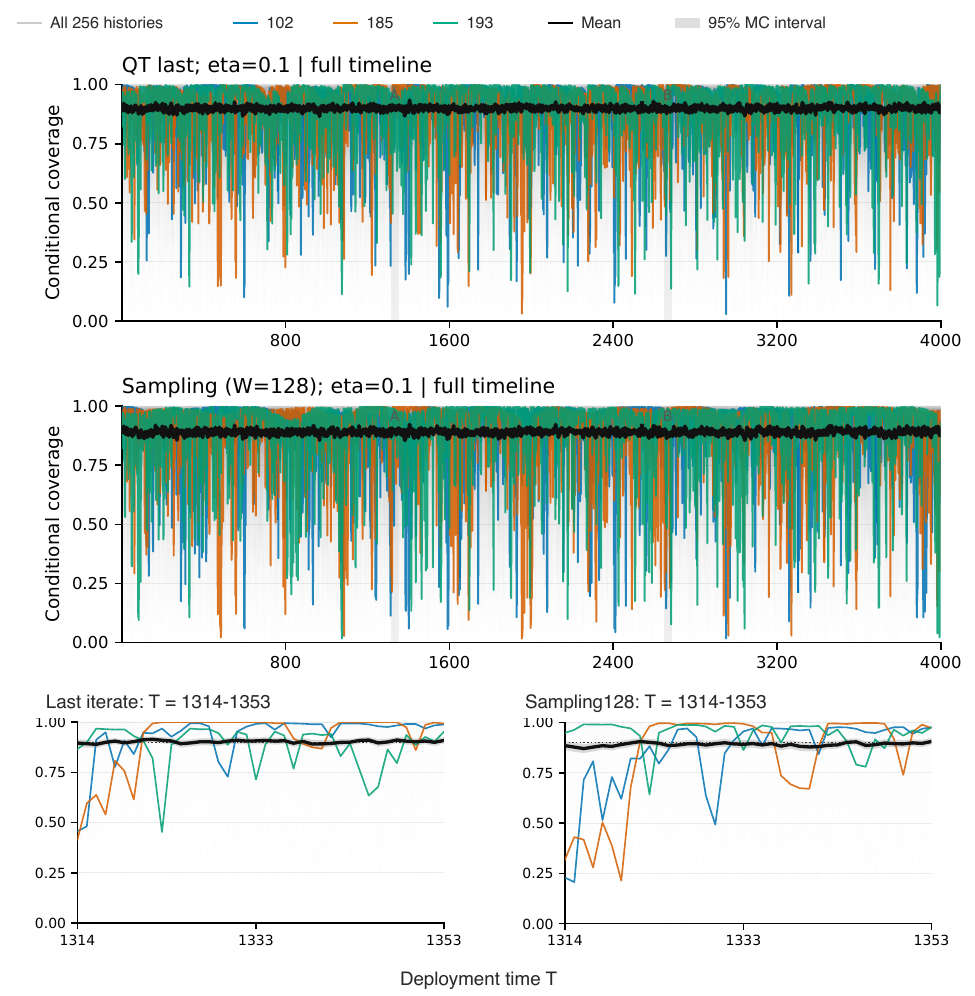}
 \caption{Conditional next-response coverage for QT last iterate and
 sampling-128 in the stationary AR control ($\rho=0.8$, $\eta=0.1$).
 All 256 histories are shown at every time, with three outcome-independent
 highlights shared across methods. The bottom panels enlarge
 $T=1314$--$1353$ on separate vertical scales. Bands give pointwise
 $95\%$ Monte Carlo intervals for the mean.}
\label{fig:exp-conf-cloud-ar}
\end{figure}
\FloatBarrier

\Needspace{6\baselineskip}
\paragraph{Window length and step size.}
After the abrupt change, increasing the sampling window from 32 to 512
lowers the between-history SD at $T=1100$ from $0.0276$ to $0.0185$ even
as absolute error rises. The longer window still includes undersized
radii learned before the change (Figure~\ref{fig:exp-conf-memory}).
With full-history sampling, mean coverage is still $0.8065$ at $T=4000$.

\begin{figure}[htbp]
 \centering
 \includegraphics[width=\linewidth,height=0.72\textheight,keepaspectratio]{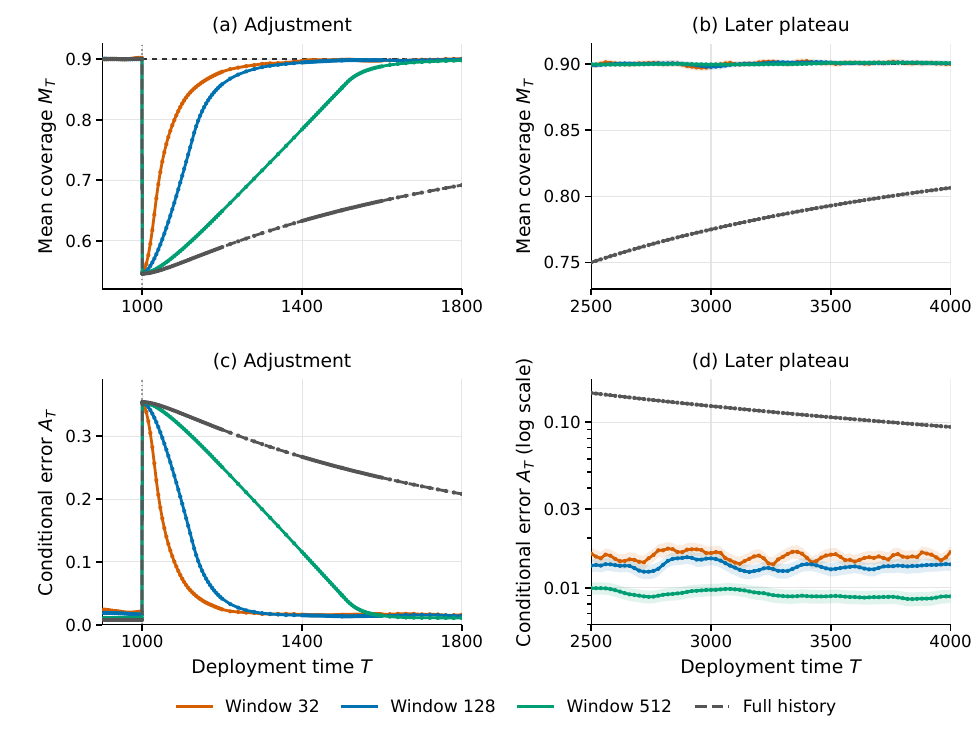}
 \caption{Sampling after the abrupt independent change at $T=1000$,
 with $\eta=0.1$. The columns show adjustment and the later plateau for
 windows of 32, 128, or 512 radii and for full-history sampling. Rows show
 $M_T$ and $A_T$. The late-error axis is logarithmic. Markers indicate
 reporting times and bands are pointwise $95\%$ Monte Carlo intervals
 over 256 histories.}
\label{fig:exp-conf-memory}
\end{figure}

For rolling calibration, the shortest window drops pre-change scores
first, yet at $T=1100$ its absolute error is $0.0392$ for $n=32$ versus
$0.0291$ for $n=128$ (Figure~\ref{fig:exp-conf-rolling-memory}). Window
length also affects quantile estimation variability and the
conformal-corrected rank.

\begin{figure}[htbp]
 \centering
 \includegraphics[width=\linewidth,height=0.72\textheight,keepaspectratio]{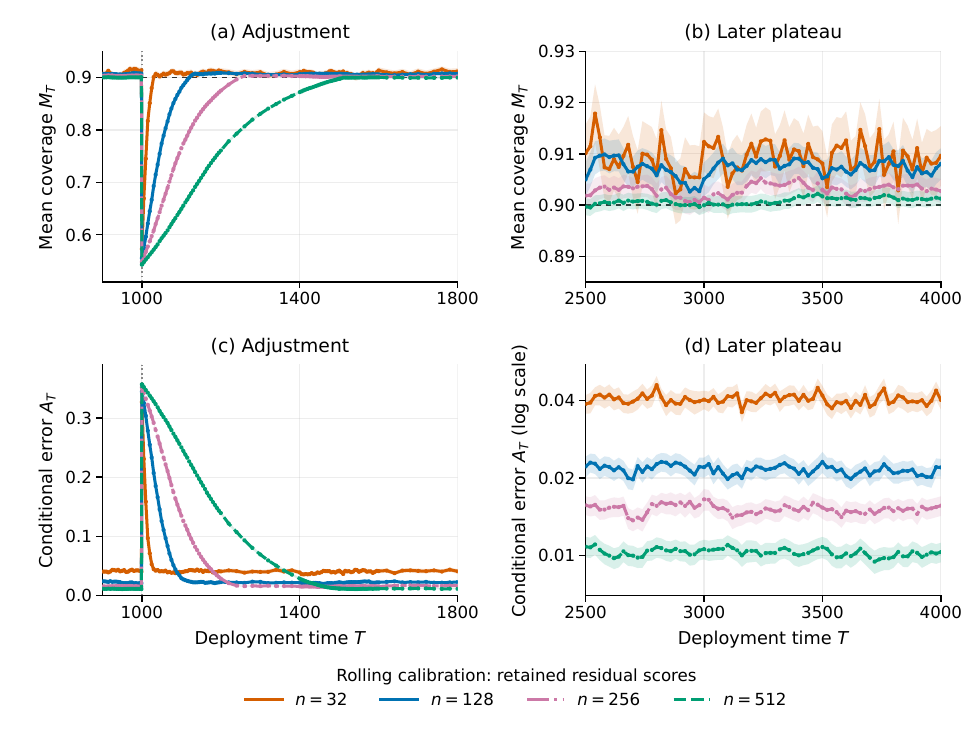}
 \caption{Rolling calibration after the abrupt independent change at $T=1000$,
 with windows of $n=32,128,256,512$ scores. Columns show adjustment and the
 later plateau. Rows show $M_T$ and $A_T$, with a logarithmic late-error
 axis. Markers indicate reporting times and bands give pointwise $95\%$
 Monte Carlo intervals over 256 histories.}
\label{fig:exp-conf-rolling-memory}
\end{figure}
\FloatBarrier

Figure~\ref{fig:exp-conf-steps} separates the learner's response from
the effect of retaining old radii. With $\eta=0.005$, even last iterate
has mean coverage only $0.8683$ at $T=4000$ after the change. For
sampling-128, increasing $\eta$ from $0.1$ to $0.5$ improves early
adjustment but raises $A_{4000}$ from $0.0139$ to $0.0191$. Even at
$\eta=0.5$, sampling-128 has $A_{1100}=0.1037$ while the last iterate,
which already reflects recent updates, has $A_{1100}=0.0347$.
The lower panels isolate the effect of averaging the radii themselves.
At $\eta=1$ in the stationary independent control, radius averaging
lowers pinball risk from $0.1525$ to $0.1327$ relative to sampling, but
raises mean coverage from $0.9012$ to $0.9339$.

\begin{figure}[htbp]
 \centering
 \includegraphics[width=\linewidth,height=0.72\textheight,keepaspectratio]{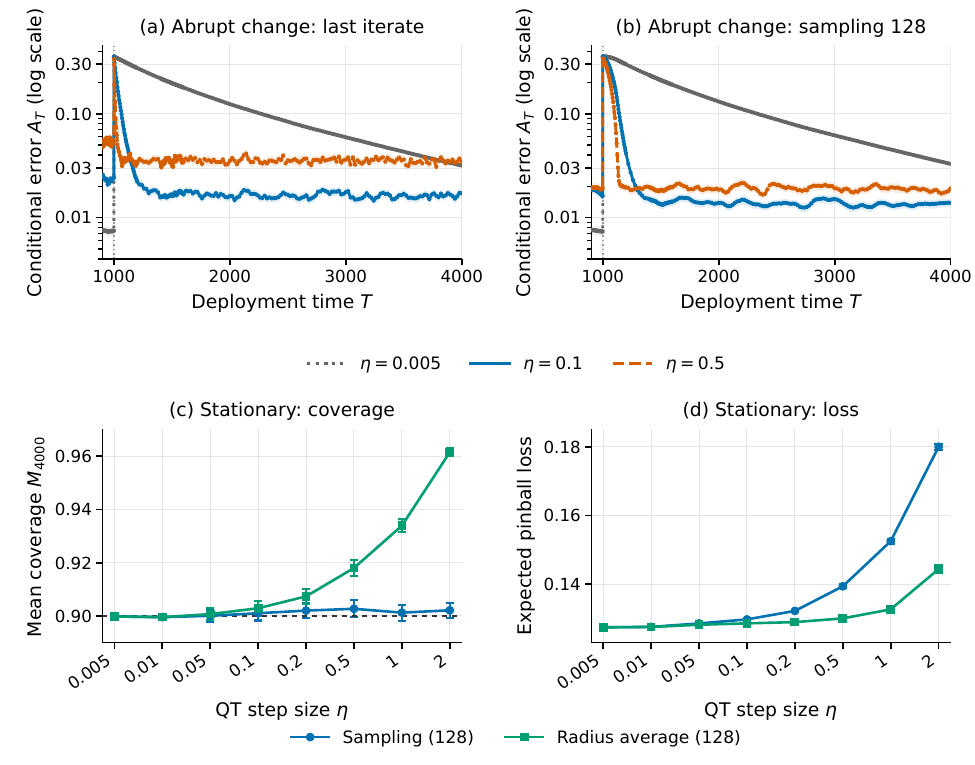}
 \caption{Step size and deployment rule. Top panels show $A_T$ on log
 scales for QT last iterate and sampling-128 after the abrupt independent
 change. Markers identify reporting times. Bottom panels show stationary
 $M_{4000}$ and pinball risk for sampling-128 and its matched radius
 average. The eight step sizes are displayed as equally spaced categories.
 Bands and error bars give pointwise $95\%$ Monte Carlo intervals over
 256 histories.}
\label{fig:exp-conf-steps}
\end{figure}
\FloatBarrier

\begin{figure}[htbp]
 \centering
 \includegraphics[width=0.94\linewidth]{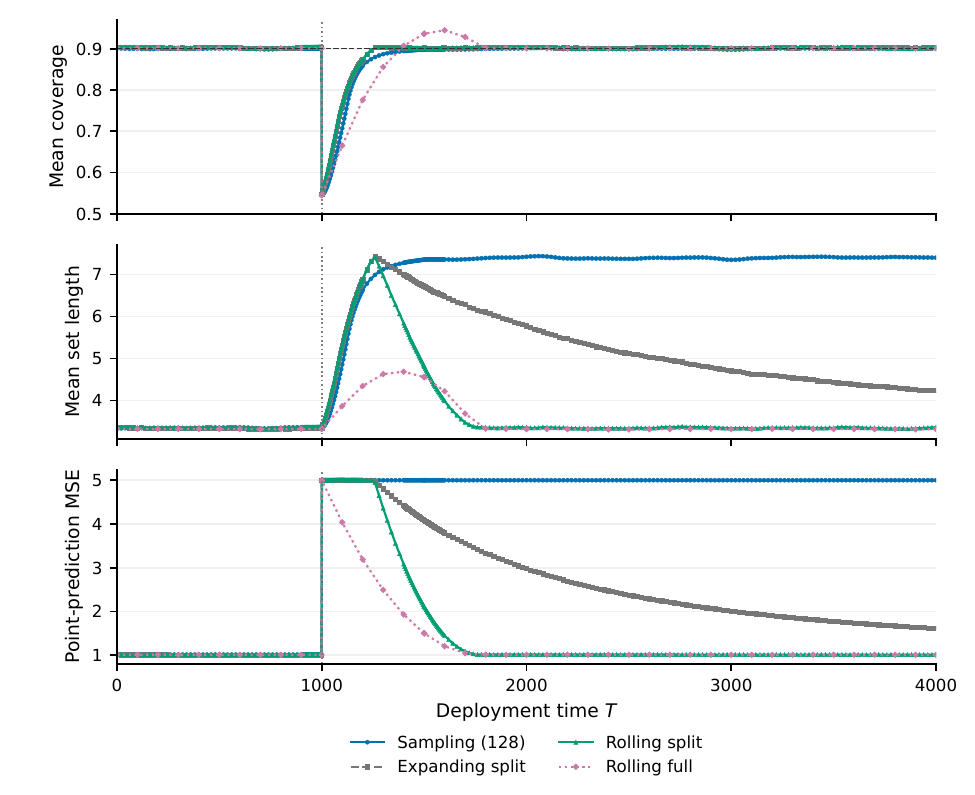}
 \caption{Coverage, mean set length, and center-prediction MSE after the abrupt
 independent change. At $T=4000$, the frozen fit used by sampling-128 has
 MSE $4.998$, compared with $1.009$ for rolling full conformal. Markers
 show the evaluated times. Full conformal uses
 a coarser grid and 64 test covariates per history to estimate coverage
 and length. Bands give pointwise $95\%$ Monte Carlo intervals over 256
 histories.}
\label{fig:exp-conf-refitting}
\end{figure}
\FloatBarrier

\clearpage
\subsection{Group debiasing under staggered changes}
\label{app:exp-debiasing}

\paragraph{Data and historical fit.}
Observations are independent across time. At time $t$, the two covariates
are independent uniform signs, independent of $A_t^{\rm grp}\sim\operatorname{Bernoulli}(p_t)$.
The three response families in Table~\ref{tab:exp-debiasing-settings} share
the natural parameter and conditional mean
\begin{equation}
 z_t^*(x,a)=c+0.6x_1-0.4x_2+\delta_t a,\qquad
 m_t(x,a)=b'\{z_t^*(x,a)\}.
 \label{eq:exp-debiasing-truth}
\end{equation}
Here $b$ is the log-partition function, so the canonical loss is
$\ell(z;y)=b(z)-yz$ up to terms independent of $z$.

\begin{table}[htbp]
\centering
\small
\setlength{\tabcolsep}{4pt}
\begin{tabular}{@{}lllll@{}}
\toprule
Loss & $Y_t\mid X_t,A_t^{\rm grp}$ & $b'(z)$ & $(c,\delta_{\rm old},\eta)$ & $D(m,\mu)$\\
\midrule
Squared & $N(z_t^*,1)$ & $z$ & $(0,2,0.05)$ & $\frac12(\mu-m)^2$\\
Logistic & $\operatorname{Bernoulli}\{b'(z_t^*)\}$ & $(1+e^{-z})^{-1}$ & $(-0.5,1.5,0.2)$ & $m\log\frac m\mu+(1-m)\log\frac{1-m}{1-\mu}$\\
Poisson & $\operatorname{Poisson}\{b'(z_t^*)\}$ & $e^z$ & $(-0.3,0.8,0.02)$ & $m\log\frac m\mu+\mu-m$\\
\bottomrule
\end{tabular}
\caption{Response families, historical group effects, GD step sizes, and excess losses.
For true conditional mean $m$ and predicted mean $\mu$, $D(m,\mu)$ is the
expected loss at $\mu$ minus the expected loss at $m$.}
\label{tab:exp-debiasing-settings}
\end{table}

We fit $f_H(x,a)=\zeta_0+\zeta_1x_1+\zeta_2x_2+\zeta_Aa$ on 512 historical observations
with $p=0.01$ and $\delta=\delta_{\rm old}$. BFGS minimizes the mean
canonical loss plus $10^{-6}\|\zeta\|_2^2/2+0.1\zeta_A^2/2$.
Table~\ref{tab:exp-debiasing-methods} gives the corrections applied to
this frozen predictor. The online offsets start at $\theta_1=(0,0)$.

\begin{table}[htbp]
\centering\small
\renewcommand{\arraystretch}{1.12}
\begin{tabular}{@{}p{0.27\linewidth}p{0.68\linewidth}@{}}
\toprule
Method & Prediction or fitted correction\\
\midrule
Frozen base & Predict $b'(f_H(x,a))$, with no online group offset.\\
Online gradient descent (GD) & Update the two group offsets by
\eqref{eq:exp-debiasing-update}. Deploy the last iterate, sampled iterate,
parameter average, or mean average as in Table~\ref{tab:exp-methods}.\\
Expanding batch & Refit the bounded offsets using all deployment labels
$1,\ldots,T-1$; retain the historical predictor $f_H$.\\
Rolling batch & Refit the same offsets using the latest
$\min(256,T-1)$ deployment labels; retain $f_H$.\\
\bottomrule
\end{tabular}
\caption{Debiasing methods. All use the frozen historical predictor $f_H$.
Only deployment observations enter the expanding and rolling batch objectives.}
\label{tab:exp-debiasing-methods}
\end{table}

\paragraph{Prevalence and outcome changes.}
The 18 settings cross the three families with two prevalence schedules and
three outcome schedules (Table~\ref{tab:exp-debiasing-times}).
Write $S(u)=v^2(3-2v)$ for $v=\min\{1,\max\{0,u\}\}$. We use
\begin{equation}
 \begin{aligned}
 p_t &=0.01+0.29v_t,&
 v_t &\in\{\ind{t\ge129},\ S((t-129)/512)\},\\
 \delta_t &=\delta_{\rm old}(1-2d_t/3),&
 d_t &\in\{0,\ \ind{t\ge1025},\ S((t-1025)/512)\}.
 \end{aligned}
 \label{eq:exp-debiasing-clocks}
\end{equation}
Matched outcome schedules share the historical fit and innovations.
Group~0 retains its original outcome law in every setting.

\begin{table}[htbp]
\centering\small
\begin{tabular}{@{}lp{0.25\linewidth}p{0.46\linewidth}@{}}
\toprule
Event & Times & Interpretation\\
\midrule
Prevalence change & $129\ \longrightarrow\ 641$ & Abrupt change at $129$;
smooth transition starts at $129$ and ends at $641$.\\
Outcome change & $1025\ \longrightarrow\ 1537$ & Abrupt change at $1025$;
smooth transition starts at $1025$ and ends at $1537$.\\
Batch window & $1281=1025+256$;\newline $1793=1537+256$ &
First 256-label windows wholly after the abrupt outcome change and the
completed smooth outcome transition, respectively.\\
\bottomrule
\end{tabular}
\caption{Change times and the first rolling windows containing only labels from
the new outcome regime. These windows contain labels $1025,\ldots,1280$
and $1537,\ldots,1792$, respectively.}
\label{tab:exp-debiasing-times}
\end{table}

\paragraph{Updates and batch fits.}
At time $t$, the observed group $a=A_t^{\rm grp}$ receives the update
\begin{equation}
 \theta_{t+1,a}=\operatorname{clip}_{[-6,6]}
 \left[\theta_{t,a}-\eta\{b'(f_H(X_t,a)+\theta_{t,a})-Y_t\}\right].
 \label{eq:exp-debiasing-update}
\end{equation}
The other offset stays fixed. Sampling, parameter averaging, and mean
averaging share the same weights. We use uniform weights over all
checkpoints or the latest $64,256,1024$, and exponential weights with
scales $32,128,512$.

Each batch fit minimizes $\sum_{s\in I_T}\ell(f_H(X_s,A_s^{\rm grp})+u_{A_s^{\rm grp}};Y_s)$
over $u\in[-6,6]^2$, using the observations in Table~\ref{tab:exp-debiasing-methods}.
An unobserved group keeps offset zero. The group fits separate, with
clipped closed forms for squared and Poisson loss and scalar bisection
for logistic loss. For an interior group-1 population optimum on a
nonempty window, the average predicted mean equals the prevalence-weighted
average of the group-1 means over that deployment window,
\begin{equation}
 \E_X b'\{f_H(X,1)+u_1\}
 =\frac{\sum_{s\in I_T}p_s q_s}{\sum_{s\in I_T}p_s},
 \qquad q_s=\E_X m_s(X,1).
 \label{eq:exp-label-mixture}
\end{equation}

\paragraph{Population evaluation.}
For checkpoint $k$ in history $H$, let $\mu_k(x,a)=b'(f_H(x,a)+\theta_{k,a})$.
The signed group bias and expected offset gradient under the time-$T$ law are
\begin{equation}
 b_{T,a}(H,k)=\E_X[\mu_k(X,a)-m_T(X,a)],\qquad
 G_T(H,k)=\big((1-p_T)b_{T,0}(H,k),\ p_Tb_{T,1}(H,k)\big).
 \label{eq:exp-debiasing-bias}
\end{equation}
Sampling has population GEQ error $\|\E_H\overline G_T(H)\|_2$, where
$\overline G_T(H)=\sum_kw_k G_T(H,k)$.
Using $D$ from Table~\ref{tab:exp-debiasing-settings}, the group and pooled
excess Bayes risks are
\begin{equation}
 \begin{split}
 R_{T,a}(H,k)&=\tfrac14\sum_{x\in\{-1,1\}^2}D\{m_T(x,a),\mu_k(x,a)\},\\
 R_T(H,k)&=(1-p_T)R_{T,0}(H,k)+p_TR_{T,1}(H,k).
 \end{split}
 \label{eq:exp-current-risk}
\end{equation}
For sampling, we average $R_T(H,k)$ over $k$ with weights $w_k$ and then
over histories. For each deterministic rule, we evaluate its own mean
predictions in the same formula. The conditional calculations integrate
the response and sum over the four covariate cells exactly. We use 256
histories through $T=4096$, seed $20261030$, and the evaluation grid in
Table~\ref{tab:exp-evaluation-times}.

\paragraph{Constraint diagnostics.}
For the offset gradient $g_t$ before projection, let
$r_{t+1}=\theta_{t+1}-(\theta_t-\eta g_t)$ denote the displacement due
to clipping. Summing the updates gives
\begin{equation}
 \sum_{t=s}^Tg_t=
 \frac{\theta_s-\theta_{T+1}}{\eta}
 +\frac1\eta\sum_{t=s}^Tr_{t+1}.
 \label{eq:exp-projection-correction}
\end{equation}
Table~\ref{tab:exp-boundary-counts} counts $r_{t+1}\ne0$ over every GD
update. Clipping was inactive on all 18,869,760 updates.
For batch fits, each stored evaluation with an offset within $10^{-8}$ of
either boundary counts once, including repeated fits in the same history.
All such fits involved group~1, and the last occurred at $T=384$.

\begin{table}[htbp]
\centering\small
\begin{tabular}{@{}llrrr@{}}
\toprule
Loss & Prevalence change & \shortstack{GD\\projections} & \shortstack{Expanding batch\\boundary fits} & \shortstack{Rolling batch\\boundary fits}\\
\midrule
Squared & Abrupt & $0$ & $0$ & $0$\\
Squared & Smooth & $0$ & $0$ & $0$\\
Logistic & Abrupt & $0$ & $3{,}650$ & $3{,}650$\\
Logistic & Smooth & $0$ & $6{,}058$ & $6{,}078$\\
Poisson & Abrupt & $0$ & $581$ & $581$\\
Poisson & Smooth & $0$ & $1{,}128$ & $1{,}132$\\
\bottomrule
\end{tabular}
\caption{Constraint diagnostics per case. Each row applies separately to all three outcome schedules. GD counts use $256\times4095=1{,}048{,}320$ updates per case. Each batch column uses $256\times395=101{,}120$ history--evaluation-time pairs; an empty group retains offset zero and does not count as a boundary fit. Batch counts concern recorded evaluations only, not unrecorded times.}
\label{tab:exp-boundary-counts}
\end{table}

\subsubsection{Group bias, checkpoint windows, and averaging}
\label{app:exp-debias-results}

\paragraph{Changing prevalence reweights group risk.}
From $T=128$ to $129$ in the abrupt logistic case, pooled risk for mean
averaging ($W=256$) rises from $0.00693$ to $0.06799$, while group-1 bias
remains near $-0.303$. One GD update occurs between these predictions,
but the jump mainly reflects the increase in group~1's risk weight from
$0.01$ to $0.30$. Table~\ref{tab:exp-debias-components} gives the group
contributions to the final-time comparison in \cref{sec:exp-debiasing}.

\begin{table}[htbp]
\centering\small
\setlength{\tabcolsep}{4pt}
\begin{tabular}{@{}lrrrrrr@{}}
\toprule
Rule & Bias, group 0 & Bias, group 1 & \shortstack[r]{Population\\GEQ error} & $R_{T,0}$ & $R_{T,1}$ & $R_T$\\
\midrule
Last iterate & $0.00443$ & $-0.00234$ & $0.00318$ & $0.01343$ & $0.01280$ & $0.01324$\\
Sampling, $W=256$ & $0.00193$ & $0.00113$ & $0.00139$ & $0.01256$ & $0.01404$ & $0.01300$\\
Mean average, $W=256$ & $0.00193$ & $0.00113$ & $0.00139$ & $0.00389$ & $0.00732$ & $0.00492$\\
Rolling batch, $n=256$ & $0.00190$ & $0.00144$ & $0.00140$ & $0.00450$ & $0.00898$ & $0.00585$\\
Expanding batch & $-0.00021$ & $0.04669$ & $0.01401$ & $0.00217$ & $0.00750$ & $0.00377$\\
\bottomrule
\end{tabular}
\caption{Group contributions at $T=4096$ in the abrupt logistic case of
Figure~\ref{fig:exp-debiasing}. Entries are point estimates across 256
histories. The population GEQ error is estimated by the norm of the
averaged gradient, $\|\widehat{\E}_H\overline G_T(H)\|_2$. The two
coordinates of that gradient are $0.7$ and $0.3$ times the respective
signed biases.
Risks are excess Bayes risks, with $R_T=0.7R_{T,0}+0.3R_{T,1}$.
Small differences between these estimates do not establish a method ranking.
Sampling and its matched mean average have identical residual moments.}
\label{tab:exp-debias-components}
\end{table}

\FloatBarrier

\paragraph{Window length during and after adjustment.}
At $T=1281$, the pooled risk for mean averaging is $0.00775$ with $W=256$
and $0.02270$ with $W=1024$. At $T=4096$ their ordering reverses, with
risks $0.00492$ and $0.00293$, respectively
(Figure~\ref{fig:exp-debias-windows}). The longer window's group-1 bias
initially rises as low startup predictions leave the window, then falls
as higher predictions from before the outcome change leave.

\begin{figure}[htbp]
 \centering
 \includegraphics[width=\linewidth,height=0.72\textheight,keepaspectratio]{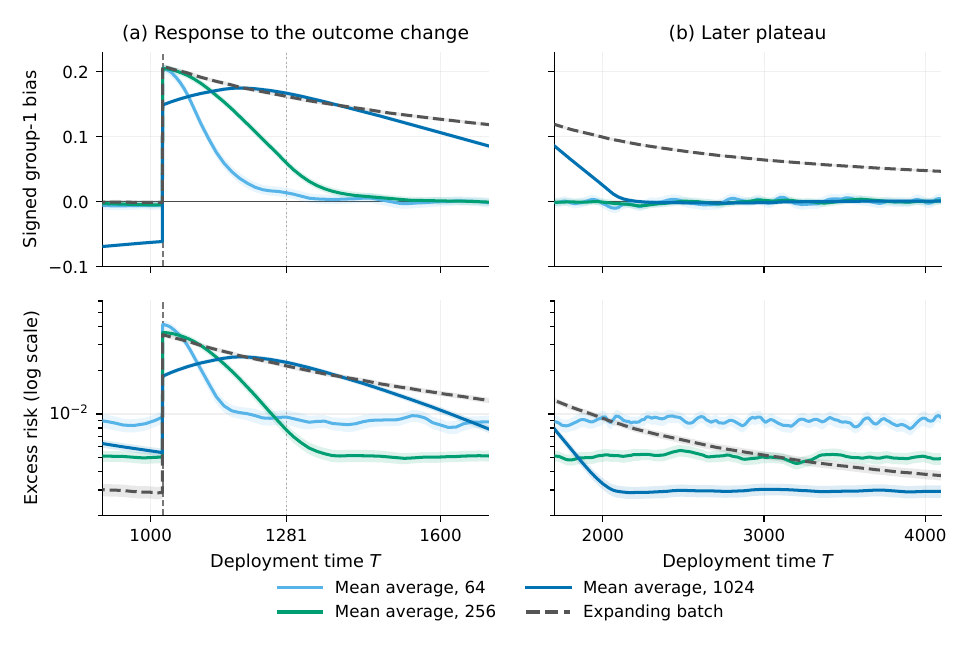}
 \caption{Mean averaging over 64, 256, or 1024 checkpoints after the abrupt logistic
 outcome change, with expanding batch as a reference. Top panels show signed
 group-1 bias and bottom panels show pooled excess risk on a log scale.
 Columns cover the transition and the later plateau. Bands are pointwise
 $95\%$ Monte Carlo intervals over 256 histories.}
 \label{fig:exp-debias-windows}
\end{figure}

\FloatBarrier

\begin{table}[htbp]
\centering\small
\begin{tabular}{@{}l@{\hspace{2em}}rrrrrr@{}}
\toprule
 & \multicolumn{3}{c}{Abrupt prevalence change} & \multicolumn{3}{c}{Smooth prevalence change}\\
\cmidrule(lr){2-4}\cmidrule(lr){5-7}
Loss & Stable & Abrupt & Smooth & Stable & Abrupt & Smooth\\
\midrule
Squared & 62.9 & 62.9 & 62.9 & 62.9 & 62.9 & 62.9\\
Logistic & 63.2 & 62.2 & 62.2 & 63.2 & 62.2 & 62.2\\
Poisson & 40.0 & 36.4 & 36.4 & 40.0 & 36.4 & 36.4\\
\bottomrule
\end{tabular}
\caption{Percentage reduction in pooled excess Bayes risk from mean averaging
with $W=256$. At $T=4096$ the entries give $100(1-R^{\rm MA}/R^{\rm sample})$,
where each risk is averaged over the same 256 histories. Columns give the
outcome schedule within each prevalence schedule.}
\label{tab:exp-debias-risk-reductions}
\end{table}

\paragraph{Group bias before and after averaging.}
The score identity for canonical GLMs in \cref{sec:derandomization},
applied to group offsets in \eqref{eq:exp-ga}, gives the same signed bias
for sampling and mean averaging with matched weights. Taking absolute
values before averaging over checkpoints gives a different measure. At $T=4096$ in the abrupt
logistic case with $W=256$, write $b_k(H)=b_{T,1}(H,k)$. The mean absolute
group-1 bias for a drawn checkpoint is $\E_H\sum_kw_k|b_k(H)|\approx0.05723$.
For the mean-averaged predictor it is $\E_H|\sum_kw_kb_k(H)|\approx0.03765$. Table~\ref{tab:exp-debias-risk-reductions}
compares terminal risks across all 18 settings.
Figure~\ref{fig:exp-debias-representations} tracks the paired gains from
parameter and mean averaging over the course of the abrupt changes.

\begin{figure}[htbp]
 \centering
 \includegraphics[width=\linewidth,height=0.72\textheight,keepaspectratio]{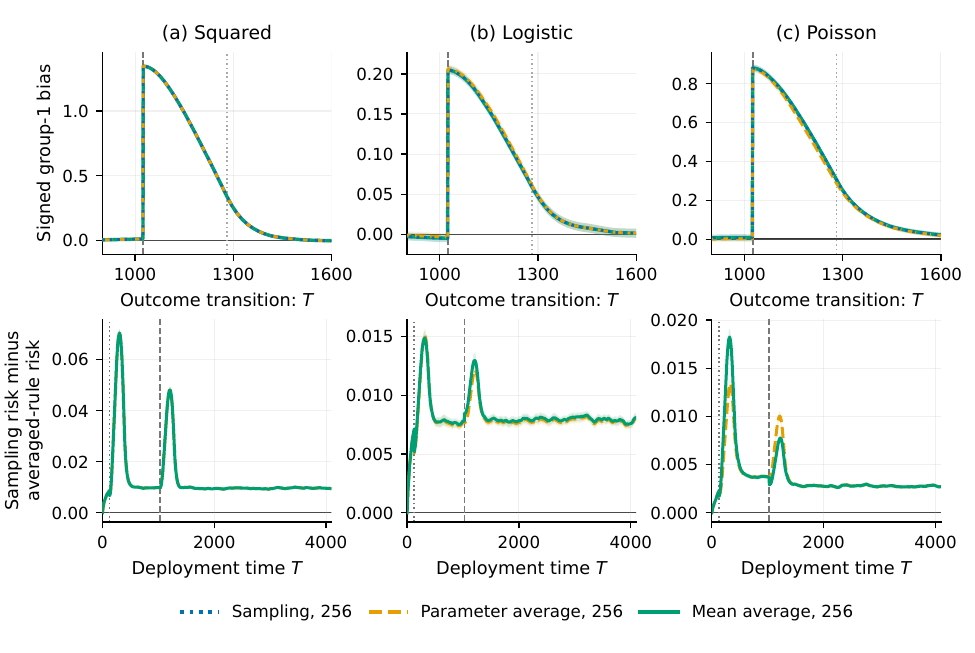}
 \caption{Matched sampling, parameter averaging, and mean averaging with
 $W=256$ under abrupt prevalence and outcome changes. The top panels
 compare signed group-1 bias for each loss. The bottom panels subtract each
 averaged rule's pooled excess risk from the sampling risk within the
 same history and report the mean difference with pointwise $95\%$
 Monte Carlo intervals. The two averages coincide for squared loss.}
 \label{fig:exp-debias-representations}
\end{figure}

\FloatBarrier

\FloatBarrier
\subsection{Calibration under sustained drift}
\label{app:exp-break}

We compare memory in the calibration scores and in the QT iterates when the
response distribution continues to move. In each of 512 independent histories,
the mean of 512 training responses gives a frozen intercept $\widehat a$.
A separate sample of 256 responses initializes the calibration scores, followed
by 4000 deployment observations. The training, calibration, and deployment
samples use independent streams (seed $20261105$). All methods share each history.

\paragraph{Calibration and evaluation.}
Write $R_t=|Y_t-\widehat a|$ and $\tau=0.9$. Frozen, expanding, and rolling
calibration take the $\lceil(n+1)\tau\rceil$-th smallest of $n$ scores.
Frozen calibration uses the historical calibration sample, expanding calibration
adds all scores through $t-1$, and rolling calibration uses the latest 32, 64,
or 256 available scores. Starting from the historical radius $q_1$, QT updates
\begin{equation}
 q_{t+1}=q_t+\eta\{\tau-\ind{R_t\le q_t}\}.
 \label{eq:exp-break-qt}
\end{equation}
We use $\eta\in\{0.1,0.5,1,2\}$ for the last iterate. All checkpoint rules
use $\eta=0.5$. Sampling is uniform over the latest $W$ radii (including $q_t$)
or over all radii through $t$. The primary choice is $W=32$, with alternatives
$16,128$ and, in the uniform study, $4,10$. We also average the latest 32 radii.

For $q\ge0$, the interval $[\widehat a-q,\widehat a+q]$ has conditional
coverage $c_t(H_{t-1};q)=\Pr(R_t\le q\mid H_{t-1})$. A negative radius
gives an empty interval. Sampling averages this probability
over the retained radii under the same time-$t$ law. We report mean coverage
$M_t$ and mean absolute coverage error $A_t$ across histories
(Table~\ref{tab:exp-evaluation-times}).

\subsubsection{Gaussian location drift}
\label{app:exp-break-results}

Historical responses are iid $N(0,1)$. The four deployment schedules are
\begin{equation}
 Y_t=m_t+\epsilon_t,\qquad \epsilon_t\overset{\mathrm{iid}}\sim N(0,1),
 \qquad
 m_t\in\left\{0,\;2(\sqrt{t+100}-10),\;0.02t,\;2t\right\}.
 \label{eq:exp-break-gaussian}
\end{equation}
With $\widetilde m_t=m_t-\widehat a$, the exact conditional coverage is
\begin{equation}
 c_t(H_{t-1};q)=\Phi(q-\widetilde m_t)-\Phi(-q-\widetilde m_t),\qquad q\ge0.
 \label{eq:exp-break-normal-coverage}
\end{equation}
The oracle radius is the $\tau$-quantile of $|N(\widetilde m_t,1)|$.

\begin{table}[htbp]
\centering\small
\begin{tabular}{@{}lrrr@{}}
\toprule
Rule & Stationary & Sublinear drift & Linear drift\\
\midrule
Last iterate & $0.0523$ & $0.0621$ & $0.0651$\\
Sampling, 32 & $0.0363$ & $0.0900$ & $0.1186$\\
Sampling, 128 & $0.0205$ & $0.3377$ & $0.4358$\\
Rolling, 32 & $0.0400$ & $0.0549$ & $0.0637$\\
Rolling, 64 & $0.0299$ & $0.0917$ & $0.1189$\\
\bottomrule
\end{tabular}
\caption{Gaussian drift. Each entry is the history-conditional absolute coverage
error $A_{4000}=\E_H|c_{4000}(H)-0.9|$ estimated from 512 histories. Last iterate and sampling use
$\eta=0.5$. The linear schedule shown here has speed $0.02$.}
\label{tab:exp-break-memory}
\end{table}

\paragraph{How much history remains representative?}
Sampling 128 checkpoints gives the smallest stationary error in
Table~\ref{tab:exp-break-memory} and the largest error in both drifting
columns. Sampling-32 and rolling-64 give similar errors in those two columns,
but differ in the stationary control. Figure~\ref{fig:exp-break-local} shows
how long windows lag within the observed horizon. Under sublinear drift,
the location change over any fixed window eventually vanishes at the fixed
noise scale. As $m_t\to\infty$, subtracting $m_t-\widehat a$ from the $n$ past
scores and the next score gives a joint limit of $n+1$ independent standard
normals. Rolling mean coverage therefore approaches the rank level $\lceil(n+1)\tau\rceil/(n+1)$.

\begin{figure}[htbp]
 \centering
 \includegraphics[width=\linewidth,height=0.72\textheight,keepaspectratio]{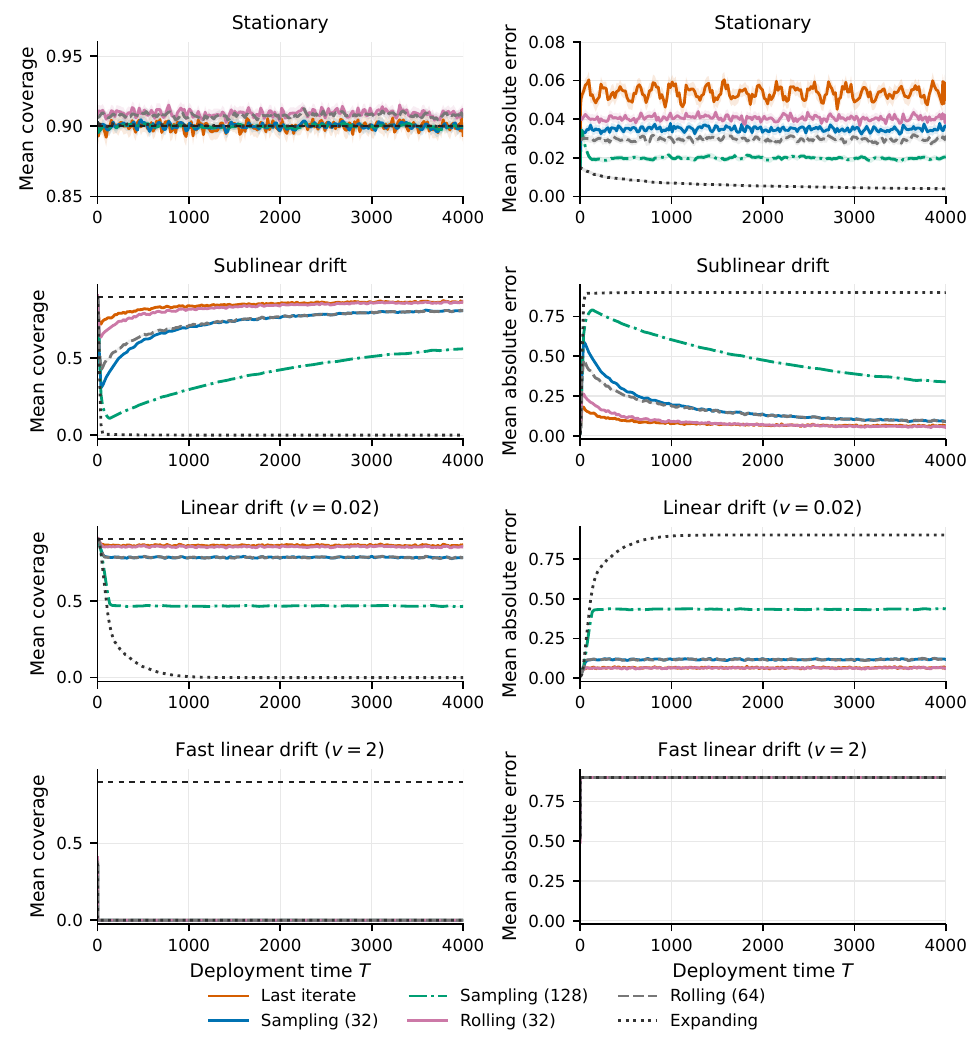}
 \caption{Gaussian location schedules. Rows show stationary, sublinear,
 slow-linear, and fast-linear paths. Columns show mean coverage $M_T$
 and history-conditional absolute error $A_T$. Last iterate and sampling
 use $\eta=0.5$. Axis ranges vary by row. Bands are pointwise $95\%$
 Monte Carlo intervals over 512 histories at the 252 reporting times.}
 \label{fig:exp-break-local}
\end{figure}
\FloatBarrier

\paragraph{Step size and window length.}
Under sublinear drift, increasing $\eta$ from $0.1$ to $0.5$ lowers the
last iterate's $A_{4000}$ from $0.1588$ to $0.0621$. Increasing $\eta$ to
$1$ moves mean coverage closer to $0.9$ ($0.868$ to $0.874$), even as
$A_{4000}$ rises to $0.0936$. Increasing the rolling window from 32 to
256 lowers stationary $A_{4000}$ from $0.0400$ to $0.0153$ and raises it
under sublinear drift from $0.0549$ to $0.3939$
(Figure~\ref{fig:exp-break-sensitivity}).

\begin{figure}[htbp]
 \centering
 \includegraphics[width=\linewidth,height=0.72\textheight,keepaspectratio]{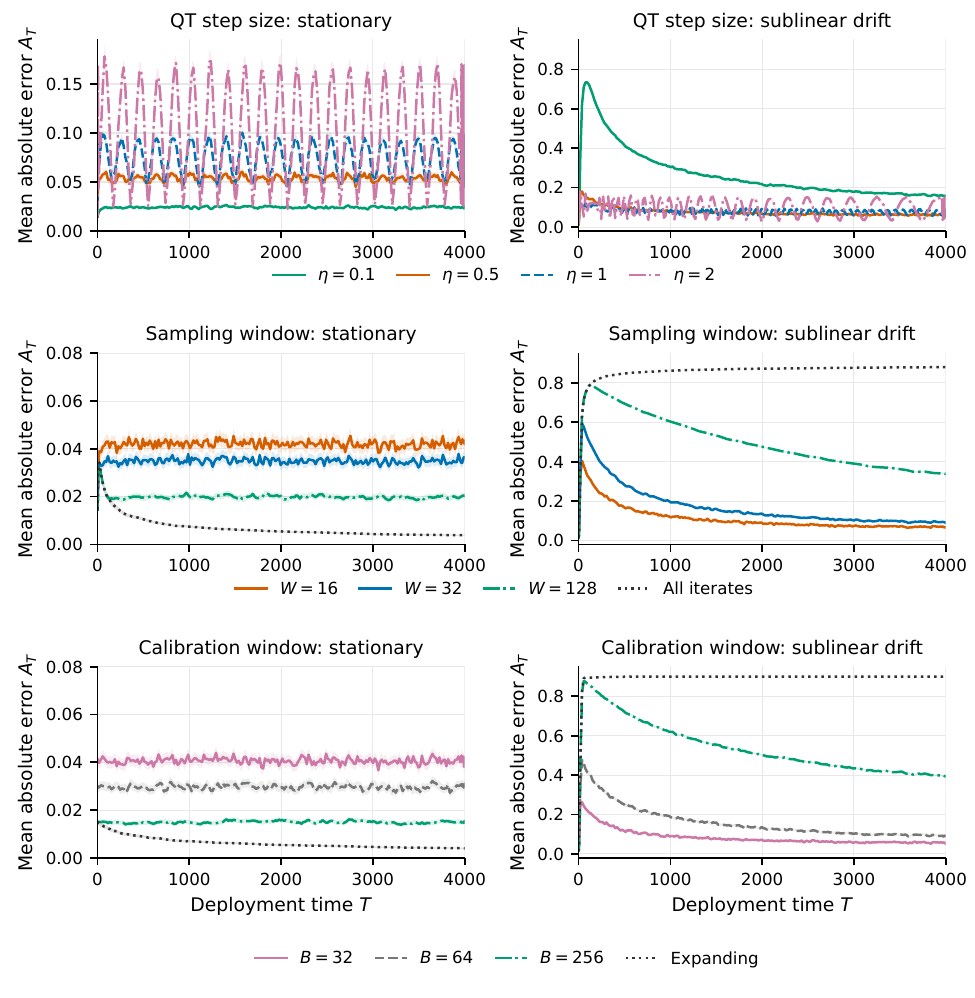}
 \caption{Gaussian sensitivity of $A_T$ under stationarity (left) and
 sublinear drift (right). Rows vary the last-iterate step size, the
 checkpoint window $W$ at $\eta=0.5$, and the rolling score window
 ($B$ in the figure, $n$ in the text). Vertical scales vary by panel.
 Bands are pointwise $95\%$ Monte Carlo intervals across 512 histories.}
 \label{fig:exp-break-sensitivity}
\end{figure}
\FloatBarrier

\subsubsection{Separated uniform supports}

Historical responses are iid $\operatorname{Unif}[-1,1]$. During deployment,
\begin{equation}
 Y_t=m_t+r_tU_t,\qquad U_t\overset{\mathrm{iid}}\sim\operatorname{Unif}[-1,1].
 \label{eq:exp-break-uniform}
\end{equation}
The stationary control has $(m_t,r_t)=(0,1)$. For each nonzero schedule $g_t$
in \eqref{eq:exp-break-gaussian}, set $m_t=4+g_t$ and
$r_t=0.4(g_{t+1}-g_t)$. With $\widetilde m_t=m_t-\widehat a$ and $[u]_+=\max\{u,0\}$,
the intersection of the acceptance interval and the residual support gives
\begin{equation}
 c_t(H_{t-1};q)=
 \frac{[\min(q,\widetilde m_t+r_t)-\max(-q,\widetilde m_t-r_t)]_+}{2r_t},\quad q\ge0.
 \label{eq:exp-break-uniform-coverage}
\end{equation}
The oracle radius is $\max\{\tau r_t,|\widetilde m_t|+(2\tau-1)r_t\}$.

\paragraph{Why past-score calibration has zero coverage.}
In each drifting regime, writing $\Delta_t=g_t-g_{t-1}$ gives
$r_{t-1}+r_t=0.4(\Delta_t+\Delta_{t+1})<\Delta_t$ for $t\ge2$.
Successive response supports are therefore strictly ordered.
Since $|\widehat a|\le1$ and $m_1-r_1>3$, all deployment scores exceed the
historical maximum (at most $2$) and increase strictly with time. Even the
largest past score gives zero current coverage, as does every tested finite
past-score quantile. Conditional on $\widehat a$, consecutive score CDFs
have Kolmogorov distance one even under sublinear drift, where the location
increments vanish.

QT can move beyond the observed scores. Under sublinear drift its fixed
step can overshoot the shrinking support, and its coverage oscillates.
Sampling smooths these oscillations but retains older, smaller radii.
Under fast-linear drift the support advances by $2$ per step, faster than
QT's maximum upward increment $\eta\tau$ at every tested step size
(Figure~\ref{fig:exp-uniform-controls}). These drifting quantiles illustrate
tracking outside the bounded-minimizer setting.

\begin{figure}[htbp]
 \centering
 \includegraphics[width=\linewidth,height=0.72\textheight,keepaspectratio]{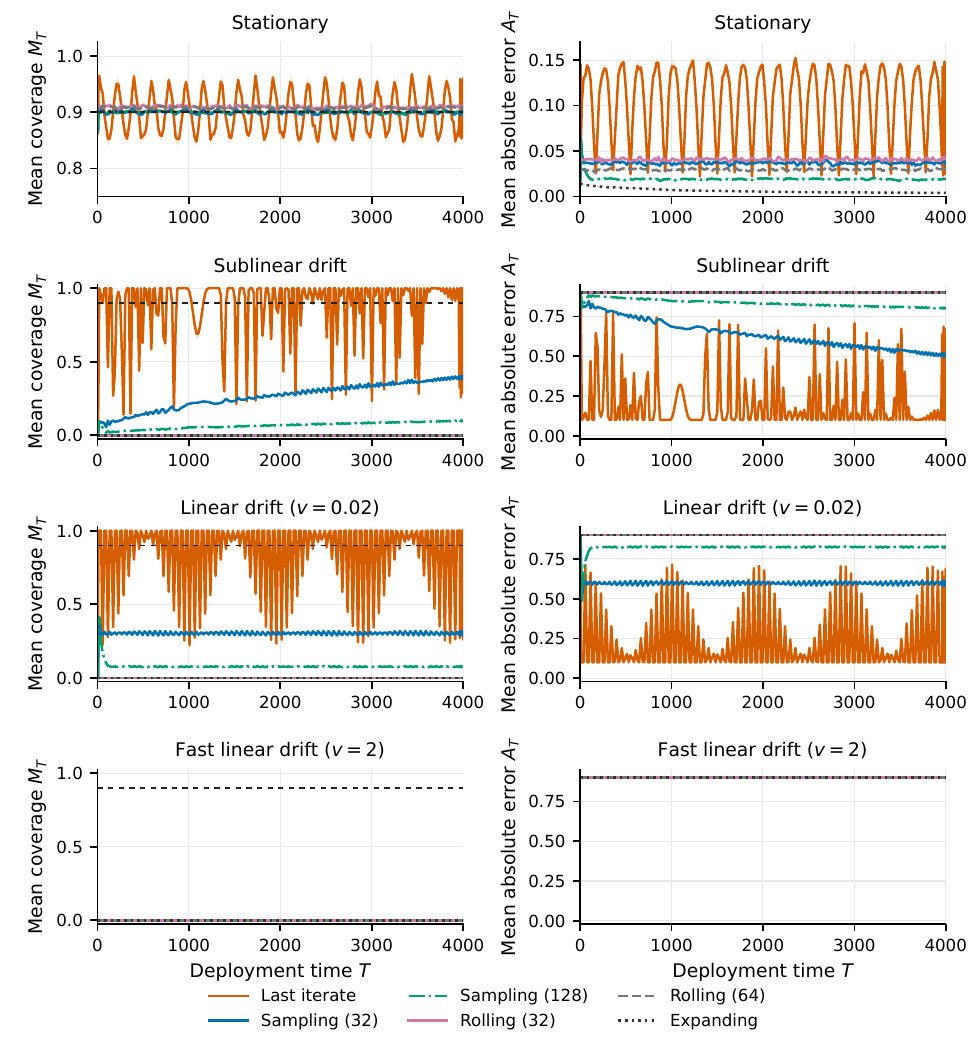}
 \caption{Uniform location schedules, with the methods and panel order of
 Figure~\ref{fig:exp-break-local}. In the drifting rows, the curves for
 expanding and rolling calibration coincide at $M_T=0$ and $A_T=0.9$.
 Last iterate and sampling use $\eta=0.5$. Axis ranges vary by row. Bands
 are pointwise $95\%$ Monte Carlo intervals across 512 histories.
 Curves connect 252 reporting times.}
 \label{fig:exp-uniform-controls}
\end{figure}
\FloatBarrier

\begin{figure}[!htbp]
 \centering
 \includegraphics[width=\linewidth,height=0.72\textheight,keepaspectratio]{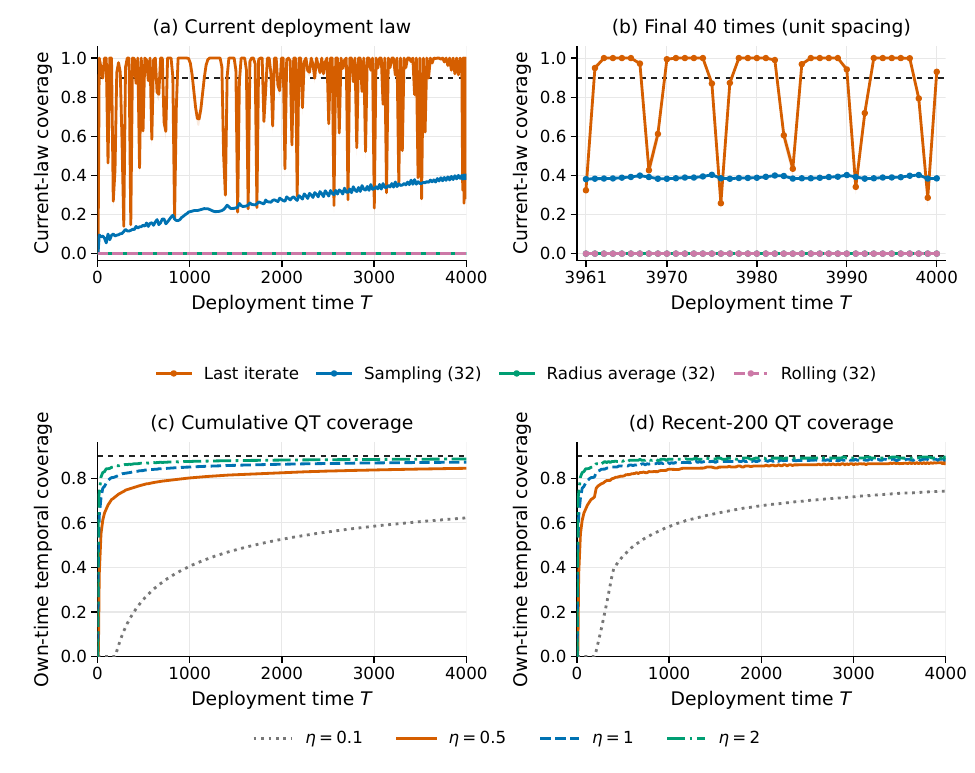}
 \caption{Sublinear uniform drift. The top panels show mean current-law coverage at the
 reporting times and at each of the final 40 times. QT and its checkpoint
 rules use $\eta=0.5$. The mean-radius and rolling-score rules with
 window 32 coincide at zero. The bottom panels show cumulative and recent-200 QT coverage
 for four step sizes. Both temporal summaries use every update time.
 Bands are pointwise $95\%$ Monte Carlo intervals across 512 histories.}
 \label{fig:exp-uniform-local}
 \label{fig:exp-uniform-temporal}
\end{figure}

\paragraph{Coverage under the current law and over time.}
Figure~\ref{fig:exp-uniform-temporal} evaluates each retained radius $q_s$
under the law at $T$ for checkpoint sampling. Its temporal summaries evaluate
$q_s$ under the law at $s$. Writing $c_s^{\rm QT}=c_s(H_{s-1};q_s)$, the
cumulative and recent-200 summaries within each history are
\[
 \overline c_T^{\rm cum}=\frac1T\sum_{s=1}^T c_s^{\rm QT},\qquad
 \overline c_T^{200}=\frac1{\min(200,T)}\sum_{s=\max(1,T-199)}^T c_s^{\rm QT}.
\]
Taking expectations in the telescoping QT update \eqref{eq:exp-break-qt} gives
\begin{equation}
 \E\overline c_T^{\rm cum}
 =\tau-\frac{\E q_{T+1}-\E q_1}{\eta T}.
 \label{eq:exp-tracking-balance}
\end{equation}
Under sublinear uniform drift the scores through time $T$ are $O(\sqrt T)$,
and a QT radius can overshoot their upper envelope by at most one upward
step. Hence $q_{T+1}=O(\sqrt T+\eta)$ and the expected cumulative coverage
converges to $\tau$, even as past radii give low coverage under the current law.

\FloatBarrier

\clearpage

\FloatBarrier
\endgroup

\bibliographystyle{plainnat}
\setlength{\bibsep}{4pt plus 1pt minus 1pt}
\bibliography{ref}

\end{document}